\documentclass[preprint,11pt]{elsarticle}
\usepackage[a4paper,margin=2.5cm]{geometry}
\usepackage[T1]{fontenc}
\usepackage[utf8]{inputenc}
\usepackage{lmodern}
\usepackage{amsmath,amssymb,amsthm}
\usepackage{booktabs,tabularx,array}
\usepackage{enumitem}
\usepackage[section]{placeins}
\usepackage{float}
\usepackage{microtype}
\usepackage[hidelinks]{hyperref}

\newtheorem{theorem}{Theorem}
\newtheorem{proposition}{Proposition}
\newtheorem{lemma}{Lemma}

\theoremstyle{remark}
\newtheorem{remark}{Remark}
\newcommand{\sign}{\operatorname{sign}}
\newcommand{\Rea}{\operatorname{Re}}
\newcommand{\Ima}{\operatorname{Im}}
\newcommand{\dd}{\,\mathrm{d}}
\newcommand{\That}{\widehat T}
\newcolumntype{L}{>{\raggedright\arraybackslash}X}
\setlist{itemsep=2pt,topsep=4pt}

\makeatletter\def\ps@pprintTitle{\let\@oddhead\@empty\let\@evenhead\@empty\def\@oddfoot{\reset@font\hfil\thepage\hfil}\let\@evenfoot\@oddfoot}\makeatother
\newcommand{\ShareFour}{95.3\%}

\newcommand{\NLong}{144}

\newcommand{\RayGainText}{At each of the 38 ray goals with a six-switch candidate the best trajectory found with at most five switches is slower. On the four rays along the initial heading the loss first grows and then decays: its maximum is $0.88\%$ of the lowest time found at $16b$ for $\theta_g=\pi$, $0.77\%$ at $20b$ for $3\pi/4$, $0.44\%$ at $30b$ for $\pi/2$ and $0.16\%$ at $70b$ for $\pi/4$, and at $300b$ it is between $0.03\%$ and $0.05\%$ on all four. The eight-switch candidates behave differently. At each of the 27 ray goals with eight switches the best trajectory found with at most six is slower, and on every one of the four rays the loss increases with the distance: to $2.7\%$ and $2.6\%$ at $300b$ for the sideways goals with $\theta_g=0$ and $\pi$, and to $0.5\%$ for the two diagonal rays. The comparison trajectories with at most six switches were also passed along the rays; from random starts alone, 12 of the 27 were worse, by as much as $30\%$ of $T$. All these losses are observed differences between the best candidates found under the two restrictions; they are not bounds on the true losses. For the eight-switch goals of the survey, layouts with seven switches were searched as well and gave nothing faster than the best with six.}

\newcommand{\FarCheckShort}{6{,}213 of the 6{,}216 far-grid trajectories pass the strict extremality test and the other three a relaxed one; re-solving every goal from the best candidates of the neighbouring headings found nothing faster; independent solves of 420 mirror goals agree to $10^{-13}$; the structure-free method was never faster at 840 sampled goals. At $7\pi/8$ the extremality test exposed five goals in the corner of the square $|x|,|y|\le6b$ where the grid search had stopped at a non-extremal trajectory; they were re-solved with the far-grid search.}
\newcommand{\FillText}{the nodes that were not already on the main or refined grids were solved for one goal of each pair $(x_g,y_g)$, $(-x_g,-y_g)$, the other following by the first symmetry of Section~\ref{sec:bounds}, and all nodes then went through the same sweeps over neighbours and the same rerun with $K=5$. All best candidates of these thirteen grids pass the extremality test, the rerun never reduced the time, and no time of the main grid changed.}
\newcommand{\LiftText}{For $\theta_g\ne0$ there are none on any grid out to $12b$: the two turns searched are the only ones that~\eqref{eq:lbtheta} allows there. For $\theta_g=0$ the full turn $\pm2\pi$ is admitted at the 18 sideways goals from $(0,\pm1.2b)$ to $(0,\pm1.8b)$ of the grids in the square $|x_g|,|y_g|\le6b$ and at the three goals $(0,11b)$, $(0,11.5b)$ and $(0,12b)$ of the far grid. On the rays and in the survey at $30b$ and $100b$, where $U^2/4-d$ grows with the distance, 37 further goals admit between one and four uncovered lifts. We searched each of these 81 cases in two ways: from a feasible trajectory made of the stored one preceded, or followed, by a turn in place through the extra angle, optimized in its structure and repaired as on the far grid; and from 32 random starts with up to three and up to five switches per wheel. In every case the fastest trajectory found for the uncovered lift is slower than the stored one, by at least $0.22$ time units ($4.0\%$ of $U$) and by a median of $2.3$. No stored result changes. The set of turns searched is thus exhaustive relative to $U$ and~\eqref{eq:lbtheta}. Within each turn the search remains local, and on the rays its different starts did not always return the same trajectory.}
\newcommand{\PmpScaledText}{To test the second limit we repeated the strict test with every column scaled to unit root-mean-square over the trajectory, at the 80 ray goals, at 1{,}000 trajectories drawn from the far grid, 300 of them among those with six switches, and at 700 drawn from the main and wide grids. The verdict was the same in all 1{,}780 cases. In these trajectories the largest singular value assigned to the null space is at most $5\times10^{-8}$ of the largest one, and the largest $|\mu_i|$ at a switch is at most $4\times10^{-6}$ of the mean of $|\mu_i|$ along the trajectory.}
\newcommand{\CreaseFeasText}{969}
\newcommand{\CertRerunText}{each time the 32 domains closed with the same number of boxes in every domain, the third time with another compiler version (g++~13.3 instead of 14.2) and another version of the rounding library (MPFR~4.2.1 instead of 4.2.2), and the existence check passed again. The certificate of the second goal, below, was rebuilt and rerun in the same way with the same outcome.}

\begin{document}

\begin{frontmatter}
\title{Rest-to-rest time-optimal trajectories for differential drive vehicles with bounded wheel accelerations: finite switching, switch patterns and a numerical synthesis}
\author{Ubaldo Ruiz}
\ead{uruiz@cicese.edu.mx}
\affiliation{organization={Centro de Investigaci\'on Cient\'ifica y de Educaci\'on Superior de Ensenada (CICESE)}, city={Ensenada}, state={Baja California}, country={M\'exico}}

\begin{abstract}
We study the minimum-time problem for a differential drive vehicle with bounded wheel accelerations and no speed bounds, for motions that start and end at rest. Earlier work showed that optimal controls are bang-bang and left open whether the number of switches is finite. We prove that every time-optimal control has finitely many switches. The proof rests on an integral identity for rest-to-rest extremals, which also shows that every extremal along which the vehicle moves is normal. The switching function of each wheel is, up to an additive constant, the time integral of the other wheel's signed distance from the line that organizes the bounded-velocity solution of Balkcom and Mason. We enumerate the switch patterns compatible with rest at both ends and exclude some of them. We then compute candidate optimal trajectories on grids of goals by multistart local optimization and check them against the maximum principle and a structure-free direct method; these results are numerical and are not certified as global optima. At every sampled goal within six half-wheelbases of the start the fastest trajectory found has at most five switches, and at \ShareFour\ of the goals of the main grid it has four or fewer. Five do not suffice in general: for two goals an interval-arithmetic computation proves that a six-switch trajectory is faster than every trajectory with at most five switches. Along rays out to 300 half-wheelbases the fastest trajectories found have six or eight switches, and their structure stops changing with the distance. At the example of Renaud and Fourquet, a six-sequence extremal is faster than their seven-sequence candidate. Whether one bound on the number of switches holds for all goals remains open.
\end{abstract}

\begin{keyword}
Time-optimal control \sep Differential drive \sep Nonholonomic mobile robots \sep Pontryagin maximum principle \sep Bang-bang control
\end{keyword}
\end{frontmatter}

\section{Introduction}\label{sec:intro}

A differential drive vehicle steers by driving two coaxial wheels independently. When the wheel speeds are bounded, the time-optimal trajectories between any two configurations are known in closed form: Balkcom and Mason~\cite{balkcom2002} showed that they consist of straight segments alternating with turns in place, that an optimal trajectory can always be chosen with at most four such actions although optima with five exist, and gave an algorithm that returns the optimal trajectory and its cost. Their analysis follows the geometric approach developed for steered cars~\cite{dubins1957,reeds1990,sussmann1991,soueres1996}.

A bounded-velocity model allows wheel speeds to jump. A more realistic model bounds the wheel accelerations, which turns the wheel speeds into states. This problem was studied before the bounded-velocity one. Jacobs, Laumond and Rege~\cite{jacobs1991} introduced it for the robot Hilare. As reported in~\cite{fleury1993,soueres1998,laumond1998}, they showed that the system is controllable, argued that time-optimal controls are bang-bang, and identified the paths traced under bang controls as clothoids when the wheel accelerations are opposite and involutes of circles when they are equal. Fleury et al.~\cite{fleury1993}, who call the latter anticlothoids and use both curves to smooth paths, stressed that this describes optimal trajectories only locally and that conditions sufficient for optimality were open. Reister and Pin~\cite{reister1994} applied the maximum principle, proved that all optimal controls are bang-bang by showing that singular solutions are either impossible or themselves bang-bang, treating cases that the earlier outline had left aside, parameterized trajectories by switch times, and derived a matrix condition on the adjoint variables at the switch times. They concluded from numerical comparisons that the time-optimal trajectories between rest configurations have four switch times. Renaud and Fourquet~\cite{renaud1997} invalidated that conclusion: they identified a zone of goal configurations in which the fastest control with five sequences (four switches) is not extremal, and exhibited an extremal with seven sequences as a candidate for optimality at one configuration in that zone. They also noted that the final state can be written with Fresnel functions, that extremals with any number of sequences may exist, and that nothing precludes extremals with infinitely many switches. Reviewing the problem, Sou\`eres and Boissonnat~\cite{soueres1998} observed that no result bounded the number of switches along an optimal trajectory and that even its finiteness was open, and Wang, Chen and Sou\`eres~\cite{wang2009} noted a decade later that no sufficient family of trajectories had been obtained. Balkcom, Kavathekar and Mason~\cite{balkcom2006} later remarked that optimal control of dynamic models of ground vehicles appears very difficult, with no recognizable analytical solutions and, in some cases, chattering. For the steered car with bounded angular acceleration, Sussmann~\cite{sussmann1997} showed that an optimal trajectory cannot contain a junction of a bang-bang and a singular piece and that extremals with infinite chattering exist. Related problems have since been solved or approximated. Zheng et al.~\cite{zheng1999} extended~\cite{reister1994} to prescribed non-zero final velocities, assuming four switch times. Poonawala and Spong~\cite{poonawala2017} constructed a time-optimal regular synthesis for \emph{velocity} tracking by a torque-controlled differential drive, a three-dimensional problem that does not involve the position. Balaban, Fischer and Biswas~\cite{balaban2018} gave a real-time solver for omnidirectional robots with bounded acceleration. Klan\v{c}ar and Bla\v{z}i\v{c}~\cite{klancar2019,klancar2020} proposed motion primitives with one constant acceleration and one constant deceleration, under a friction-ellipse bound on tangential and radial acceleration and a speed limit, that are optimal within that restricted family. Ben-Asher and Rimon~\cite{benasher2022,benasher2026} identified the path primitives of time-optimal trajectories for a car-like robot with bounded acceleration, speed and steering rate; which sequences of primitives are optimal is left to a numerical search. Other work computes minimum-time motions numerically for richer models: with wheel slip and motor limits, by parameter optimization~\cite{piccagli2008}, by optimizing the timing along a prescribed path~\cite{wu2000}, or by optimizing it jointly with a restricted parameterization of the path~\cite{vanloock2013,okuyama2021}. For the bounded-velocity vehicle with a limited field of view, Cristofaro et al.~\cite{cristofaro2017} proved that optimal paths have finitely many switches. To our knowledge, the synthesis for pose-to-pose motion of the differential drive with bounded wheel accelerations and no speed bound has remained open since~\cite{renaud1997,soueres1998}, and the results listed below as contributions have not been reported.

This paper does not provide a complete synthesis. Relative to~\cite{reister1994,renaud1997}, it contributes the following.

\begin{enumerate}
\item \textbf{Analytical structure} (Sections~\ref{sec:pmp}--\ref{sec:words} and Proposition~\ref{prop:crease}). The adjoint variables of the pose are those of the bounded-velocity problem, so the $\eta$-line of~\cite{balkcom2002} persists, and the switching functions are time integrals of signed wheel distances from it. An integral identity for rest-to-rest extremals shows that every extremal along which the vehicle moves is normal. With it we prove that every time-optimal rest-to-rest control is bang-bang with finitely many switches, which settles the question left open in~\cite{renaud1997,soueres1998} for rest-to-rest motion. We enumerate the patterns of switches completely, give an exact test for which of them can bring both wheels back to rest, and prove two theorems that exclude patterns according to the angle through which the vehicle turns. We also prove the first-order behaviour of the optimal time next to the line of straight motions, where it has a crease, with no assumption on the structure of the optimum.
\item \textbf{Certified lower bounds on the number of switches} (Section~\ref{sec:cert}). A computer-assisted proof that the goals $(30b,0,2\pi/3)$ and $(12b,0,\pi)$ require at least six switches, so that no rule with five switches or fewer holds for all goals.
\item \textbf{A numerical candidate synthesis, with checks and comparisons} (Sections~\ref{sec:method}--\ref{sec:zheng}). Structures, sign patterns and times of the fastest trajectories found for goals in the square $|x_g|,|y_g|\le6b$, checked against the maximum principle, elementary bounds, symmetry and a structure-free direct method; at the sampled goals at distance at most $6b$ from the start they have at most five switches. The boundaries between the regions of this candidate synthesis (Section~\ref{sec:bound}), of three kinds, one known in closed form and two that satisfy equations in the switching functions and are traced by continuation. A numerical map of where the fastest trajectories found begin to have six switches, between $6b$ and $12b$, and the structures found along rays out to $300b$ (Section~\ref{sec:far}). Comparisons with~\cite{reister1994,renaud1997} (Sections~\ref{sec:rp} and~\ref{sec:rf}): we reproduce their published values and show that at the example configuration of~\cite{renaud1997} a six-sequence extremal is faster than the seven-sequence candidate. And a test of the four-switch assumption of~\cite{zheng1999} with prescribed non-zero final velocities (Section~\ref{sec:zheng}), in which the fastest trajectory found has five or six switches at 46 of 180 randomly drawn targets.
\end{enumerate}
The picture that results differs from the bounded-velocity one in a basic way. There, four actions suffice for every pair of configurations~\cite{balkcom2002}. Here the number of wheel switches depends on the distance: in our computations, four for most goals near the start, five in a region around it, and six or more beyond about seven half-wheelbases, the last with a proof at two goals. The units of these counts differ. We count individual wheel switches throughout; a trajectory with $n$ wheel switches, of which $j$ pairs are simultaneous, has $n-j+1$ intervals of constant control, the `sequences' of~\cite{renaud1997}, and an action of~\cite{balkcom2002} is a straight segment or a turn in place.

\paragraph{Levels of evidence} The results are of three kinds, which we keep apart. (i)~\emph{Proved statements}: the lemmas, propositions and theorems of Sections~\ref{sec:chatter}--\ref{sec:words}, Proposition~\ref{prop:crease} and the first three appendices. (ii)~\emph{Computer-assisted statements}: Theorem~\ref{thm:cert} and Proposition~\ref{prop:cert12}, which rest on interval-arithmetic computations. Their programs, inputs and outputs are available from the author (see Data availability); they are proofs to the extent that these programs and the arithmetic they rely on are correct, and they have been rerun and tested but not checked by a proof assistant. (iii)~\emph{Numerical observations}: everything else in Sections~\ref{sec:method}--\ref{sec:zheng}. There the \emph{best candidate} for a goal is the fastest trajectory found by a multistart local search, checked against necessary conditions. Its time, written $\That$, is a numerical upper estimate of the optimal time $T^*$: the trajectory reaches the goal to the terminal accuracy reported in Section~\ref{sec:method}, not exactly, and nothing proves that $\That$ equals $T^*$. When we report that a best candidate has $n$ switches, the same search restricted to fewer switches returned only slower trajectories; this is an observation about the goal sampled, and statements about regions of goals are statements about the goals sampled. Section~\ref{sec:known} summarizes, in the present notation, the results of~\cite{reister1994,renaud1997} on which the numerical method relies, and \ref{app:singular} gives a short proof of the one on singular arcs.

\section{Problem statement}

Let $(x,y)$ be the position of the midpoint of the axle, $\theta$ the heading, $\omega_1$ and $\omega_2$ the rim speeds of the left and right wheels, and $b$ half the distance between the wheels. The controls are the wheel accelerations $a_1,a_2$:
\begin{equation}\label{eq:model}
\dot x = v\cos\theta,\quad \dot y = v\sin\theta,\quad \dot\theta=\omega,\quad \dot\omega_1=a_1,\quad \dot\omega_2=a_2,\qquad |a_i|\le 1,
\end{equation}
\begin{equation}
v=\frac{\omega_1+\omega_2}{2},\qquad \omega=\frac{\omega_2-\omega_1}{2b}.
\end{equation}
Here $\omega_1,\omega_2$ are linear speeds of the wheel rims, while $\omega$ without index is the turning rate of the body. The acceleration bound is normalized to one by the choice of time unit. Wheel speeds are not bounded. The vehicle starts at rest at the origin with heading zero and must reach a goal pose at rest in minimum time $T$:
\begin{equation}\label{eq:bc}
q(0)=(0,0,0,0,0),\qquad q(T)=(x_g,y_g,\theta_g,0,0).
\end{equation}
The heading is a real number in~\eqref{eq:model}. We consider two versions of the terminal condition: \emph{heading modulo $2\pi$}, in which $\theta(T)\equiv\theta_g\pmod{2\pi}$ suffices, and \emph{fixed heading}, in which $\theta(T)=\theta_g$ exactly, as in~\cite{renaud1997}. Unless stated otherwise, results are for heading modulo $2\pi$. The model coincides with those of~\cite{reister1994,renaud1997} up to units.

\paragraph{Scaling} If a trajectory is admissible for half-wheelbase $b$, then scaling $x$, $y$ and $b$ by $\kappa$, wheel speeds by $\sqrt\kappa$, and time by $\sqrt\kappa$ gives an admissible trajectory. We therefore take $b=1$ in computations: lengths are in units of $b$ and optimal times scale as $\sqrt b$.

\paragraph{Relation to the bounded-velocity model} With an acceleration bound $A$, all times scale as $1/\sqrt A$ and vanish as $A\to\infty$. The model~\eqref{eq:model} is therefore not a perturbation of the bounded-velocity model; the latter is the limit of a model with both speed and acceleration bounds, which we do not treat.

\paragraph{Absence of a speed bound} Leaving the wheel speeds unbounded is the convention of the works that this paper continues: the model introduced in~\cite{jacobs1991}, as reported in~\cite{fleury1993,soueres1998}, and those of~\cite{reister1994,renaud1997,zheng1999} bound the wheel accelerations only. More recent work on acceleration-bounded vehicles usually adds a speed limit~\cite{klancar2019,klancar2020,benasher2022,benasher2026}. We keep the original model, for which the questions answered here were posed. Its results apply unchanged to a vehicle with a wheel-speed limit $\omega_{\max}$ at every goal with $T^*\le2\omega_{\max}$, since no rest-to-rest motion of that duration can reach the limit; for longer motions the limit matters, and Section~\ref{sec:disc} discusses what is then to be expected.

\paragraph{Force-limited vehicles} The same equations describe dynamic models in which the two motors deliver bounded forces or torques and wheel inertia and friction are neglected. If $\dot v=\alpha(g_1+g_2)$ and $\dot\omega=\beta(g_2-g_1)$ with motor inputs $|g_i|\le g_{\max}$, the quantities $\tilde\omega_{1,2}=v\mp(\alpha/\beta)\,\omega$ satisfy $\dot{\tilde\omega}_i=2\alpha g_i$, which is~\eqref{eq:model} with acceleration bound $2\alpha g_{\max}$ and half-wheelbase $b_{\mathrm{eff}}=\alpha/\beta$. For a rigid vehicle of mass $m$ whose centre of mass is at the axle midpoint, with moment of inertia $J$ about it, driven by traction forces at the wheels, $\alpha=1/m$ and $\beta=b/J$, so $b_{\mathrm{eff}}=J/(mb)$. The two points of the axle line at distance $b_{\mathrm{eff}}$ from the midpoint then play the role of the wheels, and all results below apply with lengths in units of $b_{\mathrm{eff}}$. The quantities $\tilde\omega_i$ are the speeds of these two points; they are not the rim speeds of the physical wheels unless $b_{\mathrm{eff}}=b$. A torque-controlled model of this kind is used in~\cite{poonawala2017}, and~\cite{fleury1993} already remarked that the bang arcs are those of any system controlled by bounded linear and angular accelerations.

\paragraph{Existence} The system is controllable between rest configurations: turn to face the goal, drive to it, and turn to the goal heading, each move accelerating for half its duration and braking for the other half. The control set is compact and convex, the dynamics are affine in the controls, and on $[0,T]$ the states remain in a compact set because $|\omega_i|\le T$. Filippov's theorem~\cite{cesari1983} then gives a measurable time-optimal control.

\section{Necessary conditions}\label{sec:pmp}

Let $\lambda=(\lambda_1,\lambda_2,\lambda_3)$ be the adjoint variables of $(x,y,\theta)$ and $\mu_1,\mu_2$ those of $(\omega_1,\omega_2)$. Following the conventions of~\cite{balkcom2002}, define the vector fields
\[
f_1=\begin{pmatrix}\tfrac12\cos\theta\\ \tfrac12\sin\theta\\ -\tfrac1{2b}\end{pmatrix},\qquad
f_2=\begin{pmatrix}\tfrac12\cos\theta\\ \tfrac12\sin\theta\\ \tfrac1{2b}\end{pmatrix},\qquad
f_3=[f_1,f_2]=\begin{pmatrix}\tfrac1{2b}\sin\theta\\ -\tfrac1{2b}\cos\theta\\ 0\end{pmatrix},
\]
and $\varphi_i=\langle\lambda,f_i\rangle$ for $i=1,2,3$. The Hamiltonian is
\begin{equation}
H=\omega_1\varphi_1+\omega_2\varphi_2+\mu_1a_1+\mu_2a_2 .
\end{equation}
The maximum principle~\cite{pontryagin1962} states that along an optimal trajectory there is a nontrivial adjoint $(\lambda,\mu)$ such that the control minimizes $H$ almost everywhere and the minimized Hamiltonian equals a constant $-\lambda_0\le 0$.

\paragraph{Adjoint equations} The adjoint equations and the bang-bang control law below were derived in~\cite{reister1994,renaud1997}; what we add is their relation to the bounded-velocity problem. The equations for $\lambda$ coincide with those of the bounded-velocity problem because the pose kinematics are the same. Hence
\begin{equation}
\lambda=(c_1,\;c_2,\;\eta(x,y)),\qquad \eta(x,y)=c_1y-c_2x+c_3,
\end{equation}
with constants $c_1,c_2,c_3$. When $c_1,c_2$ are not both zero, the zero set of $\eta$ is a line, the \emph{$\eta$-line}, and $\eta$ is a scaled signed distance from it. The remaining adjoints satisfy $\dot\mu_i=-\partial H/\partial\omega_i$:
\begin{equation}\label{eq:mudot}
\dot\mu_1=-\varphi_1,\qquad \dot\mu_2=-\varphi_2 .
\end{equation}

\paragraph{Control law} Minimizing $H$ gives
\begin{equation}\label{eq:law}
a_i=-\sign(\mu_i)\quad\text{wherever }\mu_i\ne0 .
\end{equation}

\begin{figure}[!htb]\centering
\includegraphics[width=\textwidth]{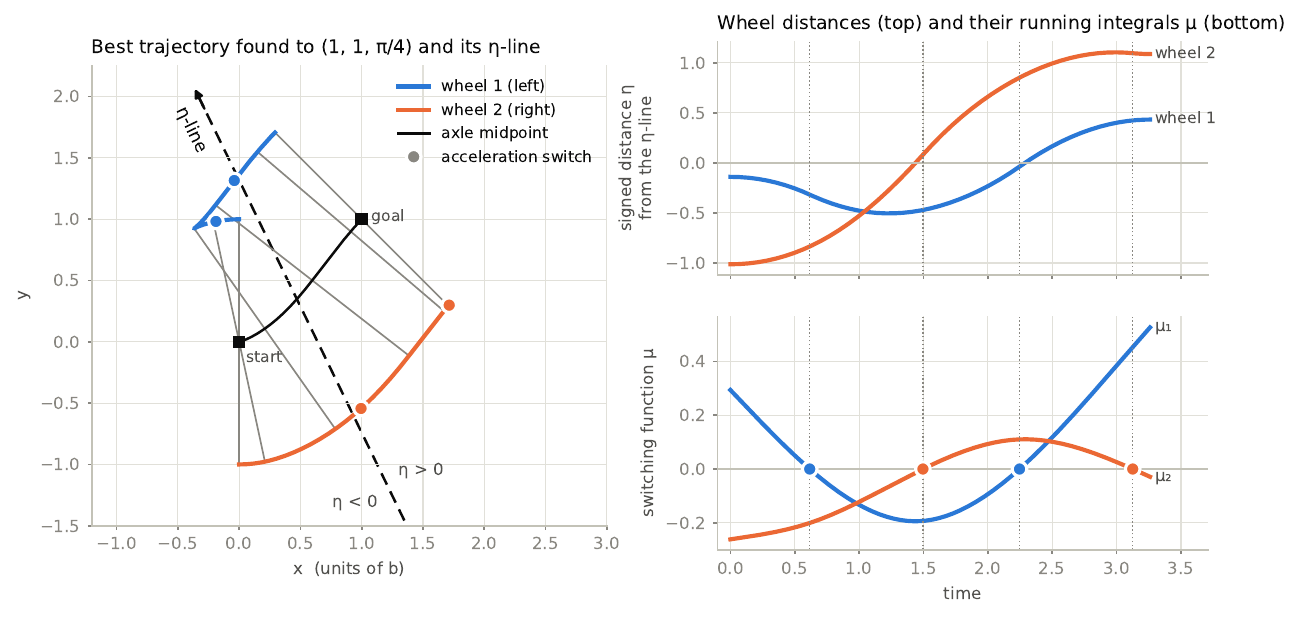}
\caption{The switching law on the best candidate for the goal $(1,1,\pi/4)$, $b=1$, with the adjoint recovered by the test of Section~\ref{sec:known} and normalized so that $\eta$ is a distance. Left: wheel paths, axle at six times, and the $\eta$-line; dots mark where each wheel's acceleration switches. Right: signed distances of the wheels from the $\eta$-line (top) and the switching functions $\mu_1=\mu_1(0)+\int\eta(\text{wheel 2})/2b$ and $\mu_2=\mu_2(0)-\int\eta(\text{wheel 1})/2b$ (bottom). Each wheel's acceleration switches where its $\mu$ crosses zero.}\label{fig:eta}
\end{figure}

\paragraph{Geometric form} Let $(x_1,y_1)=(x-b\sin\theta,\;y+b\cos\theta)$ and $(x_2,y_2)=(x+b\sin\theta,\;y-b\cos\theta)$ be the wheel positions. As in~\cite{balkcom2002}, $\varphi_1=-\eta(x_2,y_2)/2b$ and $\varphi_2=\eta(x_1,y_1)/2b$, so that
\begin{equation}\label{eq:geo}
\dot\mu_1=\frac{1}{2b}\,\eta(x_2,y_2),\qquad \dot\mu_2=-\frac{1}{2b}\,\eta(x_1,y_1).
\end{equation}
In the bounded-velocity problem a wheel's speed switches when the other wheel touches the $\eta$-line. Here a wheel's \emph{acceleration} switches when $\mu_i$ changes sign, and $\mu_i(t)$ is its initial value $\mu_i(0)$ plus the \emph{accumulated} signed distance of the other wheel from the $\eta$-line, divided by $\pm2b$. The initial values are part of the adjoint and are not zero in general, so the accumulated distance alone does not decide the switch. Figure~\ref{fig:eta} shows this on a best candidate.

\paragraph{First integral} Substituting~\eqref{eq:law} into $H$,
\begin{equation}\label{eq:H}
\omega_1\varphi_1+\omega_2\varphi_2-|\mu_1|-|\mu_2|=-\lambda_0 .
\end{equation}
At the rest endpoints $|\mu_1|+|\mu_2|=\lambda_0$.

\paragraph{Higher derivatives} The identities $\dot\varphi_1=-\omega_2\varphi_3$, $\dot\varphi_2=\omega_1\varphi_3$ and $\dot\varphi_3=(\omega_2-\omega_1)(\varphi_1+\varphi_2)/4b^2$ of~\cite{balkcom2002} depend only on the pose kinematics and on $\lambda$, and so remain valid. With~\eqref{eq:mudot},
\begin{equation}\label{eq:mudd}
\ddot\mu_1=\omega_2\varphi_3,\qquad \ddot\mu_2=-\omega_1\varphi_3 ,
\end{equation}
\begin{equation}\label{eq:muddd}
\dddot\mu_1=a_2\varphi_3+\frac{\omega_2(\omega_2-\omega_1)(\varphi_1+\varphi_2)}{4b^2}\quad\text{a.e.}
\end{equation}
Each $\mu_i$ is therefore $C^2$ with Lipschitz second derivative. The function $\varphi_3$ is proportional to the sine of the heading relative to the $\eta$-line, and $(\varphi_1+\varphi_2)^2+(2b\varphi_3)^2=c_1^2+c_2^2$.

\section{Geometry of bang arcs}\label{sec:arcs}

The paths traced under bang controls are known~\cite{jacobs1991,fleury1993,soueres1998,laumond1998}: clothoids for opposite accelerations and involutes of circles for equal ones. We restate them in the present notation, with their degenerate cases, because the numerical method relies on their closed forms. On an interval where $a_1$ and $a_2$ are constant at $\pm1$, let $v_0,\omega_0$ be the forward and angular speeds at its start and $t$ the elapsed time. Table~\ref{tab:arcs} lists the four cases.

\begin{table}[H]\centering
\caption{Path of the axle midpoint on a bang arc.}\label{tab:arcs}
\begin{tabular}{cccl}
\toprule
$(a_1,a_2)$ & $v(t)$ & $\omega(t)$ & Path\\
\midrule
$(+1,+1)$ & $v_0+t$ & $\omega_0$ & involute of a circle of radius $1/\omega_0^2$; a line if $\omega_0=0$\\
$(-1,-1)$ & $v_0-t$ & $\omega_0$ & involute of a circle of radius $1/\omega_0^2$; a line if $\omega_0=0$\\
$(-1,+1)$ & $v_0$ & $\omega_0+t/b$ & clothoid; a turn in place if $v_0=0$\\
$(+1,-1)$ & $v_0$ & $\omega_0-t/b$ & clothoid; a turn in place if $v_0=0$\\
\bottomrule
\end{tabular}
\end{table}

For equal accelerations $\sigma=\pm1$ the radius of curvature $\rho=v/\omega_0$ satisfies $d\rho/d\theta=\sigma/\omega_0^2$, which characterizes the involute of a circle of radius $1/\omega_0^2$, and
\[
x(t)=x_0+\left[\frac{v\sin\theta}{\omega_0}+\frac{\sigma\cos\theta}{\omega_0^2}\right]_0^t,\qquad
y(t)=y_0+\left[-\frac{v\cos\theta}{\omega_0}+\frac{\sigma\sin\theta}{\omega_0^2}\right]_0^t .
\]
For opposite accelerations the speed is constant, the arc length is $s=v_0t$, and the curvature $\omega/v_0$ is linear in $s$ with slope $\pm1/(bv_0^2)$: a clothoid. The position is an integral of $(\cos\theta,\sin\theta)$ with $\theta$ quadratic in $t$, expressible with Fresnel integrals. Consequently, for a fixed sequence of switches the final state is a closed-form function of the switch times, as observed in~\cite{renaud1997}, where the expressions were generated symbolically.

\section{Known structural results used here}\label{sec:known}

\paragraph{Singular arcs}\label{sec:singular} Reister and Pin~\cite{reister1994} proved that singular solutions are either inadmissible or bang-bang. In the present notation (a proof is given in \ref{app:singular}): if $\mu_1\equiv0$ on an interval of an optimal trajectory, then on that interval wheel~2 lies on the $\eta$-line, the heading is parallel to the $\eta$-line, and the vehicle moves straight with $a_1=a_2=\pm1$ and at most one sign change; symmetrically for $\mu_2$. We call this the \emph{singular geometry}. Optimal controls therefore take the values $\pm1$ almost everywhere. Because the singular control lies on the boundary of the control set, results that exclude or force chattering at junctions between bang-bang and singular arcs~\cite{kelley1967,zelikin1994,sussmann1997}, which concern interior singular controls, do not apply directly.

\paragraph{Switch-time parameterization and extremality test}\label{sec:param} Assume both accelerations are $\pm1$ with finitely many switches, $k_i\ge1$ on wheel $i$; a trajectory with $n=k_1+k_2$ switches has $n+1$ \emph{sequences} in the terminology of~\cite{renaud1997} when no two switches coincide, and one fewer for each pair of simultaneous switches. Each wheel spends $T/2$ at each bound~\cite{reister1994}, so $k_1+k_2-1$ parameters remain against three pose conditions~\cite{renaud1997}: four-switch structures, $(k_1,k_2)\in\{(2,2),(1,3),(3,1)\}$, have isolated solutions for a generic goal, and five-switch structures form one-parameter families. By~\eqref{eq:geo},
\[
\mu_1(t)=\mu_1(0)+\frac1{2b}\Bigl(c_1\!\int_0^t\! y_2-c_2\!\int_0^t\! x_2+c_3t\Bigr),\qquad
\mu_2(t)=\mu_2(0)-\frac1{2b}\Bigl(c_1\!\int_0^t\! y_1-c_2\!\int_0^t\! x_1+c_3t\Bigr)
\]
are linear in $u=(c_1,c_2,c_3,\mu_1(0),\mu_2(0))$, and a candidate is extremal if and only if some $u\ne0$ gives $\mu_i=0$ at every switch of $a_i$ and $a_i\mu_i\le0$ elsewhere~\cite{reister1994,renaud1997}. The switch conditions form a linear system $Au=0$ with one row per switch, which requires a rank deficiency when $n\ge5$. This condition is exact. The \emph{extremality test} used in the computations approximates it in two steps: the null space of $A$ is taken as the span of the right singular vectors with singular values below $10^{-4}$ times the largest, and a linear program then looks for a vector in it that satisfies the sign conditions at sample points along the trajectory. Section~\ref{sec:method} specifies the test and its limits; it is a numerical check of necessary conditions, not a certificate.

\section{Finite switching}\label{sec:chatter}

Renaud and Fourquet~\cite{renaud1997} noted that nothing precluded extremals with infinitely many switches, and~\cite{soueres1998} that the finiteness of the number of switches was open. For rest-to-rest optima it can be settled. The key is an integral identity that makes every moving extremal normal: an accumulation of switches of one wheel would need its switching function to degenerate together with two of the adjoint components, and normality then keeps the other switching function away from zero, which fixes the other control nearby. Throughout, statements about controls hold up to sets of measure zero, and $S=\varphi_1+\varphi_2=c_1\cos\theta+c_2\sin\theta$.

\begin{lemma}[Integral identity]\label{lem:normal}
Every extremal with $\omega_i(0)=\omega_i(T)=0$ satisfies
\begin{equation}\label{eq:identity}
\lambda_0T=2\int_0^T\bigl(|\mu_1(t)|+|\mu_2(t)|\bigr)\dd t .
\end{equation}
Consequently a rest-to-rest extremal is abnormal ($\lambda_0=0$) if and only if the vehicle does not move along it. In particular, every time-optimal rest-to-rest trajectory with $T>0$ is normal.
\end{lemma}
\begin{proof}
By~\eqref{eq:mudot}, an integration by parts, the rest conditions and~\eqref{eq:law},
\[
\int_0^T\omega_i\varphi_i\dd t=-\int_0^T\omega_i\dot\mu_i\dd t=-\bigl[\omega_i\mu_i\bigr]_0^T+\int_0^Ta_i\mu_i\dd t=-\int_0^T|\mu_i|\dd t .
\]
Integrating~\eqref{eq:H} over $[0,T]$ gives~\eqref{eq:identity}. If $\lambda_0=0$, then $\mu_1\equiv\mu_2\equiv0$ by continuity, hence $\varphi_1\equiv\varphi_2\equiv0$. The vector fields $f_1,f_2,f_3$ are linearly independent at every pose, so nontriviality of the adjoint requires $\varphi_3\ne0$ at every time. Then $\dot\varphi_1=-\omega_2\varphi_3=0$ and $\dot\varphi_2=\omega_1\varphi_3=0$ force $\omega_1\equiv\omega_2\equiv0$, and the vehicle does not move. Conversely, if the vehicle does not move, then $a_1=a_2=0$ almost everywhere, so $\mu_1\equiv\mu_2\equiv0$ by~\eqref{eq:law} and continuity, and~\eqref{eq:identity} gives $\lambda_0=0$. Finally, a time-optimal trajectory with $T>0$ cannot be stationary: its goal would be the start, which is reached in zero time.
\end{proof}
Stationary abnormal extremals do exist for every $T>0$: the vehicle stays at the start with $a_1=a_2=0$, $\mu_1\equiv\mu_2\equiv0$, $\lambda_0=0$ and $(c_1,c_2,c_3)=(0,1,0)$, for which the $\eta$-line is the axle line and $\varphi_1=\varphi_2=0$. They are extremals of the problem whose goal is the start and play no role for optimal trajectories. We call an extremal \emph{nonstationary} if the vehicle moves along it; by the lemma these are exactly the normal rest-to-rest extremals. The identity is special to rest at both ends; with non-zero terminal speeds a boundary term remains, and neither the lemma nor Theorem~\ref{thm:finite} is claimed in that case.

\begin{lemma}\label{lem:pose}
For a nonstationary rest-to-rest extremal, $(c_1,c_2,c_3)\ne0$.
\end{lemma}
\begin{proof}
Otherwise both $\mu_i$ are constant, and by Lemma~\ref{lem:normal} and~\eqref{eq:H} at $t=0$ at least one is non-zero. The corresponding acceleration is constant, which contradicts rest at both ends.
\end{proof}

\begin{lemma}\label{lem:acc}
If the zeros of $\mu_1$ accumulate at $t^*\in[0,T]$, then
$\mu_1(t^*)=0$, $\varphi_1(t^*)=0$ and $\omega_2(t^*)\varphi_3(t^*)=0$.
\end{lemma}
\begin{proof}
$\mu_1$ is $C^2$. By Rolle's theorem the zeros of $\dot\mu_1$ and of $\ddot\mu_1$ also accumulate at $t^*$; conclude by continuity,~\eqref{eq:mudot} and~\eqref{eq:mudd}. The argument is one-sided at $t^*=0$ and $t^*=T$.
\end{proof}

\begin{lemma}[Heading not parallel to the $\eta$-line]\label{lem:casea}
On a nonstationary rest-to-rest extremal, the zeros of $\mu_1$ cannot accumulate at a time $t^*$ with $\varphi_3(t^*)\ne0$.
\end{lemma}
\begin{proof}
By Lemma~\ref{lem:acc}, $\mu_1(t^*)=\varphi_1(t^*)=0$ and $\omega_2(t^*)=0$, so~\eqref{eq:H} gives $|\mu_2(t^*)|=\lambda_0$, which is positive by Lemma~\ref{lem:normal}. Hence $a_2$ is constant near $t^*$, and by~\eqref{eq:muddd} $\dddot\mu_1$ is continuous there with $\dddot\mu_1(t^*)=a_2\varphi_3(t^*)\ne0$. Since $\mu_1$, $\dot\mu_1$ and $\ddot\mu_1$ vanish at $t^*$, the zero of $\mu_1$ at $t^*$ is isolated.
\end{proof}

\begin{lemma}[Heading parallel to the $\eta$-line]\label{lem:caseb}
On a nonstationary rest-to-rest extremal, suppose $\mu_1(t^*)=\varphi_1(t^*)=\varphi_3(t^*)=0$. Then on each side of $t^*$ the zero set of $\mu_1$ near $t^*$ is an interval with endpoint $t^*$, possibly reduced to $t^*$.
\end{lemma}
\begin{proof}
At $t^*$ we have $\varphi_2=S$, and $S(t^*)\ne0$: otherwise $\varphi_1=\varphi_2=\varphi_3=0$ there, contradicting Lemma~\ref{lem:pose}. Thus $\dot\mu_2(t^*)\ne0$, so $\mu_2$ has at most a simple zero at $t^*$ and $a_2$ equals a constant $\sigma=\pm1$ on each side of $t^*$, close to it.

Fix one side. The difference $\omega_2-\omega_1$ has derivative $\sigma-a_1$, which is non-negative if $\sigma=1$ and non-positive if $\sigma=-1$; being monotone, it does not change sign on that side close to $t^*$, that is, it is non-negative throughout or non-positive throughout, and may vanish; the same then holds for $\theta(t)-\theta(t^*)$. Since $\varphi_3(t^*)=0$, the vector $(c_1,c_2)$ is parallel to the heading at $t^*$, and
\[
\varphi_3(t)=\frac{S(t^*)}{2b}\,\sin\bigl(\theta(t)-\theta(t^*)\bigr),
\]
which therefore does not change sign either, as long as $|\theta(t)-\theta(t^*)|<\pi$. The function $\omega_2(t)=\omega_2(t^*)+\sigma(t-t^*)$ has a constant sign on that side close to $t^*$. Hence $\ddot\mu_1=\omega_2\varphi_3$ is non-negative throughout or non-positive throughout there. With $\mu_1(t^*)=\dot\mu_1(t^*)=0$, $\mu_1$ is convex or concave on that side and tangent to zero at $t^*$, so its zero set is an interval with endpoint $t^*$.
\end{proof}

\begin{theorem}[Finite switching]\label{thm:finite}
Every time-optimal control for~\eqref{eq:model}--\eqref{eq:bc} with $T>0$ coincides almost everywhere with a control that takes the values $a_i=\pm1$ and has finitely many switches.
\end{theorem}
\begin{proof}
An optimal control exists and satisfies the maximum principle. Since $T>0$ the extremal is nonstationary, so $\lambda_0>0$ by Lemma~\ref{lem:normal} and Lemmas~\ref{lem:pose}--\ref{lem:caseb} apply. Where $\mu_i\ne0$ the control $a_i$ is given by~\eqref{eq:law}. Let $t^*$ be an accumulation point of the zero set of $\mu_1$. By Lemmas~\ref{lem:acc} and~\ref{lem:casea}, $\mu_1(t^*)=\varphi_1(t^*)=\varphi_3(t^*)=0$, and by Lemma~\ref{lem:caseb} the zero set is, on each side of $t^*$ and close to it, an interval with endpoint $t^*$. Every point of the zero set thus has a neighbourhood in which the zero set is a point or an interval, and by compactness of $[0,T]$ the zero set is a finite union of points and closed intervals. The same holds for $\mu_2$. On an interval of zeros of $\mu_1$, Proposition~\ref{prop:singular} (stated in Section~\ref{sec:known} and proved in \ref{app:singular}) gives $a_1=a_2=\pm1$ with at most one sign change, and symmetrically for $\mu_2$. The control is therefore piecewise constant with values $\pm1$ and finitely many discontinuities.
\end{proof}

\begin{remark}
The theorem bounds the number of switches of each optimum, not of all optima at once. Section~\ref{sec:far} shows that the number required is larger far from the start than near it.
\end{remark}

\section{Elementary bounds and exact families}\label{sec:bounds}

Let $d$ be the distance to the goal position and $\Delta\in[0,\pi]$ the smallest rotation to the goal heading. Rest at both ends and $|\dot\omega_i|\le1$ give $|\omega_i(t)|\le\min(t,T-t)$, and $|v|+b|\omega|=\max(|\omega_1|,|\omega_2|)$. Integrating, every rest-to-rest trajectory of duration $T$ that reaches the goal position and turns through the net angle $\Theta=\theta(T)-\theta(0)$ satisfies
\begin{equation}\label{eq:lbtheta}
d+b|\Theta|\ \le\ \int_0^T\bigl(|v|+b|\omega|\bigr)\dd t\ \le\ \frac{T^2}{4},\qquad\text{that is,}\qquad T\ \ge\ 2\sqrt{d+b|\Theta|}.
\end{equation}
With heading modulo $2\pi$ we have $|\Theta|\ge\Delta$, hence
\begin{equation}\label{eq:lb}
T^*\ \ge\ 2\sqrt{d+b\Delta}\ \ge\ \max\bigl(2\sqrt d,\ 2\sqrt{b\Delta}\bigr),
\end{equation}
and with fixed heading the same holds with $|\theta_g|$ in place of $\Delta$. The bound~\eqref{eq:lbtheta} also limits the turns that can compete. If a trajectory of duration $U$ to the goal is known, a trajectory that is at least as fast turns through $\Theta=\theta_g+2\pi\ell$ with
\begin{equation}\label{eq:lifts}
|\theta_g+2\pi\ell|\ \le\ \frac{U^2/4-d}{b},
\end{equation}
which leaves finitely many integers $\ell$; we call them the \emph{admitted lifts} of the heading. The bound~\eqref{eq:lb} is attained for goals straight ahead or behind with unchanged heading ($T^*=2\sqrt d$) and for pure rotations ($T^*=2\sqrt{b\Delta}$). Turning, driving and turning with intermediate stops gives
\begin{equation}\label{eq:ub}
T^*\ \le\ 2\sqrt d+2\sqrt{2\pi b}.
\end{equation}
Indeed, the vehicle may travel forwards or backwards, and for one of the two choices the magnitudes $\alpha_1,\alpha_2$ of the two rotations have sum at most $\pi$; the three moves then take $2\sqrt{b\alpha_1}+2\sqrt d+2\sqrt{b\alpha_2}\le2\sqrt d+2\sqrt{2b(\alpha_1+\alpha_2)}$ by the Cauchy--Schwarz inequality. The bound uses the freedom of the heading modulo $2\pi$ and does not hold uniformly for a prescribed real heading. The gap between~\eqref{eq:lb} and~\eqref{eq:ub} is bounded independently of $d$. Because costs grow as square roots, stopping is expensive: splitting a straight move in two with a stop multiplies its duration by $\sqrt2$. The identity $t=s+b\sigma$ that underlies the pruning arguments of~\cite{balkcom2002} has no analogue here.

\paragraph{Symmetries} Exchanging forward and backward motion, $(a_1,a_2)\mapsto(-a_2,-a_1)$, exchanging left and right, $(a_1,a_2)\mapsto(a_2,a_1)$, and time reversal, $(a_1,a_2)(t)\mapsto(-a_1,-a_2)(T-t)$, preserve admissibility, rest at both ends, and $T$. They act on configurations as the three symmetries of~\cite{balkcom2002}. In the present coordinates the first gives $T^*(x,y,\theta)=T^*(-x,-y,\theta)$, the second $T^*(x,y,\theta)=T^*(x,-y,-\theta)$, and time reversal gives $T^*(x,y,\theta)=T^*(x\cos\theta+y\sin\theta,\;x\sin\theta-y\cos\theta,\;\theta)$. Each slice of constant goal heading is therefore symmetric under the point reflection through the start and under the reflections in the two lines through the start at angles $\theta/2$ and $\theta/2+\pi/2$. A goal on one of these lines is fixed by a symmetry, so its optimal trajectory is either mapped to itself or is one of a pair. For $\theta_g=0$ every goal is fixed by the composition of the last two symmetries, and for $\theta_g\equiv\pi$ by time reversal composed with the first two: at these headings optimal trajectories that are not self-symmetric come in pairs at every goal. The left--right exchange reverses the sign of the net turn $\Theta$ and the other two symmetries preserve it, so both compositions map a trajectory with turn $\Theta$ to one with turn $-\Theta$ to the same goal.

\section{Switch patterns}\label{sec:words}

By Theorem~\ref{thm:finite} an optimal control is described by finitely many data: the initial signs $(\sigma_1,\sigma_2)$ of the two accelerations, the numbers of switches $(k_1,k_2)$, the order in which the wheels switch, and the durations. This section enumerates the first three and excludes some of them.

\paragraph{Coarse patterns} A \emph{coarse pattern} is a count pair with initial signs, written $k_1|k_2$ as before. With $n=k_1+k_2$ switches and $k_i\ge1$ there are $4(n-1)$ of them, hence 40 with at most five switches. The three symmetries of Section~\ref{sec:bounds} generate a group of order eight that acts on patterns; time reversal sends $\sigma_i$ to $(-1)^{k_i+1}\sigma_i$, so it identifies equal and opposite initial signs when $n$ is odd. The 40 patterns form nine classes: two for $1|1$ (straight line and turn in place), one for $1|2$ and $2|1$, two for $2|2$, two for $1|3$ and $3|1$, one for $1|4$ and $4|1$, and one for $2|3$ and $3|2$.

\paragraph{Event words} A coarse pattern does not say in which order the wheels switch. We record the order in a word over three letters: \texttt{1} when wheel~1 switches, \texttt{2} when wheel~2 switches, and \texttt{B} when both switch at the same instant. A word of length $m$ with $j$ letters \texttt{B} has $m+j$ switches and $m+1$ intervals of constant control. Every finite bang-bang control with intervals of positive length has exactly one word and one pair of initial signs.

\begin{lemma}[Rest feasibility]\label{lem:feasible}
A word admits positive durations of all its intervals for which both wheels start and end at rest if and only if the pairs $(a_1,a_2)$ taken on its intervals are either all four corners of the square $\{-1,1\}^2$ or exactly two opposite corners.
\end{lemma}
\begin{proof}
Let $P_{\pm\pm}$ be the total time spent at each corner. Rest at both ends means that each wheel spends equal times at $+1$ and $-1$: $P_{++}+P_{+-}=P_{-+}+P_{--}$ and $P_{++}+P_{-+}=P_{+-}+P_{--}$, that is, $P_{++}=P_{--}$ and $P_{+-}=P_{-+}$. A corner that is visited needs positive total time and one that is not has none, so opposite corners are visited together or not at all. Conversely, give each visited corner the same total time and divide it among its visits.
\end{proof}
For example, the pattern $1|1$ is feasible only with the single word \texttt{B}: the words \texttt{12} and \texttt{21} visit three corners. Table~\ref{tab:words} lists the feasible words with at most five switches. With the four initial sign pairs they give 192 feasible signed words out of 432, in 29 classes under the eight symmetries. Six switches add 404 feasible signed words in 58 classes.

\begin{table}[H]\centering
\caption{Feasible event words with at most five switches. Each allows all four pairs of initial signs.}\label{tab:words}
\small\begin{tabular}{lll}
\toprule
Counts & All switch times distinct & With a simultaneous switch\\
\midrule
$1|1$ & -- & \texttt{B}\\
$1|2$ & \texttt{212} & --\\
$2|1$ & \texttt{121} & --\\
$1|3$ & \texttt{2122}, \texttt{2212} & \texttt{2B2}\\
$2|2$ & \texttt{1212}, \texttt{2121} & \texttt{BB}\\
$3|1$ & \texttt{1121}, \texttt{1211} & \texttt{1B1}\\
$1|4$ & \texttt{21222}, \texttt{22122}, \texttt{22212} & \texttt{22B2}, \texttt{2B22}\\
$2|3$ & \texttt{12122}, \texttt{12212}, \texttt{12221}, \texttt{21212}, \texttt{21221}, \texttt{22121} & \texttt{122B}, \texttt{12B2}, \texttt{212B}, \texttt{2B21}, \texttt{B212}, \texttt{B221}, \texttt{B2B}\\
$3|2$ & \texttt{11212}, \texttt{12112}, \texttt{12121}, \texttt{21112}, \texttt{21121}, \texttt{21211} & \texttt{121B}, \texttt{1B12}, \texttt{211B}, \texttt{21B1}, \texttt{B112}, \texttt{B121}, \texttt{B1B}\\
$4|1$ & \texttt{11121}, \texttt{11211}, \texttt{12111} & \texttt{11B1}, \texttt{1B11}\\
\bottomrule
\end{tabular}
\end{table}

\begin{proposition}[Joint switches only]\label{prop:joint}
A trajectory whose word consists of $m\ge2$ letters \texttt{B} is not time-optimal.
\end{proposition}
\begin{proof}
Along such a word either $a_1=a_2$ throughout or $a_1=-a_2$ throughout, so the vehicle moves on a straight line or turns in place, and both wheels follow the same scalar motion up to sign. A scalar motion with $|\dot\omega|\le1$ from rest to rest satisfies $|\omega(t)|\le\min(t,T-t)$, so it covers a displacement $|D|\le T^2/4$, with equality only for a single switch at $T/2$. With $m\ge2$ the same displacement is covered faster by a single switch.
\end{proof}
This removes the two classes of \texttt{BB} and leaves 188 signed words in 27 classes.

\paragraph{Exclusions that depend on the turn} Let $\Theta=\theta(T)-\theta(0)\in\mathbb R$ be the angle through which the vehicle actually turns. When the goal heading is given modulo $2\pi$, $\Theta=\theta_g+2\pi\ell$ for an integer $\ell$, and a goal heading in $[-\pi,\pi]$ does not imply $|\Theta|\le\pi$.

\begin{theorem}[Equal initial signs, one switch against three]\label{thm:13}
A time-optimal rest-to-rest trajectory with $|\Theta|\le\pi$ cannot have the structure $1|3$ or $3|1$ with equal initial accelerations of the two wheels and three switches at distinct times on the three-switch wheel.
\end{theorem}
\begin{proof}
By the symmetries of Section~\ref{sec:bounds} it suffices to consider wheel~1 with acceleration $+1$ until $h=T/2$ and $-1$ thereafter, and wheel~2 starting at $+1$ with three switches. Then
\[
 \omega_1(t)=\min(t,2h-t),\qquad -\omega_1(t)\le \omega_2(t)\le \omega_1(t).
\]
Thus the heading is non-increasing. A wheel with three switches that returns to rest spends $h$ at each sign, so its switch times can be written
\begin{equation}\label{eq:threewheel}
h-p,\qquad h-p+q,\qquad h+q,\qquad 0<p,q<h .
\end{equation}
In the centred time $r=t-h$,
\begin{equation}
 \theta(r)=-\frac{(r+p)_+^2-(r+p-q)_+^2-r_+^2+(r-q)_+^2}{2b},
 \qquad \Theta=-\frac{pq}{b}.
 \label{eq:theta13}
\end{equation}
Here $s_+=\max(s,0)$, $0<p,q<h$. The heading is strictly decreasing on $(-p,q)$ and constant outside it. Let $\vartheta=pq/b\in(0,\pi]$.

Define the non-negative tent function
\begin{equation}
 \Lambda(r)=\begin{cases}
 (r+p)/q,&-p\le r\le q-p,\\
 (q-r)/p,&q-p\le r\le q,
 \end{cases}
\end{equation}
and the two complex integrals
\begin{equation}
 I=\int_{-h}^h e^{i\theta(r)}\dd r,\qquad
 J=\int_{-p}^q \Lambda(r)(h-|r|)e^{i\theta(r)}\dd r.
 \label{eq:IJ}
\end{equation}
The function $\Lambda$ is piecewise linear with nodes at the three zeros of $\mu_2$, so two integrations by parts give $\int_{-p}^q \Lambda\ddot\mu_2\dd r=0$. Since $\ddot\mu_2=-\omega_1\varphi_3$ by~\eqref{eq:mudd}, $\omega_1=h-|r|$ and $2b\varphi_3=\Ima(\overline c\,e^{i\theta})$ with $c=c_1+ic_2$, this reads
\begin{equation}
 \Ima(\overline c J)=0.\label{eq:Jnormal}
\end{equation}
By~\eqref{eq:law}, $\mu_2\ge0$ between the first and second switches of wheel~2 and $\mu_2\le0$ between the second and third, and $\mu_2$ vanishes at the three switches. On neither interval is $\mu_2$ identically zero on a subinterval: Proposition~\ref{prop:singular} would give $\omega_1=\omega_2$ there, whereas $\omega_2<\omega_1$ on $(-p,q)$. A $C^2$ function that vanishes at both ends of an interval and is non-negative and not identically zero inside has a negative second derivative somewhere. So $\ddot\mu_2<0$ somewhere in the first of these intervals and $\ddot\mu_2>0$ somewhere in the second: $\varphi_3$ is positive at some time and negative at a later one. If $c=0$, $\mu_2$ would be affine, which is incompatible with three zeros; so $c\ne0$ and, by~\eqref{eq:Jnormal}, $c=\gamma J$ with $\gamma$ real. Along the turn the heading decreases through an interval of length $\vartheta\le\pi$, and $2b\varphi_3=|c|\sin(\theta-\arg c)$ changes from positive to negative only if $\arg c$ lies in that interval of headings. The vector $J$ is a positive combination of unit vectors with those headings, so $\arg J$ lies in the interval and $\arg J+\pi$ does not. Hence $\gamma>0$.

Both accelerations are $+1$ at the start and $-1$ at the end, so~\eqref{eq:H} at the two rest endpoints gives
\[
 (\mu_1+\mu_2)(0)=-\lambda_0,\qquad
 (\mu_1+\mu_2)(T)=\lambda_0.
\]
Since $\dot\mu_1+\dot\mu_2=-S=-\Rea(\overline c\,e^{i\theta})$, integration yields
\begin{equation}
 \Rea(\overline c I)=-2\lambda_0<0.\label{eq:negative}
\end{equation}
with $\lambda_0>0$ by Lemma~\ref{lem:normal}. Lemma~\ref{lem:positive} in \ref{app:positive} shows that $\Rea(I\overline J)>0$ whenever $0<\vartheta\le\pi$. With $c=\gamma J$ and $\gamma>0$ this contradicts~\eqref{eq:negative}.
\end{proof}

\begin{proposition}[One switch against $k$]\label{prop:onewheel}
If, on a rest-to-rest extremal, one wheel has exactly one switch and the other has $k\ge3$ switches at distinct times, then the turn satisfies
\begin{equation}
 |\Theta|>(k-3)\pi.\label{eq:prune}
\end{equation}
In particular, $1|4$ and $4|1$ require $|\Theta|>\pi$, and $1|k$ with $k\ge5$ requires $|\Theta|>2\pi$.
\end{proposition}
\begin{proof}
By symmetry let wheel~1 have the single switch, with $\omega_1=\min(t,T-t)>0$ on $(0,T)$. Rest and the acceleration bound give $|\omega_2|\le\omega_1$, so the heading is monotone. The gap $\omega_1-\omega_2$ is non-decreasing before $T/2$ and non-increasing after it, so it is positive on an open interval and zero outside it: the heading is strictly monotone between a possible initial and a possible final straight piece. The initial piece ends no later than the first switch of wheel~2 and the final one begins no earlier than its last switch. By Rolle's theorem, the $k$ zeros of $\mu_2$ at the switches give at least $k-2$ distinct zeros of $\ddot\mu_2=-\omega_1\varphi_3$ strictly between the first and last switches, hence $k-2$ zeros of $\varphi_3$ at distinct headings. As in the proof of Theorem~\ref{thm:13}, $c\ne0$ and $2b\varphi_3=|c|\sin(\theta-\arg c)$, so consecutive zeros are $\pi$ apart in heading. They span at least $(k-3)\pi$, which is strictly less than the total turn.
\end{proof}

Together, Theorem~\ref{thm:13} and Proposition~\ref{prop:onewheel} settle the patterns in which one wheel switches once, when $|\Theta|\le\pi$: the other wheel has at most three switches, and if it has three it starts with the opposite sign. For such turns 136 signed words in 20 classes remain as candidates.

\begin{remark}
The hypothesis $|\Theta|\le\pi$ in Theorem~\ref{thm:13} cannot simply be dropped. Take $b=1$, $T=8$, both initial accelerations $+1$, wheel~1 switching at $4$ and wheel~2 at $1.5$, $3.9$ and $6.4$. The vehicle turns by $\Theta=-6$ and reaches $(4.8077,\,0.8476)$, and the trajectory passes the extremality test of Section~\ref{sec:known}. It is not optimal when the heading is given modulo $2\pi$: the same position with heading $2\pi-6$ is reached in $T=4.549$. Lemma~\ref{lem:positive} fails for turns slightly larger than $\pi$, so a different argument is needed there. No trajectory of this class is optimal in our computations, including those that turn by more than $\pi$ (Section~\ref{sec:classes}).
\end{remark}

\section{Numerical method}\label{sec:method}

\paragraph{Parameterization} Each wheel is given $K+1$ segments of alternating acceleration with non-negative durations and a chosen initial sign. Zero-length segments are permitted, so a single parameterization contains all structures with at most $K$ switches per wheel. The final state is computed arc by arc using ten-point Gauss--Legendre quadrature on subintervals over which the heading changes by at most $0.75$~rad; on 30 random controls it agrees with an adaptive eighth-order integration to $5\times10^{-14}$.

\paragraph{Optimization} For each goal we minimize $T$ subject to the five terminal conditions with sequential quadratic programming (SLSQP~\cite{kraft1988}, as implemented in SciPy~\cite{virtanen2020}), accepting solutions with constraint violation below $10^{-7}$. With $K=3$ we use eight random initial points for each of the four initial-sign pairs and, for heading modulo $2\pi$, each rotation target ($\theta_g$ and $\theta_g-2\pi$; the single target $0$ for $\theta_g=0$), followed by three sweeps in which every goal is re-solved from the solutions of its four grid neighbours. We then re-solve with $K=5$, starting from the best solution padded with short segments and from one new random point for each sign pair and rotation target. This rerun is a weak test of the cap $K=3$, which cannot represent a wheel with four switches; Section~\ref{sec:verify} reports a stronger one. After convergence, segments shorter than $10^{-7}T$ are removed and equal-sign neighbours merged to obtain the effective structure. The search replaces a stored trajectory only by one that is faster by more than $10^{-9}$, but differences below $10^{-7}$ are not resolved (see the next paragraph): where two trajectories tie within that amount, by symmetry or otherwise, the structure reported is the one the search happened to keep, and we describe gains below $10^{-7}$ as ties.

\paragraph{Terminal accuracy} A stored trajectory reaches its goal only approximately, so its time is an upper bound on the optimal time for the endpoint it reaches, not for the goal itself. Over the 116{,}016 stored trajectories of the grids and rays, the largest terminal residual in position, heading and wheel speeds (with $b=1$) is $7.5\times10^{-8}$; it is below $5\times10^{-13}$ for $99\%$ of them and at most $1.2\times10^{-12}$ on the main grid, the far grid and the rays. A residual and a time have different units, so to compare them we used the Lagrange multipliers of the switch-time problem, which are the first-order sensitivities of the minimum time to the terminal conditions; their magnitude reaches $11.6$ with respect to the goal pose. The sum of the products of their magnitudes with the residuals is at most $4.1\times10^{-8}$, exceeds $10^{-8}$ for five trajectories and is below $4\times10^{-13}$ for $99\%$. This is a first-order estimate and not a validated bound, and it is not available for 262 trajectories with at most three switches or a degenerate Jacobian, among them the straight motions, next to which the optimal time is not differentiable (Proposition~\ref{prop:crease}). It is the reason for treating time differences below $10^{-7}$ as ties. Where we report a smaller difference, both trajectories were first re-solved to terminal residuals of $10^{-13}$ or less, as stated in each case.

\paragraph{Heading lifts} With heading modulo $2\pi$ the turn may be any admitted lift $\Theta=\theta_g+2\pi\ell$ in the sense of~\eqref{eq:lifts}, and the search above covers only $\ell=0$ and $\ell=-1$, or $\ell=0$ alone for $\theta_g=0$. At $\theta_g=0$ the lifts $\ell$ and $-\ell$ are exchanged by a symmetry that fixes every goal, and at $\theta_g=\pi$ the lifts $\ell$ and $-1-\ell$ (Section~\ref{sec:bounds}), so one of each pair suffices. Taking for $U$ the lowest time found, we listed the admitted lifts that the search had not covered, for every stored goal of the grids, the rays and the survey of Section~\ref{sec:farther}, computing the admissible integers $\ell$ from~\eqref{eq:lifts} goal by goal. \LiftText{}

\paragraph{Extremality test as implemented} The trajectory is sampled at steps of at most $2\times10^{-3}$ time units, with every switch time a sample point, using the closed-form arcs; the integrals in $\mu_i$ are accumulated by the trapezoidal rule, which gives $\mu_i$ at each sample as a linear form in the vector $u$ of Section~\ref{sec:known}. \emph{Rank.} The matrix $A$ has the coefficients of that form at each switch of wheel $i$ as a row, and its numerical null space $N$ is spanned by the right singular vectors whose singular values are below $10^{-4}$ times the largest, together with those in excess of the number of rows. \emph{Signs.} Let $w$ be the coordinates of $u\in N$ in an orthonormal basis. A linear program minimizes the time average of $a_i\mu_i$ over both wheels, subject to $a_i\mu_i\le0$ at every sample farther than $4\times10^{-3}$ from a switch of wheel $i$ and to $-1\le w_j\le1$. The candidate passes the \emph{strict test} if the minimum is below $-10^{-6}$; the box fixes the scale of $u$ and the strictly negative average excludes $u=0$. (For rest-to-rest candidates the linear normalization $|\mu_1(0)|+|\mu_2(0)|=\lambda_0=1$, with the signs given by the initial accelerations, would serve equally.) When a segment is shorter than about $10^{-3}T$ the excluded neighbourhoods and the sampling error are comparable with it. On the far grid and beyond, a trajectory that fails the strict test is therefore given a \emph{relaxed test}: among the $u\in N$ for which the average of $a_i\mu_i$ over the samples is $-1$, a linear program minimizes the largest value of $a_i\mu_i$, and the candidate passes if this value is at most $10^{-6}$. The test has three limits. It examines sample points only, with no enclosure between them and no sign condition next to a switch. The columns of $A$ carry different units (integrated coordinates, time and constants) and are not rescaled, so the threshold $10^{-4}$ depends on the units, here $b=1$, and on the length of the motion. And a trajectory that passes satisfies necessary conditions to these tolerances, which says nothing about global optimality; one that fails is excluded itself, not every trajectory with the same number of switches. In Sections~\ref{sec:results}--\ref{sec:zheng}, `extremal' applied to a computed trajectory means that it passes this test, that is, that it is consistent with the maximum principle to the stated tolerances; in Sections~\ref{sec:pmp}--\ref{sec:words} and the appendices the word keeps its exact meaning. \PmpScaledText{}

\paragraph{Search beyond $6b$} Far from the start, best candidates with more than five switches appear, at first with gains of $10^{-5}$ or less over the best trajectory with five, and a search from random points alone misses some of them. On the far grid we therefore proceed as follows. (i) Random starts with up to three and with up to five switches per wheel, four and six per initial-sign pair and rotation target. (ii) Repair: while the best trajectory fails the sign condition $a_i\mu_i\le0$, we compute the adjoint vector that violates it least, insert a short segment of the opposite acceleration where the violation is largest, at an end or in the interior of a segment, and re-optimize inside the enlarged structure; up to eight switches per wheel are allowed. (iii) Up to three sweeps in which each goal is re-solved from the structures of its four neighbours, followed by the same repair. Each accepted trajectory is finally re-optimized inside its exact structure with a tolerance of $10^{-16}$ on the time and a Gauss--Newton correction of the terminal conditions to $10^{-9}$.

\paragraph{Goals} The main computation uses nine goal headings, $\theta_g=k\pi/8$ for $k=0,\dots,8$, and positions on a $31\times31$ grid over $[-3b,3b]^2$: 8{,}648 goals, excluding the trivial goal. Negative headings follow from the left--right symmetry of Section~\ref{sec:bounds}. For the five principal headings $\theta_g\in\{0,\pi/4,\pi/2,3\pi/4,\pi\}$ we computed in addition a refined grid of spacing $0.1b$ on $[-2b,2b]^2$ (1{,}681 goals per heading), a wide grid on $[-6b,6b]^2$, first at spacing $0.5b$ (625 goals per heading) and then at spacing $0.25b$ (2{,}401 goals per heading), and the main grid again with fixed heading. For the maps of Figures~\ref{fig:maps}, \ref{fig:head} and~\ref{fig:fixed} the main window was completed to spacing $0.1b$ ($61\times61$ goals) at all nine headings and, with fixed heading, at four; \FillText{} The refined grid was also computed at six further headings between $\pi/2$ and $3\pi/4$ (Section~\ref{sec:scan}). Finally, a far grid of spacing $0.5b$ covers $6b<\max(|x_g|,|y_g|)\le12b$ for the five principal headings and for $5\pi/8$ and $7\pi/8$, for which the wide grid of spacing $0.25b$ was computed as well (Section~\ref{sec:far}); by the first symmetry of Section~\ref{sec:bounds} only one goal of each pair $(x_g,y_g)$, $(-x_g,-y_g)$ is computed there. The outer part of the far grid was also computed at three headings between $\pi/4$ and $\pi/2$. Beyond $12b$ we computed a survey of 24 goals at $30b$ and $100b$ and goals on eight rays out to $300b$ (Section~\ref{sec:farther}).

\section{Results}\label{sec:results}

\begin{figure}[!htb]\centering
\includegraphics[width=\textwidth]{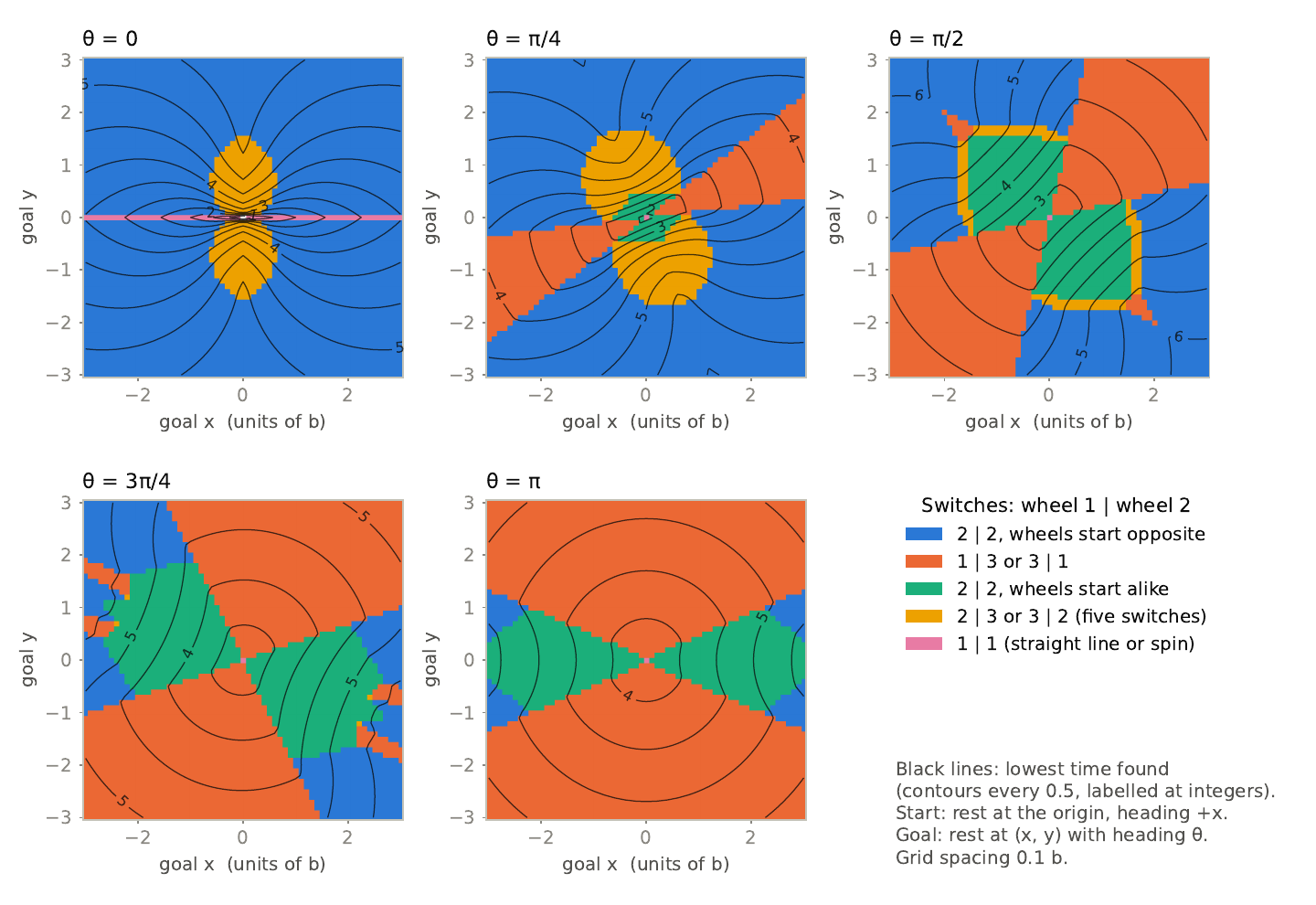}
\caption{Fastest switch structure found (colour) and lowest time found $\That$ (contours) as a function of the goal position, for the five principal goal headings. The vehicle starts at rest at the origin heading along $+x$. The maps are drawn on a grid of spacing $0.1b$ over the whole window (Section~\ref{sec:method}).}\label{fig:maps}
\end{figure}

\begin{figure}[!htb]\centering
\includegraphics[width=\textwidth]{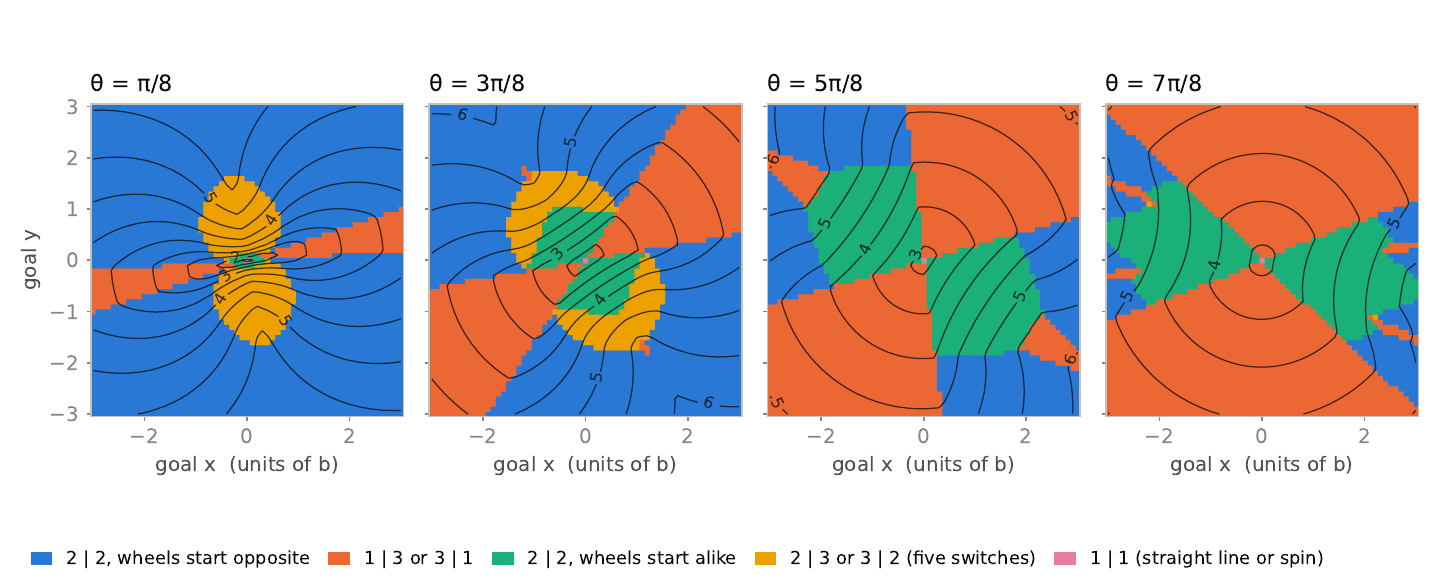}
\caption{As Figure~\ref{fig:maps}, for the four intermediate headings.}\label{fig:head}
\end{figure}

Table~\ref{tab:counts} gives the number of goals for which each structure is fastest, and Figures~\ref{fig:maps} and~\ref{fig:head} show where. In this section and the following ones, statements about the goals of a grid concern best candidates in the sense of Section~\ref{sec:intro}, and $\That$ is the lowest time found. We write $k_1\,|\,k_2$ for a trajectory with $k_1$ switches of the left wheel and $k_2$ of the right.

\begin{table}[H]\centering
\caption{Fastest structure found by goal heading on the main grid. The structure $2|2$ is split by whether the two wheels start with opposite or equal accelerations. The last two columns give the number of goals at which $K=5$ improved on $K=3$, and at which the rotation through $\theta_g-2\pi$ is the faster one.}\label{tab:counts}
\small\begin{tabular}{lrrrrrrrr}
\toprule
$\theta_g$ & Goals & $1|1$ & $2|2$ opposite & $2|2$ equal & $1|3$, $3|1$ & $2|3$, $3|2$ & $K=5$ faster & Long way\\
\midrule
$0$ & 960 & 30 & 856 & 0 & 0 & 74 & 0 & 0\\
$\pi/8$ & 961 & 1 & 788 & 2 & 70 & 100 & 0 & 0\\
$\pi/4$ & 961 & 1 & 672 & 22 & 158 & 108 & 0 & 0\\
$3\pi/8$ & 961 & 1 & 520 & 62 & 288 & 90 & 0 & 2\\
$\pi/2$ & 961 & 1 & 410 & 138 & 380 & 32 & 0 & 10\\
$5\pi/8$ & 961 & 1 & 270 & 214 & 476 & 0 & 0 & 36\\
$3\pi/4$ & 961 & 1 & 200 & 224 & 534 & 2 & 0 & 50\\
$7\pi/8$ & 961 & 1 & 112 & 200 & 648 & 0 & 0 & 46\\
$\pi$ & 961 & 1 & 48 & 170 & 742 & 0 & 0 & --\\
\midrule
Total & 8{,}648 & 38 & 3{,}876 & 1{,}032 & 3{,}296 & 406 & 0 & 144\\
Share &  & 0.4\% & 44.8\% & 11.9\% & 38.1\% & 4.7\% &  & \\
\bottomrule

\end{tabular}
\end{table}

\paragraph{No best candidate at distance at most $6b$ has more than five switches} Over all goals of the main and refined grids, and of the wide grid at the principal headings, the largest number of switches of a best candidate is five. A search with up to five switches per wheel from several random starts found no faster trajectory at any goal tested (Section~\ref{sec:verify}). This is a statement about the goals sampled, and it holds only near the start: beyond about $7b$ some best candidates have six switches (Section~\ref{sec:far}). The wide grid is a square of half-width $6b$, whose corners are $8.5b$ from the start. At the five principal headings no goal of the square has a six-switch best candidate, but at $7\pi/8$ two mirror pairs of goals in its corners do (Section~\ref{sec:fargrid}); they are $8b$ from the start.

\paragraph{Four switches are typical} The structure $2|2$ dominates for small heading changes. The structures $1|3$ and $3|1$ take over as $\theta_g\to\pi$, where they divide the plane approximately by the sign of $y_g$. The $1|1$ cases are exactly the two families that attain~\eqref{eq:lb}.

\begin{figure}[!htb]\centering
\includegraphics[width=\textwidth]{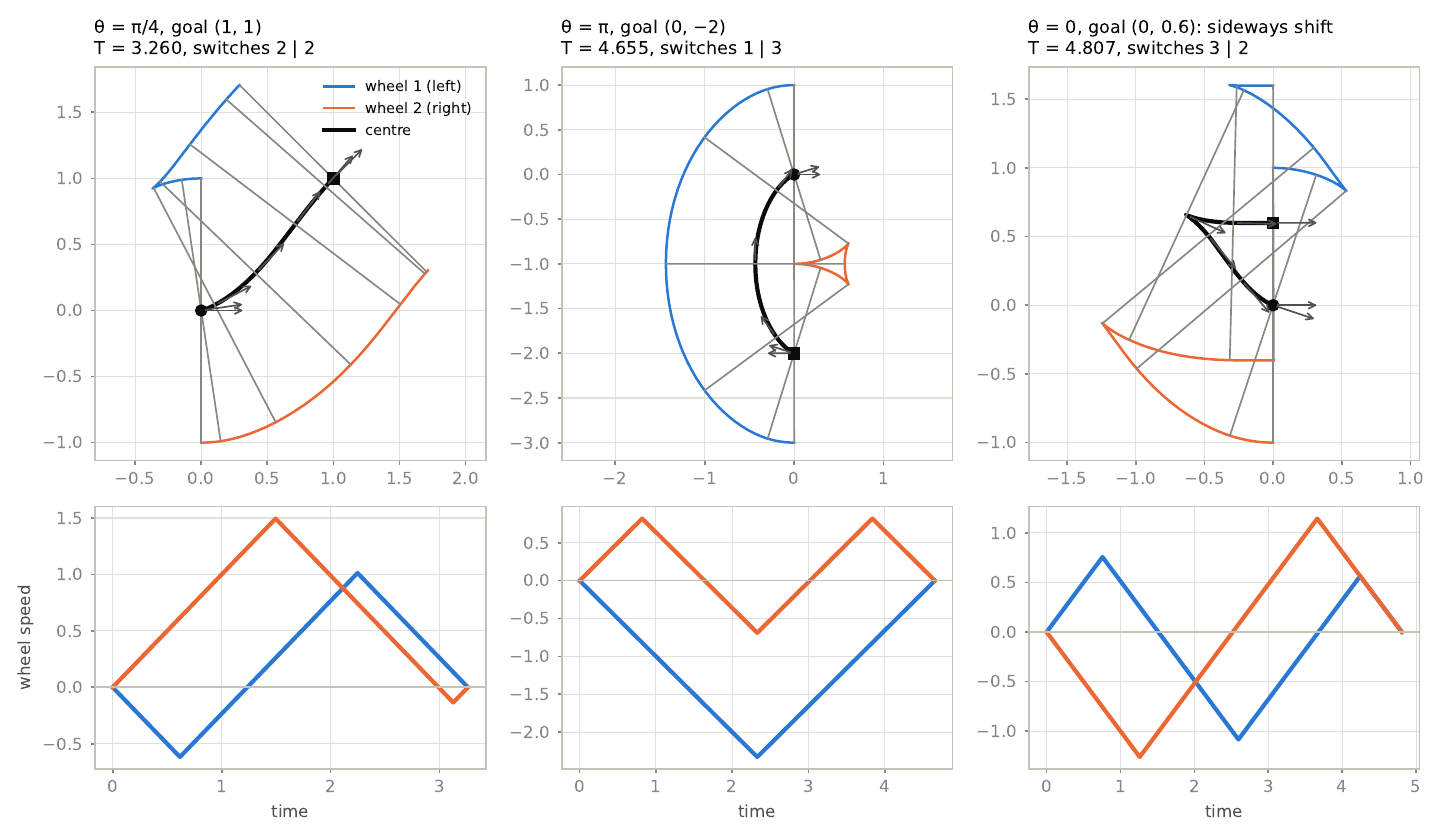}
\caption{Three best candidates: paths of the wheels and of the axle midpoint (top) and wheel speeds (bottom). Grey bars show the axle at seven equally spaced times. Left: structure $2|2$. Centre: $1|3$. Right: a five-switch sideways displacement.}\label{fig:ex}
\end{figure}

\paragraph{Five-switch candidates near the start} The structures $2|3$ and $3|2$ occupy a region around the start for $\theta_g\le\pi/4$, which thins to narrow bands at $\pi/2$ and is absent from the main grid for $\theta_g\ge5\pi/8$, except for one mirror pair of goals at $3\pi/4$ that is reached by the longer rotation. Section~\ref{sec:scan} follows it down to bands thinner than the grid at $5\pi/8$. These are short motions with little net rotation, such as sideways displacements (Figure~\ref{fig:ex}, right). At all 406 five-switch goals of the main grid we searched every structure with at most four switches from 25 random starts per structure, initial-sign pair and rotation target. The best four-switch trajectory was slower at every goal:
\begin{itemize}
\item \textbf{Size of the loss.} The loss exceeds $10^{-6}$ at 404 goals. Its median is $0.043$ time units, or $1.1\%$ of $T$, with quartiles $0.2\%$ and $3.4\%$. The medians by heading are $0.103$ ($\theta_g=0$), $0.118$ ($\pi/8$), $0.073$ ($\pi/4$), $0.031$ ($3\pi/8$), $0.004$ ($\pi/2$) and $0.0006$ ($3\pi/4$).
\item \textbf{Smallest loss.} At the mirror pair $(0,\pm b)$ with $\theta_g=3\pi/8$ the loss is $1.8\times10^{-7}$, close to the constraint tolerance of the search. Re-solving both trajectories until the constraint residuals were below $10^{-15}$ left the difference unchanged, and the four-switch trajectory is not extremal. The five-switch candidate there has a last segment of length $10^{-4}\,T$, so the goal lies just inside a birth curve (Section~\ref{sec:bound}).
\item \textbf{Largest for sideways displacements.} With $\theta_g=0$, reaching $(0,\pm0.2b)$ takes $3.730$ with five switches and $5.490$ with four, $47\%$ more; the loss exceeds $5\%$ at 67 goals, all with $\theta_g\le\pi/4$.
\item \textbf{Stable under a deeper search.} Repeating the search with 200 starts per structure, at the 14 goals with the largest relative loss and the 4 with the smallest (one of each mirror pair), changed no four-switch time by more than $10^{-12}$.
\item \textbf{Usually not extremal.} The best four-switch trajectory fails the extremality test at 389 goals; at the other 17 it is a slower extremal.
\end{itemize}

\paragraph{The longer rotation can be faster} At \NLong\ goals with $3\pi/8\le\theta_g\le7\pi/8$ the best candidate turns through $\theta_g-2\pi$; at $\theta_g=\pi/2$ and $3\pi/4$ this saves up to $0.083$ and $0.150$ time units respectively over the best fixed-heading trajectory.

\subsection{Sign patterns and symmetry classes}\label{sec:classes}

A structure $k_1|k_2$ leaves the initial signs of the two accelerations open. The three symmetries of Section~\ref{sec:bounds} generate a group of order eight that acts on sign patterns, and we call its orbits \emph{classes}, as in~\cite{balkcom2002}. Table~\ref{tab:classes} lists the coarse patterns with two, four and five switches, other than $1|4$ and $4|1$, with the number of goals of the main grid at which each is the best found: 24 patterns in seven of the nine classes of Section~\ref{sec:words}. The two classes left out do not occur on the grids. Three-switch patterns are the best found only on the curves of Section~\ref{sec:bound}. The patterns $1|4$ and $4|1$ require a turn larger than $\pi$ (Proposition~\ref{prop:onewheel}), cannot be represented with $K=3$, and were not found by the searches with up to five switches per wheel. Of the seven classes listed, six occur, with 18 patterns. Of the eight five-switch patterns, four occur for $\theta_g>0$; the others appear only at $\theta_g=0$, where each is tied with one of the first four. The class in which a one-switch wheel and a three-switch wheel start with equal accelerations never occurs: in every best candidate of structure $1|3$ or $3|1$ the two wheels start in opposite directions, so the motion begins with a turn. For turns of at most $\pi$ this is Theorem~\ref{thm:13}; for the goals reached by the longer rotation it is an observation. In terms of event words, the 57{,}273 best candidates of all grids in the square $|x_g|,|y_g|\le6b$ occupy 8 of the 29 classes of Section~\ref{sec:words}: \texttt{B} for $1|1$; \texttt{1212} and \texttt{2121} for $2|2$; \texttt{2122}, \texttt{2212} and, at 344 goals, \texttt{2B2} for $1|3$ and their mirror images for $3|1$; and for five switches the alternating word \texttt{21212} or its mirror image at 1{,}780 of 1{,}786 goals, with \texttt{12122} and \texttt{22121} at the other six. Of the two spin patterns only the one that turns towards the goal heading occurs, since the main grid has $\theta_g\ge0$. Within the structure $2|2$, the pattern in which the wheels start with opposite accelerations prevails for small heading changes and the one with equal initial accelerations occupies a region around the start that grows with $\theta_g$ up to about $3\pi/4$ (Figures~\ref{fig:maps} and~\ref{fig:head}).

\begin{table}[H]\centering
\caption{Symmetry classes of acceleration sign patterns (left wheel\,$|$\,right wheel) and the number of goals of the main grid at which they are the best found. At $\theta_g=0$ and $\pi$ ties between patterns are broken arbitrarily by the search (Section~\ref{sec:bounds}).}\label{tab:classes}
\begin{tabularx}{\textwidth}{>{\raggedright\arraybackslash}p{3.3cm}Lr}
\toprule
Class & Patterns (goals) & Goals\\
\midrule
Straight line, $1|1$ & \texttt{+-\,|\,+-} (15), \texttt{-+\,|\,-+} (15) & 30\\
Turn in place, $1|1$ & \texttt{-+\,|\,+-} (8), \texttt{+-\,|\,-+} (0) & 8\\
$2|2$, opposite initial signs & \texttt{+-+\,|\,-+-} (1{,}883), \texttt{-+-\,|\,+-+} (1{,}993) & 3{,}876\\
$2|2$, equal initial signs & \texttt{+-+\,|\,+-+} (516), \texttt{-+-\,|\,-+-} (516) & 1{,}032\\
$1|3$ and $3|1$, opposite initial signs & \texttt{-+\,|\,+-+-} (1{,}603), \texttt{-+-+\,|\,+-} (1{,}603), \texttt{+-\,|\,-+-+} (43), \texttt{+-+-\,|\,-+} (47) & 3{,}296\\
$1|3$ and $3|1$, equal initial signs & \texttt{+-\,|\,+-+-} (0), \texttt{-+\,|\,-+-+} (0), \texttt{+-+-\,|\,+-} (0), \texttt{-+-+\,|\,-+} (0) & 0\\
$2|3$ and $3|2$ & \texttt{+-+\,|\,+-+-} (10), \texttt{+-+\,|\,-+-+} (96), \texttt{-+-\,|\,+-+-} (10), \texttt{-+-\,|\,-+-+} (100), \texttt{+-+-\,|\,+-+} (97), \texttt{+-+-\,|\,-+-} (92), \texttt{-+-+\,|\,+-+} (1), \texttt{-+-+\,|\,-+-} (0) & 406\\
\bottomrule

\end{tabularx}
\end{table}

At $\theta_g=0$ the 74 five-switch candidates are not self-symmetric, so each of these goals has at least two trajectories with the lowest time found; the other 886 best candidates at this heading are mapped to themselves. At $\theta_g=\pi$ no best candidate is self-symmetric: every goal has at least two such trajectories, which end at headings $\pi$ and $-\pi$. Symmetry produces a partner; it does not bound the number of optimal trajectories.

\subsection{Boundaries between regions}\label{sec:bound}

\begin{figure}[!htb]\centering
\includegraphics[width=\textwidth]{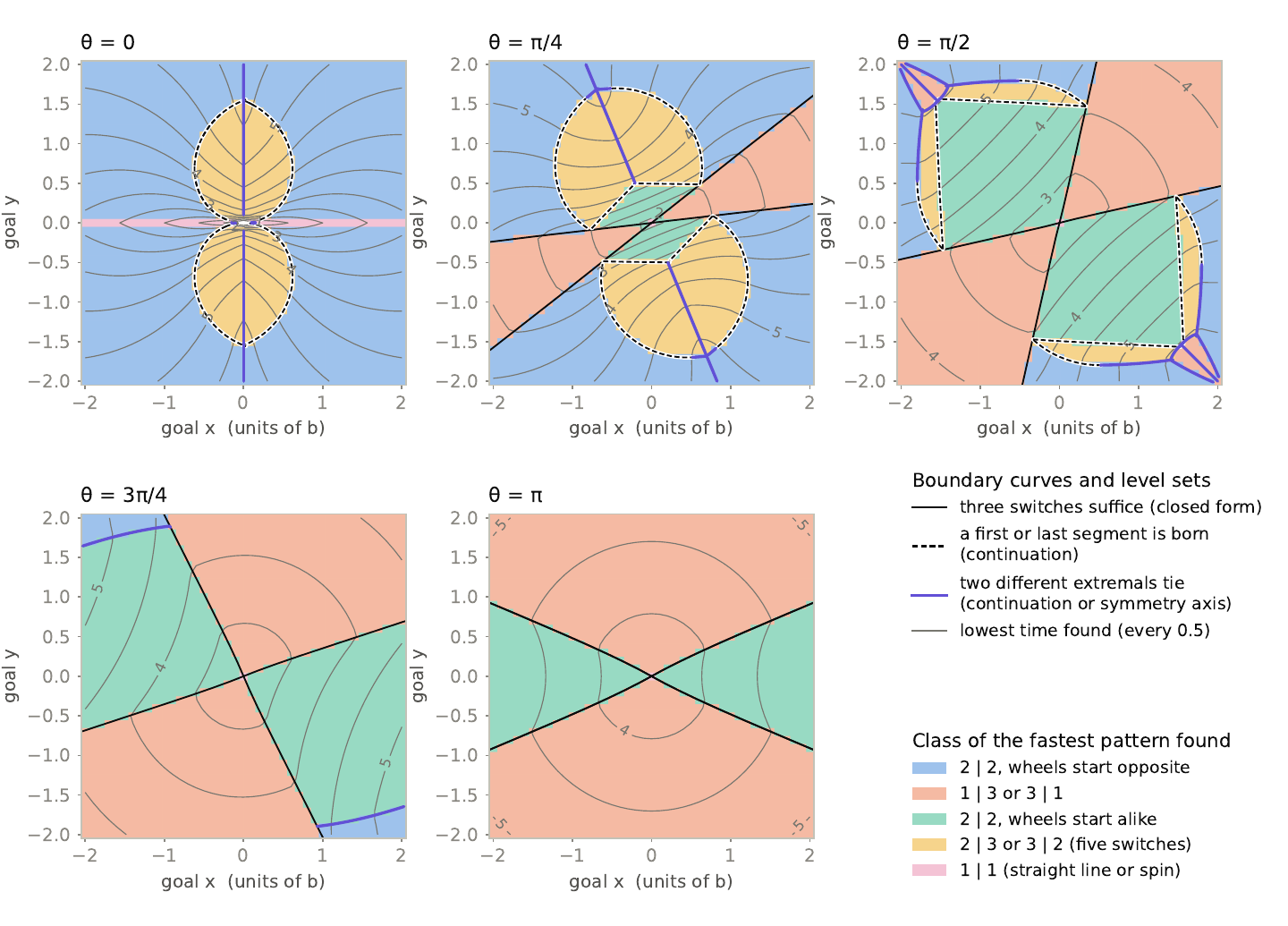}
\caption{Boundaries of the synthesis for the five principal headings. Colours show the class of the best pattern found on the refined grid, and thin grey lines the lowest time found $\That$ (contours every $0.5$, labelled at integers). Solid black curves are the closed-form three-switch curves~\eqref{eq:three}. Dashed curves are birth curves and violet curves are candidate cuts, on which two distinct best candidates tie, both traced by continuation of their defining equations, except on symmetry axes, where the candidate cut is a piece of the axis. Each curve is drawn only over the range in which bisection found it to bound a region.}\label{fig:bound}
\end{figure}

To see how one best pattern found gives way to another, we subdivided once every cell of the refined grids whose corners do not all carry the same pattern, solving the new nodes from the corner best candidates, which gives a spacing of $0.05b$ along the boundaries. We then took every edge whose two ends carry different patterns and bisected along it, re-solving at each midpoint from the best candidates at both ends, until the change of pattern was bracketed to $2.4\times10^{-5}b$. We then compared the two best candidates on either side of the bracket. Because the bisection starts only from the trajectories at the two ends of an edge, it reports a tie between them even where a thin region of a third pattern lies in between. At every crossing where the two trajectories differ visibly we therefore searched the crossing point from random starts. At the principal headings a third trajectory was faster at six of the 432 such crossings, all at $\theta_g=\pi/2$ near the corners of the window and by at most $3.6\times10^{-4}$; there the neighbouring nodes were re-solved with it and the edges bisected again, an edge being split where a third pattern appears, after which the test found nothing more. Three kinds of boundary occur, together with one degenerate kind at $\theta_g=0$ (Table~\ref{tab:bound}, Figure~\ref{fig:bound}). Each kind is the solution set of explicit equations, and we traced the curves of the second and third kind by continuation of those equations.

\begin{enumerate}
\item \textbf{Three-switch curves.} The two trajectories coincide in the limit, and the common trajectory has three switches: the last or first segment of one wheel shrinks to zero on one side of the boundary and a new segment appears on the other wheel on the other side. These boundaries separate $2|2$ from $1|3$ or $3|1$. They are known in closed form. In a three-switch trajectory one wheel switches once, at $T/2$, and the other at $\tau$ and $\tau+T/2$. With $\sigma$ and $\sigma'$ the initial acceleration signs of the one-switch and two-switch wheel and $\epsilon=+1$ ($-1$) if the two-switch wheel is the right (left) one,
\begin{equation}\label{eq:three}
\theta(T)=\frac{\epsilon}{2b}\Bigl[\sigma'\,T\bigl(\tau-\tfrac{T}{4}\bigr)-\sigma\,\tfrac{T^2}{4}\Bigr],
\end{equation}
so that for each choice of signs the goals reachable with three switches form a surface in the space of poses, parameterized by $(T,\tau)$ through the closed-form endpoint map of Section~\ref{sec:arcs}, and its intersection with a slice of constant heading is a curve parameterized by $T\ge2\sqrt{b|\theta_g|}$ that starts at the pure rotation. Relation~\eqref{eq:three} is Eq.~48 of Reister and Pin~\cite{reister1994} in the present notation (their $T$ is half the total time and their $D$ is $2b$), with their Eqs.~49 and~50 as the two sign cases; they note that a prescribed orientation may be unattainable for small $T$, and the surfaces above are the geometric content of their observation that three switch times reach any position but not any heading. All bisected points of this kind lie within $1.3\times10^{-5}b$ of these curves. Of the eight sign families, only four bound regions for $0<\theta_g<\pi$: those in which the one-switch wheel starts by turning the vehicle towards the goal heading. At $\theta_g=\pi$ all eight do, four for each direction of rotation.
\item \textbf{Birth of a first or last segment.} The two trajectories again coincide in the limit, but one has four switches and the other five: a segment of zero length appears at $t=0$ or $t=T$. On the four-switch side the multiplier $\mu_i$ of the wheel that gains the switch tends to zero at that endpoint, so the boundary is the set of goals whose four-switch extremal has $\mu_i(0)=0$ or $\mu_i(T)=0$; by~\eqref{eq:H} the other multiplier then equals $\pm\lambda_0$ there. At the bisected points the ratio of $|\mu_i|$ at the endpoint to its maximum over the trajectory has median $2\times10^{-5}$ and maximum $2\times10^{-3}$. These curves bound most of the five-switch region. They can be traced without reference to the grid. At fixed goal heading the four-switch trajectories of one sign pattern form a two-parameter family: six durations subject to the heading, the two rest conditions and equal total times. The condition $\mu_i(0)=0$ or $\mu_i(T)=0$, with the multipliers obtained from the null vector of the $4\times5$ switch matrix, selects a curve in this family. We followed it by pseudo-arclength continuation from one bisected point per sign pattern, in both directions, until a duration reached zero or the curve left the window. Of the 724 bisected birth points, 721 belong to these families and lie within $2.9\times10^{-5}b$ of the curves traced in this way, which is the accuracy of the bisection; the other three, at $\theta_g=0$, are points of a birth curve at which the stored trajectories carry a zero-length segment. Where the four-switch extremal is itself symmetric, as at every goal for $\theta_g=0$ and on the diagonal studied in~\cite{renaud1997}, $\mu_1(0)$ and $\mu_2(T)$ vanish together and two mirror-image five-switch candidates emerge; at point $S$ of~\cite{renaud1997} (Section~\ref{sec:rf}) we find $|\mu_1(0)|$ and $|\mu_2(T)|$ below $2\times10^{-4}$ of their maxima.
\item \textbf{Candidate cuts.} The two trajectories remain different in the limit and take the same time. If both attain the optimal time, the boundary is a cut of the synthesis: a set of goals with two optimal trajectories, across which $T^*$ is continuous but the optimal control jumps. The computation shows only that two distinct best candidates tie there, and a faster third trajectory that the search did not find would replace the boundary, as happened at $5\pi/8$ (see below); we therefore call these boundaries candidate cuts. They lie on the symmetry axes of the slice wherever the best candidate is not self-symmetric, and off the axes in three situations: where the direction of rotation changes between $\theta_g$ and $\theta_g-2\pi$; along part of the boundary between the five-switch region and the surrounding $2|2$ region; and, at $\theta_g=3\pi/4$ and at the intermediate headings $5\pi/8$ and $7\pi/8$ treated below, between the two classes of $2|2$ trajectories. On a symmetry axis the candidate cut is a piece of the axis. Off the axes it solves a system of equations in the durations of the two trajectories and the goal position: both trajectories reach the goal at rest with their respective headings, each five-switch trajectory is extremal (its $5\times5$ switch matrix is singular), and the two times are equal. Continuation of this system from one bisected point per pair of patterns passes within $2.2\times10^{-5}b$ of all 231 off-axis tie points.
\item \textbf{Line of straight motions ($\theta_g=0$ only).} On the axis $y_g=0$ the optimum is the straight motion, which attains~\eqref{eq:lb}, and on the two sides the best candidate is a $2|2$ trajectory with opposite initial accelerations and its mirror image. The transition is continuous but not smooth. As $y_g\to0$ the first segment of one wheel and the last segment of the other shrink to zero together, with common length $\varepsilon$. These two segments tilt the heading by $\varepsilon t/b$ during the first half of the motion and back during the second, which displaces the goal sideways by $2\varepsilon|x_g|^{3/2}/(3b)$ to first order, at a cost of $2\varepsilon$ in time. Hence $\varepsilon=3b|y_g|/(2|x_g|^{3/2})$ on this branch. The slope so obtained is that of the optimal time itself:
\begin{proposition}[Crease along the line of straight motions]\label{prop:crease}
Fix $x_g\ne0$. With fixed heading or with heading modulo $2\pi$,
\begin{equation}\label{eq:crease}
T^*(x_g,y_g,0)=2\sqrt{|x_g|}+\frac{3b\,|y_g|}{|x_g|^{3/2}}+O(y_g^2)\qquad\text{as }y_g\to0 .
\end{equation}
\end{proposition}
The proof is in \ref{app:crease}. The family just described gives the upper bound, and a duality argument gives the lower bound for every rest-to-rest trajectory, whatever its switches. The optimal time thus has a crease along the axis, steeper for goals nearer the start; the expression is for fixed $x_g\ne0$ and is not uniform near the start. For $|x_g|$ between $0.25b$ and $4b$ the computed excess $\That-2\sqrt{|x_g|}$ agrees with the leading term of~\eqref{eq:crease} within $0.6\%$ at $|y_g|=10^{-3}b$ and within $0.06\%$ at $10^{-4}b$. The proposition concerns the time only: that the optimal trajectories next to the axis have the structure $2|2$ is a numerical observation. This is the degenerate case of the second kind in which two segments are born at once, at opposite ends of the trajectory.
\end{enumerate}

For $\theta_g\neq0$ the four crossings next to the start belong to none of these kinds: the start is the single goal at which the pure rotation is optimal, and the best candidates of the neighbouring goals converge to it.

\begin{table}[H]\centering
\caption{Changes of best sign pattern found along the edges of the subdivided grids inside $[-2b,2b]^2$, by kind of boundary, at the nine headings. At $\theta_g=0$ and $\pi$ the two tied best candidates of each goal are counted as one pattern.}\label{tab:bound}
\small\setlength{\tabcolsep}{5pt}\begin{tabular}{lrrrrrrrrr}
\toprule
Kind of boundary & $\theta_g=0$ & $\pi/8$ & $\pi/4$ & $3\pi/8$ & $\pi/2$ & $5\pi/8$ & $3\pi/4$ & $7\pi/8$ & $\pi$\\
\midrule
Three-switch curve & 0 & 198 & 224 & 243 & 215 & 213 & 224 & 266 & 232\\
Birth of a first or last segment & 208 & 260 & 268 & 270 & 248 & 82 & 0 & 0 & 0\\
Candidate cut on a symmetry axis & 83 & 90 & 85 & 66 & 38 & 0 & 0 & 0 & 0\\
Candidate cut off the symmetry axes & 0 & 0 & 15 & 84 & 164 & 102 & 52 & 20 & 0\\
Line of straight motions & 146 & 0 & 0 & 0 & 0 & 0 & 0 & 0 & 0\\
Point of pure rotation & 0 & 4 & 4 & 4 & 4 & 4 & 4 & 4 & 4\\
\midrule
Total & 437 & 552 & 596 & 667 & 669 & 401 & 280 & 290 & 236\\
\bottomrule

\end{tabular}
\end{table}

The kinds of boundary change with the heading. At $\theta_g=0$ there are no three-switch curves, since no $1|3$ region exists, and the five-switch region is bounded by birth curves only. At $\theta_g=\pi$ every boundary is a three-switch curve. The picture that emerges is of a candidate synthesis whose regions are separated by smooth transitions, across which the control of the best candidate varies continuously in $L^1$ and a single short segment appears or moves between wheels, and by candidate cuts, most of which lie on symmetry axes. Inside this window we did not find a boundary at which two switches are born at once in the interior of a segment, which requires a switching function to touch zero tangentially; such boundaries do occur farther from the start (Section~\ref{sec:far}). Every one of the 2{,}218 bisected points at the principal headings is assigned to one of the kinds above or is one of the crossings next to the start.

\paragraph{Exact form of the boundary equations} The conditions above can be written without quadrature. On a bang arc of duration $d$ that starts with forward speed $v_0$, heading $\theta_0$ and turning rate $\Omega_0$, with $\dot v=c$ and $\ddot\theta=\alpha$, the displacement is $e^{i\theta_0}(v_0F_0+cF_1)$ in complex notation, where
\[
F_m(d;\Omega_0,\alpha)=\int_0^d s^m e^{i(\Omega_0s+\alpha s^2/2)}\dd s ,\qquad m=0,1,2,
\]
are elementary for $\alpha=0$ and are given by Fresnel integrals otherwise, as noted for the final state in~\cite{renaud1997}. Write $X(t)=\int_0^tx$, $Y(t)=\int_0^ty$, $C(t)=\int_0^t\cos\theta$ and $S_\theta(t)=\int_0^t\sin\theta$, which are sums of such moments arc by arc. Then $\mu_i(t)=R_i(t)\,u$ with
\[
R_1=\Bigl(\tfrac{Y-bC}{2b},\,-\tfrac{X+bS_\theta}{2b},\,\tfrac{t}{2b},\,1,\,0\Bigr),\qquad
R_2=\Bigl(-\tfrac{Y+bC}{2b},\,\tfrac{X-bS_\theta}{2b},\,-\tfrac{t}{2b},\,0,\,1\Bigr),
\]
and the switch matrix $A$ has the row $R_i(t)$ at each switch time $t$ of wheel $i$. For a four-switch structure with $A$ of rank four, the birth of a segment of wheel $i$ at the endpoint $e\in\{0,T\}$ is the scalar equation
\begin{equation}\label{eq:birth}
\det\begin{pmatrix}A\\ R_i(e)\end{pmatrix}=0 ,
\end{equation}
which is the condition $\mu_i(e)=0$ of item~2. It is also where a first-order gain appears: if a new end segment of length $\varepsilon$ reverses the adjacent acceleration $a_i$ and the other switch times can be adjusted differentiably in $\varepsilon$ to keep the goal, which we assume here and checked numerically but did not prove in general, then
\begin{equation}\label{eq:birthvar}
\frac{\dd T}{\dd\varepsilon}\Big|_{\varepsilon=0}=-\frac{2a_i\,\mu_i(e)}{\lambda_0},
\end{equation}
which is positive inside the region of the four-switch structure and vanishes on~\eqref{eq:birth}. We checked~\eqref{eq:birthvar} against finite differences at 102 end segments of four-switch candidates; the largest difference was $4\times10^{-4}$. A candidate cut between two structures is the set where two branches reach the same position in the same time, with $\det A=0$ on each five-switch branch. These equations hold for every real turn $\Theta$, not only on the slices computed here. Their roots are candidates: the rank, the sign conditions at all times and the comparison with every other branch remain to be checked, and the bisected points are what select, among the roots, those that bound a region.

\begin{figure}[!htb]\centering
\includegraphics[width=\textwidth]{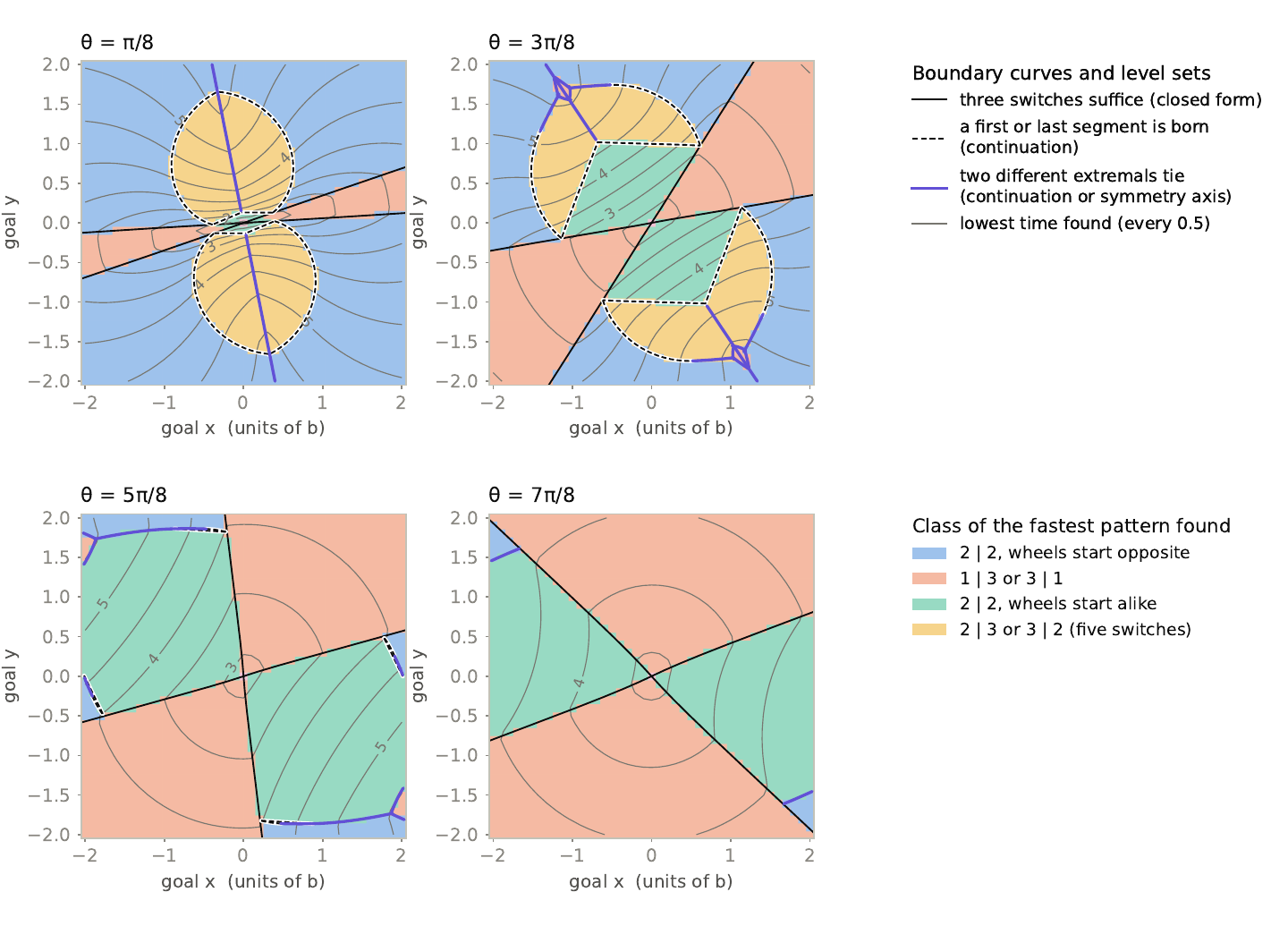}
\caption{As Figure~\ref{fig:bound}, for the four intermediate headings. At $5\pi/8$ the pairs of dashed curves near the edge of the window enclose five-switch bands about $0.02b$ wide, too thin to appear in the colours.}\label{fig:boundmid}
\end{figure}

\paragraph{Intermediate headings}\label{sec:boundmid} The same analysis at $\theta_g=\pi/8$, $3\pi/8$, $5\pi/8$ and $7\pi/8$ (Figure~\ref{fig:boundmid}, Table~\ref{tab:bound}; 1{,}910 points) finds the same kinds of boundary and no other. The traced curves pass within $4\times10^{-5}b$ of all 612 birth points and all 206 off-axis tie points, and the three-switch crossings lie within $1.3\times10^{-5}b$ of the curves~\eqref{eq:three}, except for six at the start and at the tips of the bands described next. The analysis also shows what the grid cannot. At $5\pi/8$ no node of the grid of spacing $0.1b$ has a five-switch best candidate, and the bisection first reported a tie between the two $2|2$ regions. The search from random starts at the crossing points found a five-switch trajectory faster than both sides, by up to $7\times10^{-4}$, at 28 of those 74 crossings. Bisected again, the five-switch region appears as four bands, one in each quadrant, between $1.8b$ and $2.1b$ from the start and about $0.02b$ wide: the pairs of dashed curves near the edge of the window in Figure~\ref{fig:boundmid}. At the other 46 crossings between the two $2|2$ regions at this heading, and at all 20 at $7\pi/8$, the search found nothing faster, so there the boundary remains a candidate cut. A third trajectory was also faster at seven crossings at $\pi/8$ and $3\pi/8$, which were treated in the same way, and one crossing at $\pi/8$ was discarded as an artefact of the local search.

\paragraph{How the five-switch region leaves the grid}\label{sec:scan} On the main grid the five-switch region is present at $\theta_g=\pi/2$ and absent at $5\pi/8$. On the refined grid, computed at six further headings between $\pi/2$ and $3\pi/4$, the number of five-switch goals falls from 140 at $\pi/2$ to 94, 52 and 20 at $17\pi/32$, $9\pi/16$ and $19\pi/32$, and is zero from $5\pi/8$ on. The region moves outward as it shrinks: at $19\pi/32$ the 20 goals form four thin bands between $1.8b$ and $2.0b$ from the start, and the whole main window recomputed at spacing $0.1b$ gives the same 20 goals and no others. The bisection described above finds the region again at $5\pi/8$, as four bands about $0.02b$ wide, too thin for the grid. A separate five-switch sliver, reached by the rotation through $\theta_g-2\pi$ and thinner than $0.1b$, appears at isolated nodes of the grid of spacing $0.1b$: two mirror pairs at $3\pi/4$ and one at $7\pi/8$, where the best four-switch trajectory is slower by between $3\times10^{-5}$ and $1.8\times10^{-3}$. All best candidates of these grids pass the extremality test, none has more than five switches, and the rerun with $K=5$ never reduced the time. Two of the 52 five-switch labels at $9\pi/16$ are near-degenerate, with a last segment of length $10^{-6}\,T$ and a four-switch trajectory of the same time to $10^{-11}$, and are not resolved in time.

\subsection{Fixed heading}\label{sec:fixed}

\begin{figure}[!htb]\centering
\includegraphics[width=\textwidth]{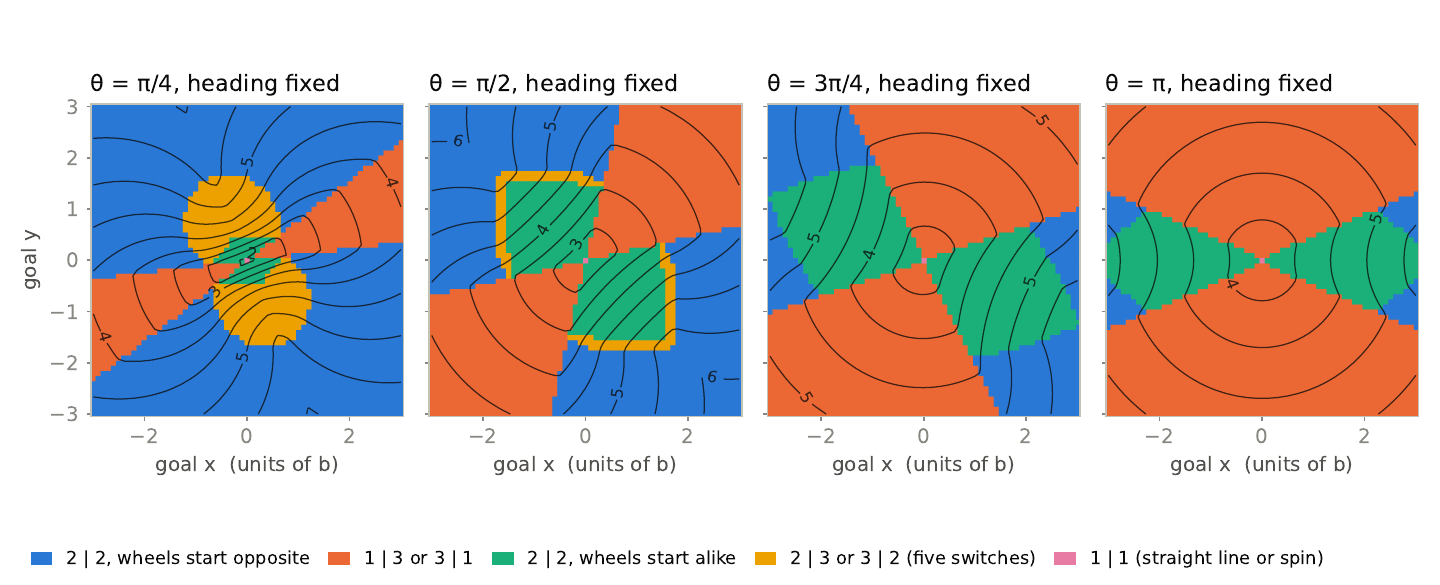}
\caption{Fastest switch structure found and lowest time found $\That$ with fixed heading.}\label{fig:fixed}
\end{figure}

With $\theta(T)=\theta_g$ imposed exactly (Table~\ref{tab:fixed}, Figure~\ref{fig:fixed}), the slice $\theta_g=\pi/4$ is unchanged; at $\pi/2$ and $3\pi/4$ the goals that were reached by the longer rotation are reached by a four-switch trajectory, or at $\pi/2$ in two cases by a five-switch one, and at $3\pi/4$ no best candidate has five switches. The slice $\theta_g=\pi$ has the same times and structures as for heading modulo $2\pi$, where the two directions of rotation tie. Again no best candidate has more than five switches, the rerun with $K=5$ never reduced the time, and all best candidates pass the test of Section~\ref{sec:known}.

\begin{table}[H]\centering
\caption{Fastest structure found on the main grid with fixed heading.}\label{tab:fixed}
\begin{tabular}{lrrrrrrr}
\toprule
$\theta_g$ & Goals & $1|1$ & $2|2$ opposite & $2|2$ equal & $1|3$, $3|1$ & $2|3$, $3|2$ & $K=5$ faster\\
\midrule
$\pi/4$ & 961 & 1 & 672 & 22 & 158 & 108 & 0\\
$\pi/2$ & 961 & 1 & 418 & 138 & 370 & 34 & 0\\
$3\pi/4$ & 961 & 1 & 204 & 248 & 508 & 0 & 0\\
$\pi$ & 961 & 1 & 48 & 170 & 742 & 0 & 0\\
\bottomrule

\end{tabular}
\end{table}

\section{Beyond six half-wheelbases}\label{sec:far}

The results of Section~\ref{sec:results} suggested that five switches might suffice for every goal. They do not. This section proves it for two goals, maps where the best candidates begin to have six switches, and follows the number of switches along rays out to $300b$.

\subsection{A goal that requires six switches}\label{sec:cert}

\begin{figure}[!htb]\centering
\includegraphics[width=\textwidth]{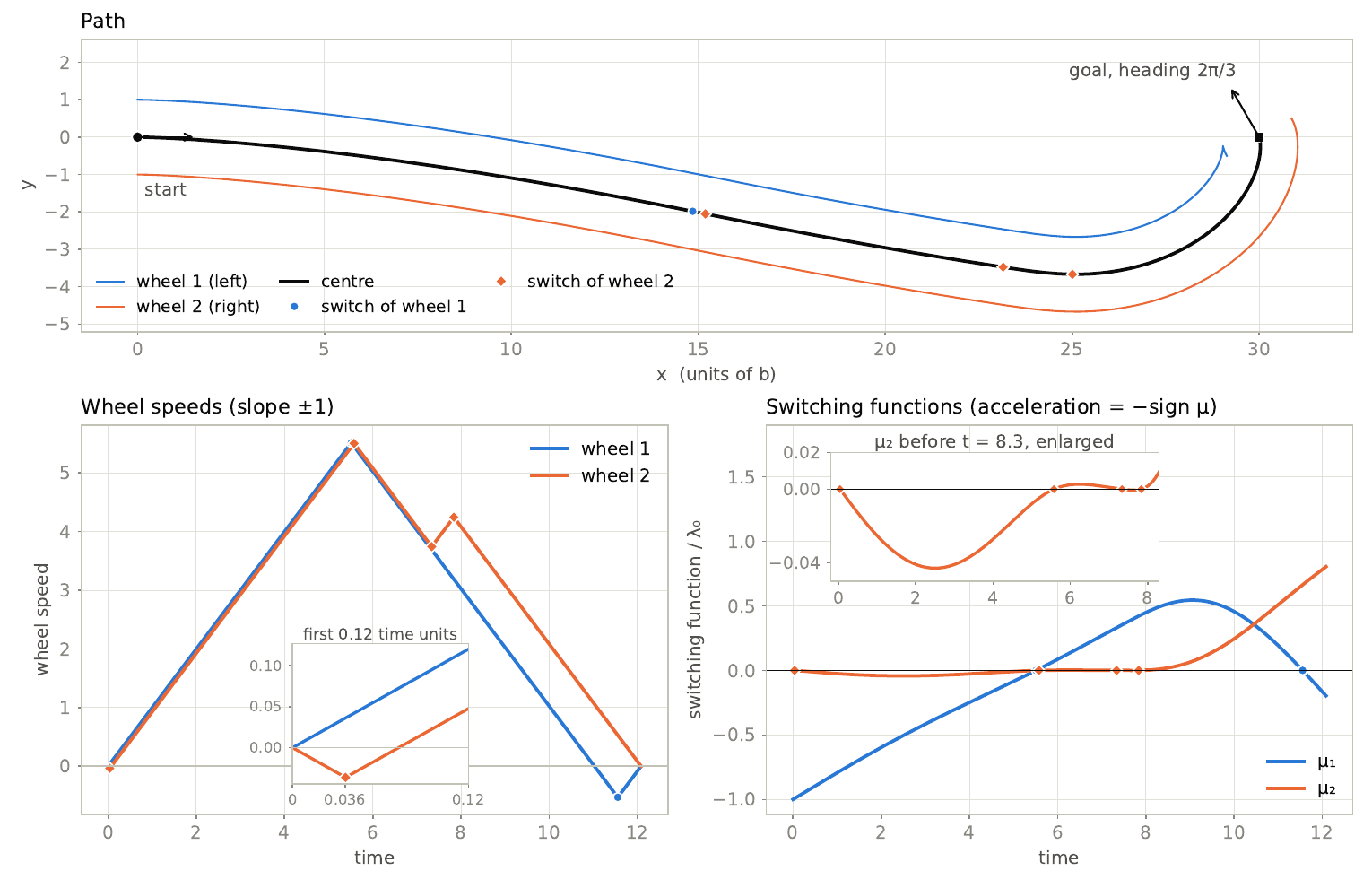}
\caption{The six-switch trajectory for the goal $(30b,0,2\pi/3)$. Top: paths of the two wheels and of the axle midpoint, with the positions at which each wheel switches. Bottom left: wheel speeds; the inset shows the initial reversal of wheel~2. Bottom right: switching functions scaled by $\lambda_0$, with their zeros at the switches; the inset enlarges $\mu_2$.}\label{fig:six}
\end{figure}

\begin{theorem}[Computer-assisted]\label{thm:cert}
Let $b=1$ and let the goal be $(30,0,2\pi/3)$ with heading modulo $2\pi$.
\begin{enumerate}
\item No bang-bang rest-to-rest control with at most five switches reaches the goal in time $T\le12.10$.
\item There is a bang-bang rest-to-rest control with six switches at distinct times that reaches the goal in time $T<12.09$.
\end{enumerate}
Consequently every time-optimal control for this goal has at least six switches.
\end{theorem}
The last statement follows from the first two and Theorem~\ref{thm:finite}: an optimal control is bang-bang with finitely many switches and has $T^*<12.09$, so it cannot have five switches or fewer. The theorem does not say that six is the optimal number. Numerically, the best trajectory found has six switches and $T=12.084083687$: wheel~1 starts at $+1$ and switches at $5.513$ and $11.555$; wheel~2 starts at $-1$ and switches at $0.036$, $5.576$, $7.337$ and $7.839$. It passes the extremality test, and the search with up to five switches per wheel returns it from every initial-sign pair. The best trajectory found with at most five switches has structure $2|3$, $T=12.156603$, and is not extremal. The six-switch trajectory differs from it mainly by the reversal of wheel~2 during the first $0.036$ time units (Figure~\ref{fig:six}). That reversal leaves wheel~2 slower than wheel~1 by $0.072$ throughout the acceleration phase, so the vehicle turns at the small constant rate $0.036$ while it gathers speed and its path bends gently away from the $x$ axis. This sets up the final turn at very little cost in time. The figure also shows why such trajectories are hard to find: the switching function of wheel~2 stays within $0.05\lambda_0$ of zero for two thirds of the motion, so the time is almost insensitive to where that wheel switches.

\paragraph{Outline of the proof} The computation uses interval arithmetic~\cite{moore2009}: every quantity is enclosed in an interval with outward rounding, with the elementary functions evaluated by a correctly rounding library~\cite{fousse2007}, so that a box of parameters is discarded only when an enclosure proves that it contains no solution.

\emph{Finitely many compact domains.} Put $h=T/2$. By~\eqref{eq:lbtheta} with $b=1$, $30+|\Theta|\le h^2$. For $T\le12.10$ this leaves the two turns $\Theta=2\pi/3$ and $\Theta=-4\pi/3$, and $\sqrt{30+|\Theta|}\le h\le6.05$. Every pattern with at most five switches is contained in one of $2|3$, $3|2$, $1|4$, $4|1$ when durations are allowed to vanish. With four initial-sign pairs and two turns this gives 32 domains. In each, the rest conditions hold identically because every wheel spends $h$ at each sign, and the heading condition is solved for one duration, which leaves three parameters $(h,p,q)$ in a box and a residual $F(h,p,q)\in\mathbb R^2$, the position error at the final time.

\emph{Enclosures.} $F$ is evaluated at the midpoint of a box by integrating arc by arc with a 16-point Gauss rule whose nodes and weights are enclosed in rational intervals, with a remainder bound from Cauchy's estimate on a disk on which the integrand is bounded; the Jacobian of $F$ over the whole box is enclosed by integrating interval derivatives over 64 time panels. Sines and cosines are evaluated with directed rounding.

\emph{Exclusion.} By the mean value theorem $F(B)\subset F(m)+J(B)(B-m)$ for a box $B$ with midpoint $m$. A box is discarded if this enclosure excludes zero in one component, or if a preconditioned contraction of the same enclosure is empty; otherwise it is contracted and bisected. A cheaper test, that the path is long enough to cover the distance 30, removes many boxes first. The run ends with no box left after 203{,}344 boxes over the 32 domains.

\emph{Existence.} For the six-switch structure with $h$ the double-precision number nearest to $6.045$, initial signs $(+1,-1)$ and one duration fixed, two unknowns remain. A Krawczyk operator~\cite{krawczyk1969}, evaluated with interval enclosures on a box of width $2\times10^{-5}$ around a numerical solution, maps the box strictly into itself, which proves that the box contains a zero of the position residual. All durations are positive and the six switch times are distinct throughout the box. The time is the rational number $T=2h=3403032468431831/2^{48}$, which lies below $12.09$ by $1.4\times10^{-16}$; what the theorem uses is that it lies below the exclusion threshold $12.10$, with a margin of $0.01$.

\paragraph{Reproduction and controls} The complete certificate is available from the author together with the code and data (see Data availability), so that the two statements of the theorem can be checked without reference to this outline. It contains the sources of the interval library, of the exclusion program and of the existence program; a document that derives the parameter charts and their closed domains, the treatment of vanishing durations and simultaneous switches, the elimination of the rest and heading conditions, the extension of the endpoint map to boxes that leave the feasible durations, the quadrature remainder and the contraction step; the compiler, flags and library versions; the results of the final run for each of the 32 domains; and, for the existence part, the centre and endpoints of the box and the enclosures from which the strict inclusion is verified in exact rational arithmetic, with the bounds that keep all durations positive and the switch times apart. We recompiled the source and repeated the run on a second machine and in a third, freshly installed environment: \CertRerunText{} As a test that the procedure does not discard boxes it should keep, we raised the threshold on the domain of the best five-switch trajectory ($2|3$, both wheels starting at $+1$, turn $2\pi/3$): with $12.15$ the domain still closes, and with $12.20$, which is above the five-switch minimum $12.1566$ found numerically, it does not. The result is a computer-assisted proof under the stated assumptions on floating-point arithmetic, not a formally verified one. All reruns and controls reported here are our own; the package is supplied so that others can repeat and examine them.

\paragraph{A second goal, closer to the start} The same computation applies to any goal on the initial heading line once its target constants are changed: the distance, the two turns, the time threshold and, in the existence part, one fixed duration. We applied it to the goal $(12,0,\pi)$, which lies on the far grid of Section~\ref{sec:fargrid} and is the goal of that grid at which a sixth switch gains most.

\begin{proposition}[Computer-assisted]\label{prop:cert12}
Let $b=1$ and let the goal be $(12,0,\pi)$ with heading modulo $2\pi$. No bang-bang rest-to-rest control with at most five switches reaches the goal in time $T\le8.86$, and there is one with six switches at distinct times and $T<8.84$. Every time-optimal control for this goal therefore has at least six switches.
\end{proposition}
For $T\le8.86$ the bound $12+|\Theta|\le h^2$ leaves the turns $\pi$ and $-\pi$, so there are again 32 domains; they close after 199{,}568 boxes. The existence part uses the structure $2|4$ with initial signs $(+1,-1)$, turn $\pi$ and $h$ equal to the double-precision number nearest to $4.42$, so that $T=2h=2488238794122199/2^{48}$, below $8.84$ and $0.02$ below the exclusion threshold; the Krawczyk operator maps a box of width $2\times10^{-5}$ strictly into itself, and the six switch times, near $0.113$, $3.512$, $3.640$, $4.057$, $4.950$ and $7.932$, are distinct throughout the box. Numerically the best six-switch time is $8.8323289$ and the best with at most five switches is $8.8882597$, so the proved gap brackets the computed one. We tested the retargeted computation in four ways (\ref{app:cert12}): rebuilt from source it reproduces the box counts exactly; its residual and Jacobian enclosures contain the values of the independent trajectory code of Section~\ref{sec:method} at 600 random points; a 40-digit integration finds the six-switch zero inside the Krawczyk image; and when the time threshold is moved across the five-switch minimum found numerically, the domains that fail to close are exactly those in which the local search finds a five-switch trajectory below the threshold.

\subsection{Where six switches begin}\label{sec:fargrid}

\begin{figure}[!htb]\centering
\includegraphics[width=\textwidth]{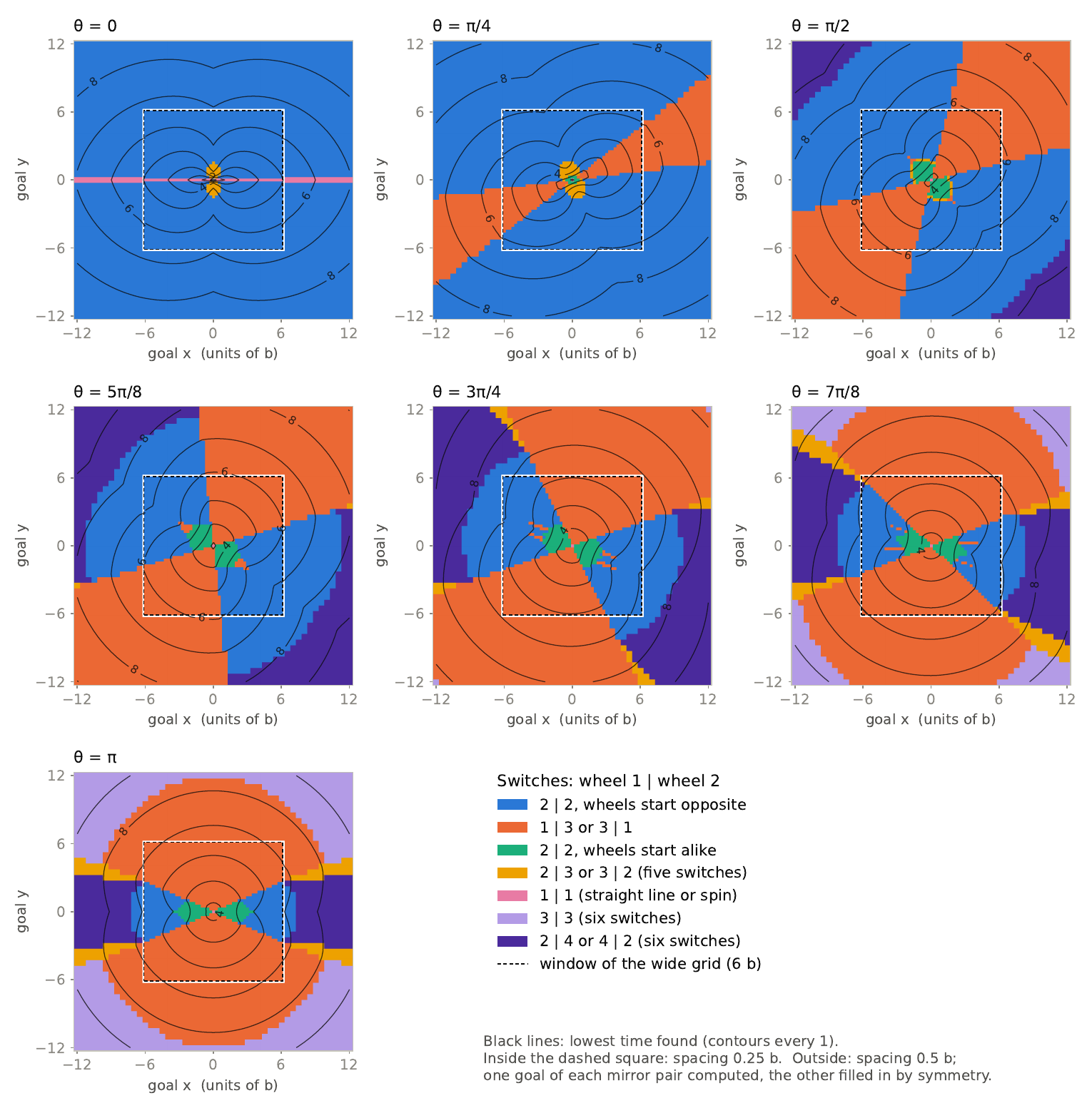}
\caption{Fastest switch structure found (colour) and lowest time found $\That$ (contours every 1, labelled at even values) out to $12b$ for seven headings. Inside the dashed square the data are those of the wide grid (computed also for $5\pi/8$ and $7\pi/8$); outside, those of the far grid.}\label{fig:far}
\end{figure}

\paragraph{Inside the square of half-width $6b$}\label{sec:wide} The wide grid covers $[-6b,6b]^2$, whose corners are $8.5b$ from the start, at spacing $0.25b$ for the five principal headings: 12{,}004 goals, shown in the inner part of Figure~\ref{fig:far}. No best candidate has more than five switches, the rerun with $K=5$ never reduced the time, and all best candidates pass the extremality test. Between $3b$ and $6b$ only four-switch structures occur, together with straight-line motion for $\theta_g=0$: the plane divides into sectors of $2|2$ with opposite initial accelerations and of $1|3$ or $3|1$, separated by the three-switch curves of Section~\ref{sec:bound}. The region of $2|2$ with equal initial accelerations has $|x_g|,|y_g|\le2.5b$ for $\theta_g\le3\pi/4$ and extends to $3.5b$ at $\theta_g=\pi$. Every five-switch goal on this grid has $|x_g|,|y_g|\le1.75b$; the mirror pair found at $3\pi/4$ on the main grid falls between its nodes. The share of five-switch goals is $1.2\%$, so the shares of Table~\ref{tab:counts} describe the window, not the problem. The longer rotation is the best found at 74 goals for $\theta_g=3\pi/4$, up to $4.6b$ from the start. At the 3{,}124 goals shared with a first wide grid, of spacing $0.5b$, the times agree to $6\times10^{-9}$ and the structures agree except where two mirror-image patterns tie exactly.

\paragraph{From $6b$ to $12b$} The far grid covers $6b<\max(|x_g|,|y_g|)\le12b$ at spacing $0.5b$ for seven headings, the five principal ones and $5\pi/8$ and $7\pi/8$: 888 goals per heading, one of each mirror pair, 6{,}216 in all. It was computed with the procedure of Section~\ref{sec:method} (random starts, repair where the sign condition fails, sweeps over neighbours). Table~\ref{tab:far} and Figure~\ref{fig:far} give the result.

\begin{table}[H]\centering
\caption{Fastest structure found on the far grid ($6b<\max(|x_g|,|y_g|)\le12b$, spacing $0.5b$, one goal of each mirror pair). The last column is the distance from the start of the closest goal whose best candidate has six switches; for $7\pi/8$ that goal lies on the wide grid.}\label{tab:far}
\small\begin{tabular}{lrrrrrrr}
\toprule
$\theta_g$ & Goals & Four or fewer & Five & $3|3$ & $2|4$, $4|2$ & Seven or more & Closest ($b$)\\
\midrule
$0$ & 888 & 888 & 0 & 0 & 0 & 0 & --\\
$\pi/4$ & 888 & 888 & 0 & 0 & 0 & 0 & --\\
$\pi/2$ & 888 & 793 & 0 & 0 & 95 & 0 & 12.4\\
$5\pi/8$ & 888 & 672 & 1 & 0 & 215 & 0 & 10.8\\
$3\pi/4$ & 888 & 594 & 17 & 1 & 276 & 0 & 9.4\\
$7\pi/8$ & 888 & 520 & 49 & 124 & 195 & 0 & 8.0\\
$\pi$ & 888 & 375 & 44 & 343 & 126 & 0 & 7.0\\
\bottomrule

\end{tabular}
\end{table}

\begin{itemize}
\item \textbf{Six switches, and no more than six.} At 1{,}375 of the 6{,}216 goals the fastest trajectory found has six switches. None has seven or more out to $12b$.
\item \textbf{The onset moves in as the heading change grows.} No best candidate of the far grid has six switches for $\theta_g=0$ or $\pi/4$. The closest six-switch goal is $12.4b$ from the start for $\pi/2$, at $(8.5b,-9b)$ and its image under time reversal; $10.8b$ for $5\pi/8$, at $(9b,-6b)$; $9.4b$ for $3\pi/4$, at $(5b,-8b)$; $8.0b$ for $7\pi/8$, at $(6b,-5.25b)$; and $7.0b$ for $\pi$, at $(6.5b,\pm2.5b)$. Among goals with $10b<\max(|x_g|,|y_g|)\le12b$, the best candidate has six switches at $22\%$, $45\%$, $43\%$, $56\%$ and $81\%$ for these five headings. For $7\pi/8$ the closest goals lie inside the square $|x_g|,|y_g|\le6b$, in its corners: on the wide grid computed for this heading the search of Section~\ref{sec:method} returned trajectories that fail the extremality test at five corner goals, and the procedure of the far grid, applied to the 63 goals of that corner, gives six-switch candidates ($4|2$) at $(6b,-5.25b)$ and $(6b,-5.5b)$, $8.0b$ and $8.1b$ from the start, and five-switch candidates at two neighbours. All other best candidates of the wide grids for $5\pi/8$ and $7\pi/8$ have at most four switches and pass the test, so that for no heading computed does a goal within $6b$ of the start have a best candidate with more than five switches; the closest six-switch goal found is $7.0b$ away.
\item \textbf{Between $\pi/4$ and $\pi/2$.} To find the heading at which six-switch candidates enter the window we computed its outer part at three more headings: the goals with $\max(|x_g|,|y_g|)>8b$ for $7\pi/16$ and $3\pi/8$ (656 goals each) and those with $\max(|x_g|,|y_g|)>10b$ for $5\pi/16$ (360 goals). The best candidate has six switches at 61 goals for $7\pi/16$, the closest $13.1b$ away at $(8.5b,-10b)$; at 29 for $3\pi/8$, the closest $14.2b$ away at $(7.5b,-12b)$; and at one for $5\pi/16$, the corner $(12b,-12b)$, $17.0b$ away. The six-switch region thus enters the window at its corner for a heading between $\pi/4$ and $5\pi/16$ and spreads inward from there; all its goals at these headings have the structure $2|4$ or $4|2$. A heading of $\pi/4$ is not exempt farther out: the best candidate for the goal $(30b,0,\pi/4)$ has six switches (Section~\ref{sec:farther}).
\item \textbf{Two six-switch structures.} The structures $2|4$ and $4|2$ continue outward the sectors in which $2|2$ with opposite initial accelerations is the best found nearer the start: one wheel gains two switches. The structure $3|3$ appears for $\theta_g=7\pi/8$ and $\pi$, where it replaces $1|3$ and $3|1$; for $\pi$ its inner boundary is nearly circular, of radius about $11b$.
\item \textbf{Five switches as a transition.} Five-switch candidates occur at 111 goals, in thin bands between a four-switch and a six-switch region for $\theta_g\ge5\pi/8$.
\item \textbf{How the regions are entered.} We followed the six-switch candidate inward along six rays, in steps of $0.02b$ and in its own structure, until a segment vanished, and the four-switch candidate outward along the same rays: $(d,0,\pi)$, $(d/\sqrt2,d/\sqrt2,\pi)$, $(0,d,\pi)$, $(d,0,3\pi/4)$, and one ray through the closest six-switch goals for each of $3\pi/4$ and $\pi/2$. On all six the two branches join continuously, at $d=7.48b$, $11.18b$, $11.88b$, $9.58b$, $9.42b$ and $12.28b$, and the segment that vanishes is an interior one: two switches of the same wheel merge and disappear. On five of the rays they do so inside a segment of the four-switch trajectory; the sixth is treated below. At the merging point the switching function of that wheel, computed on the four-switch trajectory, has a double zero: its value and its slope are both below $4\times10^{-3}$ of their maxima at the resolution of the continuation. This is a kind of boundary that we did not find in the window of Section~\ref{sec:bound}. It is the set of goals whose four-switch extremal satisfies $\mu_i(t^*)=\dot\mu_i(t^*)=0$ at some interior time $t^*$, that is, $R_i(t^*)u=0$ and $\dot R_i(t^*)u=0$ for the null vector $u$ of the switch matrix, in the notation of~\eqref{eq:birth}. On the ray $(0,d,\pi)$, where the trajectory is symmetric under time reversal, the pair is born at the existing switch of the same wheel at $T/2$, which becomes a triple zero. The short first segment of one wheel, which looks like the cause of the extra switches in Figure~\ref{fig:six}, is already present in the four-switch candidates on these rays: where the branches join, their shortest segment lies at one end of the motion and has length between $0.05$ and $0.39$. The thin five-switch bands show that the six-switch region is also reached in two steps in places; we did not classify those boundaries. On the far grid 32 of the six-switch candidates have a segment shorter than $10^{-3}T$, a sign that the goal is close to a boundary.
\item \textbf{Size of the gain.} At each of the 1{,}375 goals the best trajectory found with at most five switches is slower. The loss is small: its median is $0.06\%$ of the lowest time found, its 95th percentile $0.36\%$ and its maximum $0.63\%$, at $(12b,0,\pi)$. At six goals it is below $10^{-7}$, the constraint tolerance of the search: there the computation does not resolve whether a sixth switch gains anything, and these goals are better regarded as ties between five and six switches. The losses are observed differences between the best candidates found under the two restrictions, not bounds on the true loss. A second, independent five-switch search changed nine of the comparisons and none of these figures (\ref{app:far}).
\item \textbf{Checks.} \FarCheckShort{} The three trajectories that pass only the relaxed test have a segment shorter than $10^{-3}T$ and are unresolved by the test. Like the extremality test, these checks cannot exclude a faster trajectory of a kind the search did not reach (\ref{app:far}).
\end{itemize}
At the principal headings the wide grid thus ends just short of the first six-switch candidates, which lie $0.5b$ outside it for $\theta_g=\pi$.

\subsection{Farther out}\label{sec:farther}
Beyond the far grid we applied the same procedure to two sets of goals. The first is a survey of 20 goals at $30b$ and four at $100b$, each solved twice from different random starts: at $30b$, the directions $0$, $\pi/4$, $\pi/2$ and $3\pi/4$ for each of the five principal headings, except the straight-line goal, and the goal of Theorem~\ref{thm:cert}. The second consists of eight rays from $12b$ to $300b$, with ten distances on each (Table~\ref{tab:rays}); on a ray every goal was also re-solved from the best candidates at the neighbouring distances, with durations scaled by the square root of the distance ratio, in two passes outward and inward. Of the 80 ray trajectories, 76 pass the strict extremality test and four the relaxed one. At the 11 goals common to the two sets the structure is the same in both, apart from the goal discussed below, and the times agree to $10^{-9}$ at the nine goals whose coordinates are identical.

\begin{table}[H]\centering
\caption{Fastest structure found along eight rays, by distance $d$ from the start (in units of $b$). On the ray $(d,0)$ with $\theta_g=\pi$ the structures $2|4$ and $4|2$ tie by symmetry.}\label{tab:rays}
\small\setlength{\tabcolsep}{4.5pt}\begin{tabular}{llcccccccccc}
\toprule
Goal position & $\theta_g$ & 12 & 16 & 20 & 30 & 45 & 70 & 100 & 150 & 200 & 300\\
\midrule
$(d,0)$ & $\pi/4$ & $2|2$ & $2|2$ & $2|2$ & $2|4$ & $2|4$ & $2|4$ & $2|4$ & $2|4$ & $2|4$ & $2|4$\\
$(d,0)$ & $\pi/2$ & $2|2$ & $2|4$ & $2|4$ & $2|4$ & $2|4$ & $2|4$ & $2|4$ & $2|4$ & $2|4$ & $2|4$\\
$(d,0)$ & $3\pi/4$ & $2|4$ & $2|4$ & $2|4$ & $2|4$ & $2|4$ & $2|4$ & $2|4$ & $2|4$ & $2|4$ & $2|4$\\
$(d,0)$ & $\pi$ & $2|4$ & $2|4$ & $2|4$ & $2|4$ & $2|4$ & $2|4$ & $2|4$ & $2|4$ & $2|4$ & $2|4$\\
$(d,d)/\sqrt2$ & $0$ & $2|2$ & $2|2$ & $2|2$ & $2|2$ & $2|2$ & $4|4$ & $4|4$ & $4|4$ & $4|4$ & $4|4$\\
$(d,d)/\sqrt2$ & $\pi/2$ & $3|1$ & $3|1$ & $3|1$ & $3|3$ & $3|5$ & $3|5$ & $3|5$ & $3|5$ & $3|5$ & $3|5$\\
$(0,d)$ & $0$ & $2|2$ & $2|2$ & $2|2$ & $4|4$ & $4|4$ & $4|4$ & $4|4$ & $4|4$ & $4|4$ & $4|4$\\
$(0,d)$ & $\pi$ & $3|3$ & $3|5$ & $3|5$ & $3|5$ & $3|5$ & $3|5$ & $3|5$ & $3|5$ & $3|5$ & $3|5$\\
\bottomrule

\end{tabular}
\end{table}

\begin{itemize}
\item \textbf{Nothing above eight switches out to $300b$.} On every ray the structure stops changing: from $70b$ to $300b$ it is the same at all five distances, with six switches on four rays and eight on the other four. In this sample the number of switches does not keep growing with the distance.
\item \textbf{Along the initial heading: six.} For goals straight ahead with a heading change, the best candidate is $2|4$ from $30b$ on for $\theta_g=\pi/4$, from $16b$ for $\pi/2$, and from $12b$ or less for $3\pi/4$ and $\pi$. Its shortest segment is the initial reversal of one wheel, as in Figure~\ref{fig:six}, and it shrinks as the goal recedes: from about $0.03$ at $30b$ to $0.002$ at $300b$, which is $6\times10^{-5}\,T$.
\item \textbf{Sideways and diagonal goals: eight.} With no heading change the best candidate is $2|2$ up to $20b$ for the sideways goal $(0,d)$ and up to $45b$ on the diagonal, and $4|4$ beyond: the two wheels gain a pair of switches each. With a heading change of $\pi$ the sideways goal has $3|3$ at $12b$ and $3|5$ from $16b$; on the diagonal with $\theta_g=\pi/2$ the sequence is $3|1$, $3|3$ at $30b$ and $3|5$ from $45b$. In these eight-switch candidates no segment is short: the shortest is between $0.10$ and $0.28$ at every distance from $45b$ to $300b$.
\item \textbf{The survey at $30b$ and $100b$ agrees.} Of the 16 survey goals at $30b$ with $\theta_g\ne0$, 15 have a six-switch candidate ($2|4$, $4|2$ or $3|3$), including all four for $\theta_g=\pi/4$, a heading at which no best candidate within $12b$ has six; the goal $(0,30b,\pi)$ has eight. With $\theta_g=0$ the two diagonal goals have four switches and the sideways goal eight. The goal of Theorem~\ref{thm:cert} gives the same six-switch trajectory as before, and $(100b,0,2\pi/3)$ a six-switch one ($2|4$).
\item \textbf{One structure at the limit of resolution.} At $(21.2b,21.2b,\pi/2)$ trajectories with six, eight and ten switches have times within $2\times10^{-8}$ of one another. The six-switch one ($3|3$) is the fastest and passes the strict extremality test, which the eight-switch one fails, and we count the goal as six-switch (\ref{app:far}).
\item \textbf{Size of the gain.} \RayGainText{}
\item \textbf{Reliability.} At one of the 80 ray goals, $(141b,141b,\pi/2)$, the search from random starts stopped at a trajectory $8\%$ slower than the one obtained from its neighbours on the ray, with the same number of switches. At these distances the random starts alone are therefore not reliable, and the survey goals away from the rays have no such cross-check. After the passes along the rays, $\That/(2\sqrt d)$ decreases monotonically with $d$ on every ray, towards the value $1$ of straight-line motion; at $300b$ it lies between $1.007$ and $1.041$.
\end{itemize}
These 93 goals do not cover the far field, and nothing here is proved. They do suggest that the number of switches is bounded: it is four, six or eight at every goal, and constant along each ray over the last factor of four in distance.

\section{Verification}\label{sec:verify}

\begin{enumerate}
\item \textbf{Maximum principle.} The test of Section~\ref{sec:known} is passed by all 8{,}648 best candidates of the main grid and by all best candidates of the refined, wide and fixed-heading grids and of the grids of Section~\ref{sec:scan}. For the five-switch candidates, where extremality requires a rank deficiency, the fifth singular value of $A$ is below $10^{-6}$ of the largest (median $10^{-8}$ on the principal headings). As a control, the test is failed by eight slower feasible bang-bang solutions for the goal $(1,1,\pi/4)$ and by the turn--drive--turn trajectory.
\item \textbf{Bounds.} No computed time on any grid, far grid or ray violates~\eqref{eq:lbtheta}, evaluated with the turn of the trajectory (116{,}021 stored trajectories), or~\eqref{eq:ub}; the two exact families are reproduced to $10^{-12}$.
\item \textbf{Symmetry.} The times at $(x,y)$ and $(-x,-y)$, obtained from independent searches, differ by at most $1.2\times10^{-10}$ on the main and fixed-heading grids, the first wide grid and the refined grids of the principal headings. On the denser wide grid and the grids of Section~\ref{sec:scan} the largest difference is $3\times10^{-8}$, below the constraint tolerance, with one exception: at the goal $(-2.0b,1.4b)$ for $\theta_g=19\pi/32$, which requires the longer rotation, the search on the smaller refined grid stopped at an extremal $4.8\times10^{-4}$ slower than the one found at the mirror goal and, for the same goal, on the larger grid. We substituted the faster trajectory, which is the mirror one driven in reverse; the structure class is the same.
\item \textbf{Direct method.} We minimized $T$ over piecewise-constant accelerations on equal intervals, with no assumption on structure. Such controls are admissible, so the result estimates $T^*$ from above, to within its own terminal residual; it should approach the optimum from above as the number of intervals grows and should never fall below it. With 40 intervals on 200 randomly chosen goals, the result was never below the switch-time result; the median excess was $0.05\%$, and 196 results were within $0.3\%$; the other four stopped at a local minimum up to $12\%$ slower. Applied with 24 intervals to all 36{,}024 goals of the main, wide, refined and fixed-heading grids, it was never below the switch-time result by more than $5\times10^{-11}$ and was within $1\%$ of it at every goal, with a median excess of $0.14\%$ (\ref{app:direct}).
\item \textbf{More switches.} The rerun with $K=5$ of Section~\ref{sec:method} uses one random start per sign pair, which is too few to find six-switch trajectories where they exist. We therefore repeated the search with up to five switches per wheel from two to six random starts for each initial-sign pair and rotation target, at one goal of each mirror pair of every grid in the square $|x_g|,|y_g|\le6b$: 25{,}525 goals. No trajectory faster than the stored one by more than $10^{-7}$ was found. At 73 goals the new search was slower, which shows that it is not exhaustive either (\ref{app:direct}).
\item \textbf{Integral identity.} The identity~\eqref{eq:identity} was evaluated on 540 best candidates of the main grid, 60 per heading, with the adjoint recovered by the extremality test: the two sides agree to $3\times10^{-7}$ in relative terms, which is the accuracy of the quadrature used.
\item \textbf{Sensitivity.} The results were tested against the number of random starts, the neighbour sweeps, the grid spacing, the optimizer tolerance, the integration scheme and the threshold below which a segment is removed (\ref{app:sens}). In a sample of 360 goals re-solved from up to 192 new starts, no start improved on the stored trajectory; a tighter optimizer tolerance changes the times by at most $5\times10^{-13}$; and the structure labels of the main grid are unchanged for thresholds between $10^{-9}T$ and $10^{-5}T$. Region boundaries on the maps are known only to the grid spacing, and a region narrower than the spacing can be missed.
\end{enumerate}
The checks of the far grid are reported in Section~\ref{sec:far}.

\section{Comparison with Reister and Pin}\label{sec:rp}

Reister and Pin~\cite{reister1994} use an acceleration bound of $0.5$~m/s$^2$ and a wheel spacing of $0.76$~m, with fixed heading; this is~\eqref{eq:model} with $b=0.76$ after dividing lengths by the acceleration bound. They denote by $T$ half the trajectory time. Table~\ref{tab:rp} compares the values they report with our recomputation.

\begin{table}[H]\centering
\caption{Values reported in~\cite{reister1994} and recomputed here (metres, seconds, radians).}\label{tab:rp}
\begin{tabularx}{\textwidth}{L>{\raggedright\arraybackslash}p{3.7cm}>{\raggedright\arraybackslash}p{4.0cm}}
\toprule
Quantity & Reported & Recomputed\\
\midrule
$T^2$ for a pure rotation of $\pi$ & $2.4$ & $2.388$\\
Half-time to rotate $90^\circ$ & $1.095$ & $1.093$\\
Ratio $\tau_m/T$ of their Fig.~4 at $T=2$ and $T=4$ & $0.35$, $0.09$ & $0.348$, $0.088$\\
End point of the three-switch example $(T,\tau)=(\sqrt{10},0.4)$ & $(0.66,\,4.03)$ & $(0.640,\,4.035)$\\
\quad necessary conditions with free final heading & satisfied & satisfied\\
Four-switch example, $T^2=10$, $\tau=2.84$, heading $0.8$: first left-wheel switch & $0.52$ & $0.515$\\
\quad configuration reached & $(0.20,\,3.43,\,0.80)$ & $(0.187,\,3.429,\,0.800)$\\
\quad necessary conditions & satisfied & satisfied\\
Fastest time to $(3,3,0.80)$ & $6.18$ & $6.174$ \ ($2|2$)\\
Fastest time to $(3,3,1.57)$ & $6.36$ & $6.356$ \ ($3|1$)\\
Fastest time to $(3,3,3.14)$ & $7.15$ & $7.143$ \ ($3|1$)\\
Rotate--translate--rotate times & $7.59$, $8.92$, $10.06$ & $7.582$, $8.915$, $10.047$\\
\bottomrule
\end{tabularx}
\end{table}

The agreement is approximate: the times differ by at most $0.2\%$, the recomputed ones being the lower, and the coordinates by at most $0.02$~m. Several recomputed values do not round to the published figure, for instance $0.640$ against $0.66$ and $6.174$ against $6.18$. Differences of this size are what rounding of the published inputs ($\tau$, the headings and the wheel spacing) can produce, but we did not propagate that uncertainty. For the three goals of their Table~1 and for the configuration reached by their four-switch example, a search with up to five switches per wheel, from 30 random starts for each sign pair, returns the same four-switch trajectory, and it passes the extremality test. Their results are reproduced for these goals, which lie three to five metres from the start, that is, 9 to 11 half-wheelbases. This is just inside the distance at which the best candidates begin to have six switches in the same direction (Section~\ref{sec:far}).

\begin{figure}[!htb]\centering
\includegraphics[width=\textwidth]{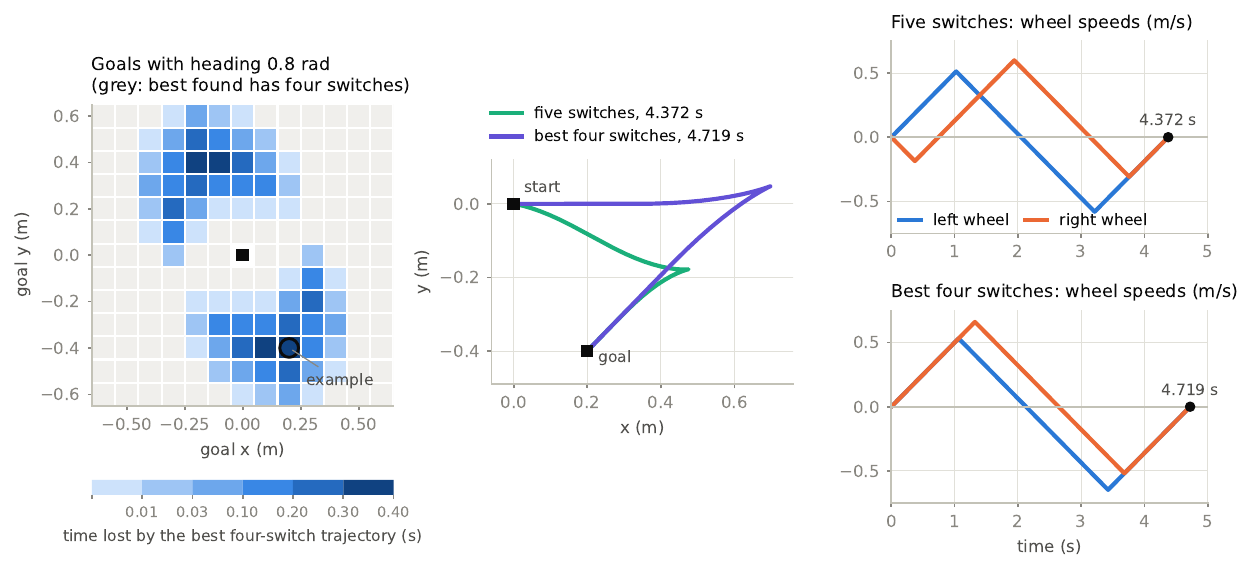}
\caption{The setting of~\cite{reister1994} ($a_{\max}=0.5$~m/s$^2$, wheel spacing $0.76$~m), goal heading $0.8$~rad. Left: time lost by the best four-switch trajectory relative to the five-switch candidate, by goal position; the square is the start. Centre: paths of the axle midpoint to the goal $(0.2,-0.4)$. Right: wheel speeds of the two trajectories.}\label{fig:rp}
\end{figure}

Their general conclusion fails closer to the start. On a $13\times13$ grid of goal positions within $0.6$~m of the start, at their example heading of $0.8$~rad, the best candidate has five switches at 70 of 168 goals. For each of these we searched all four-switch structures from 50 random starts per structure and initial-sign pair; the best four-switch trajectory was slower in every case, by a median of $0.034$~s and at most $0.346$~s, and was not extremal at 68 of the 70 goals. The largest gap occurs at the goal $(0.2,\,-0.4,\,0.8)$:
\begin{itemize}
\item \textbf{Five switches:} $4.372$~s. The left wheel starts at $+a_{\max}$ and switches at $1.025$ and $3.211$~s; the right wheel starts at $-a_{\max}$ and switches at $0.372$, $1.942$ and $3.756$~s. The trajectory is extremal.
\item \textbf{Best four switches:} $4.719$~s (3{,}000 random starts), of type $2|2$ and not extremal.
\item \textbf{Independent confirmation:} the direct method of Section~\ref{sec:verify}, which assumes no structure, reaches the goal in $4.374$~s with 60 intervals. Since that control is admissible, no four-switch trajectory found can be optimal.
\end{itemize}
The five-switch region lies within about $1.6$ half-wheelbases of the start, at shorter times than most of the cases plotted in~\cite{reister1994} (Figure~\ref{fig:rp}).

\section{Comparison with Renaud and Fourquet}\label{sec:rf}

Renaud and Fourquet~\cite{renaud1997} normalize lengths so that their state equations are~\eqref{eq:model} with $b=1/\pi$ and unit acceleration bound, with fixed heading. Their numbered controls 5-38 and 5-51 have five sequences (structure $2|2$), and their control 7-102 has seven (structure $3|3$). Using $b=1/\pi$ and fixed heading $\theta_g=\pi/2$ we recomputed the quantities they report (Table~\ref{tab:rf}).

\begin{table}[H]\centering
\caption{Values reported in~\cite{renaud1997} and recomputed here, in their units. E: extremal; nE: not extremal.}\label{tab:rf}
\begin{tabularx}{\textwidth}{>{\raggedright\arraybackslash}p{3.9cm}L>{\raggedright\arraybackslash}p{2.8cm}>{\raggedright\arraybackslash}p{3.9cm}}
\toprule
Goal position & Quantity & Reported & Recomputed\\
\midrule
$S=(-0.4988,\,0.4988)$ & time of control 5-51 & $3.1504$ & $3.15054$ (E, limit case)\\
 & time of control 5-38 & $3.2301$ & $3.23009$ (E)\\
$T=(-0.5354,\,0.5354)$ & common time of 5-38 and 5-51 & $3.2538$ & $3.25379$ (E), $3.25361$ (nE)\\
$(-0.516388,\,0.516388)$ & 7-102 with $t_f=3.2$ & extremal & extremal at $(-0.516388,\,0.516388)$\\
 & best five-sequence control & above $3.2$, nE & $3.20042$ (nE)\\
\bottomrule
\end{tabularx}
\end{table}

The agreement confirms that the two formulations coincide and that our test reproduces their extremality verdicts. For the seven-sequence control we imposed their symmetry relations and $t_f=3.2$, which leaves a one-parameter family of controls ending on the diagonal $y=-x$ with heading $\pi/2$. The switch matrix $A$ loses rank at exactly one member of the family, with switch times $0.00597$, $0.64017$, $0.96581$ and their mirror images (fifth singular value $10^{-11}$ of the largest). That control passes the sign conditions and ends at $(-0.516388,\,0.516388)$, the position they report, to all six published digits.

\begin{figure}[!htb]\centering
\includegraphics[width=\textwidth]{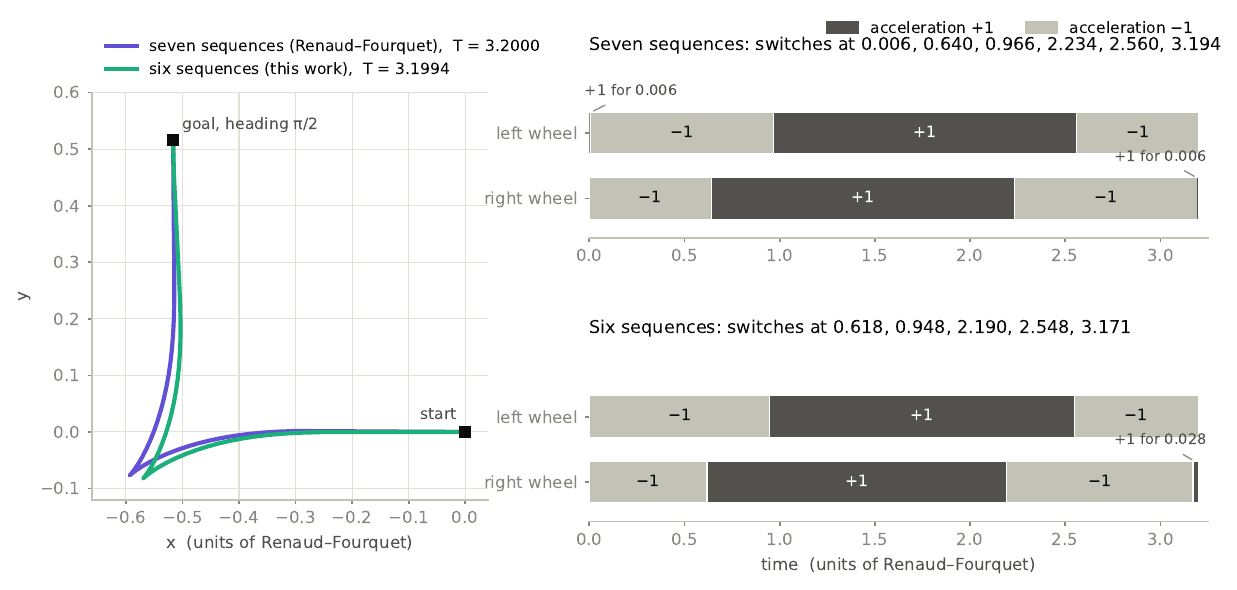}
\caption{The example configuration of~\cite{renaud1997}, in their units. Left: paths of the axle midpoint under their seven-sequence extremal and under the faster six-sequence extremal. Right: wheel accelerations over time for the two controls. The two differ mainly near the start and the end, where the seven-sequence control has first and last segments of length $0.006$ and the six-sequence control a last segment of length $0.028$.}\label{fig:rf}
\end{figure}

We then searched that goal without restricting the structure.
\begin{itemize}
\item \textbf{A six-sequence extremal is faster.} With fixed heading, the best trajectory found has structure $2|3$ and $T=3.19944$, below $3.2$. The left wheel starts at $-1$ and switches at $0.948$ and $2.548$; the right wheel starts at $-1$ and switches at $0.618$, $2.190$ and $3.171$. It passes the extremality test, and an independent adaptive integration confirms that it reaches the goal. It was computed for the six-digit goal, which differs from the endpoint of our reconstruction of control 7-102 by $5\times10^{-9}$ in each coordinate; the time margin of $5.6\times10^{-4}$ is five orders of magnitude larger, and the durations of both controls are given to full precision with the data. The seven-sequence control 7-102 is therefore extremal but not optimal at this configuration (Figure~\ref{fig:rf}).
\item \textbf{Six sequences in the zone, not seven.} On a $13\times15$ grid of positions with $-0.56\le x\le-0.44$ and $0.42\le y\le0.56$, which contains their zone, the best candidate has four switches at 97 goals and five at 98; none has more, and all are extremal. This supports their conclusion that five sequences are not always enough, and locates their zone on the five-switch band visible at $\theta_g=\pi/2$ in Figure~\ref{fig:maps} near $(-1.6b,\,1.6b)$.
\item \textbf{Heading modulo $2\pi$ changes the answer there.} If the vehicle may finish at $\theta=-3\pi/2$, a five-sequence trajectory with structure $1|3$ reaches the same goal in $T=3.15877$ and is extremal.
\end{itemize}

\section{Discussion}\label{sec:disc}

\paragraph{Relation to earlier reports} The specific trajectories and times published in~\cite{reister1994} are reproduced approximately (Section~\ref{sec:rp}), and at their example goals our strongest search also returns four-switch trajectories. Their general statement that four switch times are optimal for every configuration does not hold. Far from the start it is disproved: six switches are required at two goals, and the best candidates have six at many more. Near the start the computations contradict it: the best candidates have five switches at about one goal in twenty of our window, in line with the zone that~\cite{renaud1997} first identified. Our results differ from~\cite{renaud1997} in one respect: the seven-sequence extremal proposed there as a candidate optimum is beaten by a six-sequence extremal. They presented it only as a candidate, so this is a refinement rather than a contradiction, and their expectation that trajectories with more sequences matter is borne out far from the start. The assumption of four switch times in~\cite{zheng1999} rests on~\cite{reister1994} and needs the same qualification, as the next paragraph shows.

\paragraph{Prescribed non-zero final velocities}\label{sec:zheng} Zheng et al.~\cite{zheng1999} extend~\cite{reister1994} to a vehicle that starts at rest and must reach a pose with prescribed final translational and rotational velocities, and they assume four switch times. Their paper gives no numerical example that we could reproduce, so we tested the assumption itself on 180 random targets with $b=1$: positions uniform in $[-3,3]^2$, headings uniform in $(-\pi,\pi)$ and fixed, final speed uniform on $\{\pm0.5,\pm1\}$ and final turning rate $0$ with probability $1/2$ and $\pm0.3$ with probability $1/4$ each. Each target was searched from 560 random starts over layouts with up to six switches per wheel. The fastest trajectory found has four switches at 134 targets, five at 43 and six at 3, and all 180 pass the extremality test. At each of the 46 targets with more than four switches the best four-switch trajectory found is slower and fails the test; the loss has a median of $0.12\%$ of $T$, exceeds $1\%$ at seven targets and reaches $13\%$. Searches with up to eight switches per wheel at these 46 targets, the direct method and a repetition of the whole search with different random starts changed none of these results. These computations are evidence against the four-switch assumption in this setting; they do not prove that it fails at any target, and the time lost by imposing it is usually below one percent. In this setting the identity~\eqref{eq:identity} acquires a boundary term, so Lemma~\ref{lem:normal} and Theorem~\ref{thm:finite} do not carry over: the trajectories are bang-bang candidates found numerically, and we claim neither normality nor a bound on the number of switches.

\paragraph{The number of switches} In the bounded-velocity problem four actions suffice for every pair of configurations~\cite{balkcom2002}. No statement of this kind with five wheel switches holds here: the number needed depends on the distance to the goal measured in half-wheelbases. In our computations it is at most five within $6b$ and six from $7b$ on for a heading change of $\pi$; the lower bound of six is proved at $(12b,0,\pi)$ and $(30b,0,2\pi/3)$. Farther out it is six or eight, and along the eight rays of Table~\ref{tab:rays} the structure is the same from $70b$ to $300b$ (Section~\ref{sec:farther}). Theorem~\ref{thm:finite} guarantees that each optimum has finitely many switches. The rays suggest that their number is also bounded over all goals, but they are a small sample and we have no proof. Where we followed it, the six-switch region begins with the birth of a pair of switches in the interior of a segment, where a switching function becomes tangent to zero; the short reversal of one wheel at the start or end of the motion, which changes the heading slightly while the vehicle is slow and so displaces the far end of a long run at little cost, is already present in the four-switch candidates there. Section~\ref{sec:words} excludes patterns only when one wheel switches once; a bound for general patterns needs an analysis of the far field, for which the limit of long motions, where $T^*/(2\sqrt d)\to1$ and the short segments shrink, is the natural starting point. We have not attempted it.

\paragraph{The form of a synthesis} The boundaries of Section~\ref{sec:bound} suggest the form a complete synthesis would take near the start: the three-switch surfaces~\eqref{eq:three} are explicit, the birth curves are level sets of an endpoint multiplier on the four-switch families and satisfy~\eqref{eq:birth}, and the remaining boundaries are candidate cuts, of the kind that the bounded-velocity synthesis has. Beyond $6b$ a fourth kind appears. On five of the six rays along which we followed the six-switch region to its inner edge, the boundary is the set of goals whose four-switch extremal has a switching function with a double zero in the interior of a segment (Section~\ref{sec:fargrid}), which is again an explicit condition on the four-switch families. On the sixth ray, $(0,d,\pi)$, where the trajectory is symmetric under time reversal, the two new switches appear at an existing switch, which becomes a triple zero.

\paragraph{Speed bounds} The model has no speed bound, and the peak speed of a motion of length $d$ grows as $\sqrt d$, so the far field is where a speed limit would bind first. Adding bounds $|\omega_i|\le\omega_{\max}$ only removes trajectories. A trajectory that is optimal here therefore remains optimal for a speed-limited vehicle whenever its wheel speeds stay within the limit, and since $|\omega_i|\le T/2$ along any rest-to-rest motion this includes every goal with $T^*\le2\omega_{\max}$. The present results are the low-speed regime of that problem. For long motions we expect arcs of constant speed and a structure closer to that of~\cite{balkcom2002}, and we expect the growth of the number of switches with distance to stop; we have not tested this. To our knowledge the time-optimal synthesis with both bounds is open: existing numerical approaches optimize the timing on a prescribed path~\cite{wu2000,li2025}, optimize it jointly with a restricted parameterization of the path geometry~\cite{vanloock2013,okuyama2021}, or optimize a parameterized control directly~\cite{piccagli2008}, often under additional physical constraints. For a car-like robot with both bounds, the path primitives are known~\cite{benasher2022} but not the synthesis.

\paragraph{Limitations} The optimization is local with multiple starts and cannot certify global optimality; the only statements proved here are those of Sections~\ref{sec:chatter}--\ref{sec:words}, Propositions~\ref{prop:singular} and~\ref{prop:crease}, and Theorem~\ref{thm:cert} and Proposition~\ref{prop:cert12}, which are computer-assisted and concern one goal each. For every stored goal of the grids, rays and survey, the set of heading lifts searched is exhaustive relative to the lowest time found and the bound~\eqref{eq:lbtheta}; within each lift it is the same local search, and the points located by bisection were not enumerated separately. The direct method, applied to every goal of the main, wide, refined and fixed-heading grids and to a sample of the others, estimates the optimum from above only, so it can expose a missed faster trajectory but cannot prove that none exists; its resolution, about $0.1\%$, is also too coarse to see the smallest gains from a sixth switch. The main window is limited to $|x_g|,|y_g|\le3b$, nine headings and a spacing of $0.2b$, refined to $0.1b$ on the whole window at ten headings and on part of it at four more; the wide grid has a spacing of $0.25b$ and the far grid $0.5b$. The far grid has seven headings, with only its outer part computed at three more. Regions thinner than the grid can be missed, as the five-switch sliver at $3\pi/4$ and the five-switch bands at $5\pi/8$ show (Section~\ref{sec:scan}), and headings between those computed are not covered. On the far grid only one goal of each mirror pair was computed, so the symmetry check rests on a sample there. The numbers of switches reported beyond $12b$ come from 93 goals, most of them on eight rays, and the search from random starts was $8\%$ off at one of them before the passes along the ray. The kind of boundary at which the six-switch region begins was determined on six rays only, and the boundaries of the five-switch bands of the far grid were not classified. Boundaries were located by bisection at a spacing of $0.05b$ and then traced by continuation, only inside $[-2b,2b]^2$ and at nine headings. The bisection can miss a region thinner than $0.05b$ wherever its two neighbours do not differ visibly, since the test for a third trajectory is applied only where they do. Which part of a traced curve bounds a region is known only from the bisected points, whose classification rests on comparing two nearby numerical candidates; the conditions stated for the boundaries were checked numerically. Searches allowed at most five switches per wheel in the square $|x_g|,|y_g|\le6b$ and at most eight beyond. The comparisons between trajectories with different numbers of switches are differences between the lowest times found by the same local search under two restrictions. Each time is an upper estimate of the corresponding restricted optimum, so their difference is neither an upper nor a lower bound on the true loss; it is the observed difference between the best candidates found. An earlier, less thorough search overstated the largest gaps severalfold, which is why we report medians, repeated the search with eight times as many starts at the largest gaps, and stress-tested the examples of Section~\ref{sec:rp}. The test with prescribed non-zero final velocities uses 180 random targets and gives no bound on the number of switches in that setting.

\section{Conclusion}

For rest-to-rest motion of a differential drive with bounded wheel accelerations, the maximum principle retains the geometric organization of the bounded-velocity problem, with switching governed by integrated distances from a line in the plane. Optimal controls are bang-bang with finitely many switches, and the patterns in which one wheel switches once are restricted by the angle through which the vehicle turns. A numerical candidate synthesis within six half-wheelbases of the start finds fastest trajectories with four switches for most goals and five for a minority, and none with more; the slope of the crease of the optimal time along the line of straight motions is proved; the regions of this candidate synthesis are bounded by explicit three-switch curves, by curves on which a switching function vanishes at an endpoint, and by curves on which two distinct candidates tie. Farther away five switches are not enough: this is proved for two goals, twelve and thirty half-wheelbases away, and observed from seven half-wheelbases on. Along rays out to three hundred half-wheelbases the best candidates have six or eight switches, and their structure stops changing with the distance. The four-switch rule of Reister and Pin is thus disproved far from the start and contradicted by the computations near it, the seven-sequence candidate of Renaud and Fourquet is improved by a six-sequence extremal, and the computations with prescribed non-zero final speeds are evidence against the four-switch assumption there as well. Whether the number of switches is bounded over all goals, what the synthesis looks like far from the start, and how both change under a speed limit are the open questions.

\section*{CRediT authorship contribution statement}
\textbf{Ubaldo Ruiz:} Conceptualization, Methodology, Formal analysis, Software, Validation, Investigation, Visualization, Writing -- original draft, Writing -- review \& editing.

\section*{Declaration of competing interest}
The author declares no known competing financial interests or personal relationships that could have appeared to influence the work reported in this paper.

\section*{Declaration of generative AI and AI-assisted technologies in the manuscript preparation process}
During the preparation of this work the author used Claude (Anthropic) to assist with the derivations, the code, the numerical experiments and the writing. The author reviewed and edited the content as needed and takes full responsibility for the content of the published article.

\section*{Funding}
This research did not receive any specific grant from funding agencies in the public, commercial, or not-for-profit sectors.

\section*{Data availability}
The complete certificates of the two computer-assisted proofs (sources, derivation, build instructions, inputs, outputs of the final runs and the records of our reruns and controls), the code and data that produce every table and figure, and the stored trajectories of all grids are available from the author upon request.

\appendix
\section{Singular arcs}\label{app:singular}

Reister and Pin~\cite{reister1994} proved that singular solutions are either inadmissible or bang-bang, the admissible case being straight-line motion with equal controls. The following proposition restates this for optimal trajectories in geometric terms, with a short proof in the notation of Section~\ref{sec:pmp}.

\begin{proposition}\label{prop:singular}
Let a trajectory be time-optimal for~\eqref{eq:model}--\eqref{eq:bc} and suppose $\mu_1\equiv0$ on an open interval $I$. Then on $I$: (i) wheel~2 lies on the $\eta$-line; (ii) the heading is parallel to the $\eta$-line; (iii) $\omega_1=\omega_2$, so the vehicle moves straight; (iv) $a_1=a_2=\pm1$ almost everywhere, with at most one sign change. The symmetric statement holds for $\mu_2$.
\end{proposition}

\begin{proof}
On $I$ we have $\dot\mu_1=\ddot\mu_1=0$, that is, $\varphi_1\equiv0$ and $\omega_2\varphi_3\equiv0$.

\emph{Step 1: $\varphi_3\equiv0$.} If $\varphi_3\ne0$ on a subinterval $J$, then $\omega_2\equiv0$ on $J$ and $a_2=0$ almost everywhere on $J$. By~\eqref{eq:law}, $\mu_2\equiv0$ on $J$, hence $\varphi_2\equiv0$ and $\dot\varphi_2=\omega_1\varphi_3=0$ gives $\omega_1\equiv0$. The vehicle is at rest on $J$, and deleting $J$ yields a faster admissible trajectory, a contradiction.

\emph{Step 2: $\varphi_2$ is a nonzero constant.} It is constant since $\dot\varphi_2=\omega_1\varphi_3=0$. If it vanished, then $\varphi_1=\varphi_2=\varphi_3=0$; as the three vector fields that define them are linearly independent, $c_1=c_2=c_3=0$. By~\eqref{eq:mudot} both $\mu_i$ are then constant on $[0,T]$, with $\mu_1\equiv0$ and, by nontriviality, $\mu_2\ne0$. Then $a_2$ has constant sign on $[0,T]$ and $\omega_2(T)=\pm T\ne0$, contradicting~\eqref{eq:bc}.

\emph{Step 3.} From $\dot\varphi_3\equiv0$ and $\varphi_1\equiv0$ we get $(\omega_2-\omega_1)\varphi_2\equiv0$, so $\omega_1\equiv\omega_2$ and $a_1=a_2$ almost everywhere.

\emph{Step 4.} $\dot\mu_2=-\varphi_2$ is a nonzero constant, so $\mu_2$ has at most one zero on $I$; elsewhere $a_2=-\sign(\mu_2)=\pm1$ and $a_1=a_2$.
\end{proof}

\begin{remark}
The singular control lies on the boundary of the control set, so a singular arc is indistinguishable from a bang arc with equal accelerations and $\omega_0=0$. The arc is of second order, since $a_1$ first appears in the fourth derivative of $\mu_1$.
\end{remark}

\section{The positive-integral lemma}\label{app:positive}

\begin{lemma}\label{lem:positive}
Let $I$ and $J$ be defined by~\eqref{eq:IJ} with the heading~\eqref{eq:theta13}. If $h\ge\max(p,q)>0$ and $0<pq/b\le\pi$, then $\Rea(I\overline J)>0$.
\end{lemma}
\begin{proof}
Exchanging $p,q$ sends $I,J$ to $e^{-i\vartheta}\overline I,e^{-i\vartheta}\overline J$, so the real product is unchanged. Assume $p\ge q$. Set
\[
 D=p-q,\quad L=p+q,\quad \delta=\frac{pq}{2b}\le\frac\pi2,\quad h=p+G,\quad G\ge0.
\]
In the turn-centred coordinate $u=r+D/2$,
$\theta=-\delta-f(u)$ with $f$ odd, increasing, and $0\le f(u)\le\delta$ for $u\ge0$. Put
\[
 C=\int_{-p}^q\cos(\theta(r)+\delta)\dd r>0,
 \qquad J_\Lambda=\int_{-p}^q \Lambda(r)e^{i\theta(r)}\dd r.
\]
A hat denotes multiplication by $e^{i\delta}$, and $I_h$, $J_h$ denote $I$ and $J$ as functions of $h$ with $p$ and $q$ fixed, so that $I_p$, $J_p$ are their values at $h=p$. The straight initial and final intervals give
\begin{equation}
 \widehat I_h=C+(2h-L)\cos\delta-iD\sin\delta,
 \quad I_h=I_p+2Ge^{-i\delta}\cos\delta,
 \quad J_h=J_p+GJ_\Lambda.\label{eq:hpoly}
\end{equation}
We first note that $\Rea\widehat J_p>0$ and $\Ima\widehat J_p\le0$. The first follows from $\cos f\ge0$. For the second, pair $u$ and $-u$ in the weight $F_h(r)=\Lambda(r)(h-|r|)$. For $0\le u\le D/2$,
\[
 F_h(-u-D/2)-F_h(u-D/2)=\frac{2u(h-p)}p.
\]
For $D/2\le u\le L/2$, set $s=L/2-u\in[0,q]$. The same difference is
\[
 \frac{Ds}{pq}(h-L+s).
\]
At $h=p$, these are respectively zero and $Ds(s-q)/(pq)\le0$. Multiply by $\sin f(u)\ge0$ and integrate. Since
$\widehat I_p=C+D\cos\delta-iD\sin\delta$, this proves
\begin{equation}
 \Rea(I_p\overline J_p)>0.\label{eq:basepos}
\end{equation}

Next differentiate the unweighted turn integral at fixed product $pq$. A direct differentiation of \eqref{eq:theta13} gives
$\partial_p\theta|_{pq}=-q\Lambda /b$. Writing $C_p=\partial_p C|_{pq}$ and accounting for the moving endpoints yields
\begin{equation}
 \Rea\widehat J_\Lambda=\frac{bL}{pq}\sin\delta>0,\qquad
 \Ima\widehat J_\Lambda=\frac bq\left(C_p-\frac Dp\cos\delta\right).
\end{equation}
Consequently,
\begin{equation}
 \Rea(I_p\overline J_\Lambda)
 =\frac{b\sin\delta}{pq}
   \left(LC-pD C_p+2pD\cos\delta\right)>0.\label{eq:mixedpos}
\end{equation}
To justify the last inequality, $D=0$ is immediate. If $D>0$, put $\beta=q^2/(2b)<\delta$. From the linear middle part and the quadratic outer parts of the heading,
\begin{align}
 C&=\frac{2b}{q}\sin(\delta-\beta)
      +2\int_0^q\cos\left(\delta-\frac{s^2}{2b}\right)\dd s,\\
 \frac CD&=\frac{N(\beta)}{\delta-\beta},\qquad
 N(\beta)=\sin(\delta-\beta)+2\beta Q(\beta),\\
 Q(\beta)&=\int_0^1\cos(\delta-\beta s^2)\dd s>0.
\end{align}
Integration of $\frac{\dd}{\dd s}[s\cos(\delta-\beta s^2)]$ gives $N'(\beta)=Q(\beta)$. Thus $C/D$ is strictly increasing in $\beta$, and strictly decreasing in $p$ at fixed $pq$. Since $D_p=L/p$, this gives $LC-pD C_p>0$, proving \eqref{eq:mixedpos}.

Finally expand \eqref{eq:hpoly}:
\begin{align*}
 \Rea(I_h\overline J_h)
 &=\Rea(I_p\overline J_p)
 +G\left[\Rea(I_p\overline J_\Lambda)+2\cos\delta\,\Rea\widehat J_p\right]\\
 &\quad+2G^2\cos\delta\,\Rea\widehat J_\Lambda>0.
\end{align*}
All coefficients are non-negative, and the constant and linear coefficients are strictly positive.
\end{proof}
\section{Proof of Proposition~\ref{prop:crease}}\label{app:crease}

By the symmetries of Section~\ref{sec:bounds}, $T^*(x,y,0)=T^*(-x,-y,0)=T^*(x,-y,0)$, so we take $x_g=x>0$. For a rest-to-rest trajectory of duration $T=2h$ write
\[
\alpha=\dot v=\tfrac12(a_1+a_2),\qquad \beta=b\,\ddot\theta=\tfrac12(a_2-a_1),\qquad V_0(t)=\min(t,T-t).
\]
Then $|\alpha|+|\beta|=\max(|a_1|,|a_2|)\le1$, rest at both ends gives $\int_0^T\alpha\dd t=\int_0^T\beta\dd t=0$, and $|v|\le V_0$ because $|\dot v|\le1$ and $v(0)=v(T)=0$.

\begin{lemma}[Lower bound]\label{lem:creaselow}
Let a rest-to-rest trajectory of duration $T=2h$ lead from the origin with heading $0$ to the position $(x,y)$, $x>0$, with zero net turn, $\theta(T)=0$. Then $\delta=h^2-x$ is non-negative and
\begin{equation}\label{eq:creaselow}
\frac{3b\,|y|}{h^2}\ \le\ \delta+\Bigl(\frac{h^2}{8b^2}+\frac{3}{2h^2}\Bigr)\delta^2+\frac{\delta^3}{4b^2}.
\end{equation}
\end{lemma}
\begin{proof}
\emph{Step 1: the heading stays small.} The path is at least as long as $x$, so $\int_0^T|v|\dd t\ge x$, and by~\eqref{eq:lbtheta} $\int_0^T(|v|+b|\dot\theta|)\dd t\le h^2$. Hence $\delta\ge0$, $\int_0^T|v|\dd t\le h^2$ and $\int_0^T b|\dot\theta|\dd t\le\delta$. Since $\theta(0)=\theta(T)=0$, this gives $|\theta(t)|\le\vartheta:=\delta/(2b)$ for all $t$.

\emph{Step 2: turning costs distance.} Since $\int_0^T\alpha=0$,
\begin{align*}
\int_0^Tv\dd t&=\int_0^T(T-s)\,\alpha(s)\dd s=\int_0^T(h-s)\,\alpha(s)\dd s\\
&\le\int_0^T|h-s|\bigl(1-|\beta(s)|\bigr)\dd s=h^2-B,
\qquad B=\int_0^T|s-h|\,|\beta(s)|\dd s .
\end{align*}
Moreover $x=\int_0^Tv\cos\theta\dd t=\int_0^Tv\dd t-\int_0^Tv(1-\cos\theta)\dd t$, and the last integral is at most $\tfrac12\vartheta^2\int_0^T|v|\le\tfrac12h^2\vartheta^2$ in absolute value. Therefore
\begin{equation}\label{eq:creaseB}
B\le\delta+\tfrac12h^2\vartheta^2,\qquad \int_0^T(V_0-v)\dd t=h^2-\int_0^Tv\dd t\le\delta+\tfrac12h^2\vartheta^2 .
\end{equation}

\emph{Step 3: the sideways displacement.} Because $\theta(0)=\dot\theta(0)=0$, $b\,\theta(t)=\int_0^t(t-s)\beta(s)\dd s$, and $\theta(T)=0$ with $\int_0^T\beta=0$ gives $\int_0^Ts\,\beta(s)\dd s=0$. Write
\[
y=\int_0^Tv\sin\theta\dd t=\int_0^TV_0\,\theta\dd t+\int_0^T(v-V_0)\,\theta\dd t+\int_0^Tv\,(\sin\theta-\theta)\dd t .
\]
Exchanging the order of integration, $b\int_0^TV_0\theta\dd t=\int_0^T\beta(s)G(s)\dd s$ with $G(s)=\int_s^T(t-s)V_0(t)\dd t$, and a direct computation gives, with $\sigma=s-h\in[-h,h]$,
\[
G=\frac{h^3}{6}-\frac{h^2\sigma}{2}+\frac{h\sigma^2}{2}-\frac{|\sigma|^3}{6}.
\]
The affine part integrates to zero against $\beta$, and $0\le\tfrac12h|\sigma|-\tfrac16\sigma^2\le\tfrac13h^2$ for $|\sigma|\le h$, so
\[
b\,\Bigl|\int_0^TV_0\,\theta\dd t\Bigr|=\Bigl|\int_0^T\beta(s)\,|\sigma|\Bigl(\frac{h|\sigma|}{2}-\frac{\sigma^2}{6}\Bigr)\dd s\Bigr|\le\frac{h^2}{3}\,B .
\]
The two remaining terms are bounded by $\vartheta\int_0^T(V_0-v)\dd t$ and by $\tfrac16\vartheta^3\int_0^T|v|\dd t\le\tfrac16h^2\vartheta^3$. With~\eqref{eq:creaseB} and $\vartheta=\delta/(2b)$,
\[
b\,|y|\le\frac{h^2}{3}\Bigl(\delta+\frac{h^2\delta^2}{8b^2}\Bigr)+\frac{\delta}{2}\Bigl(\delta+\frac{h^2\delta^2}{8b^2}\Bigr)+\frac{h^2\delta^3}{48b^2},
\]
which is~\eqref{eq:creaselow} after multiplication by $3/h^2$.
\end{proof}
The key step is the bound on $\int\beta G$. It is the weak-duality inequality of a linear program: among signed densities $\beta$ with $\int\beta=\int s\beta=0$, the cost $\int|s-h||\beta|$ of producing a given value of $\int\beta G$ is at least $3/h^2$ times that value, and the bound is approached by densities concentrated at $s=0$, $h$ and $T$, which is where the family below places its short segments.

\begin{lemma}[Upper bound]\label{lem:creaseup}
For $h>0$ and $0\le\varepsilon<h/2$, let wheel~1 have accelerations $-1,+1,-1$ for the durations $\varepsilon,\,h,\,h-\varepsilon$ and wheel~2 accelerations $+1,-1,+1$ for the durations $h-\varepsilon,\,h,\,\varepsilon$. The trajectory is rest-to-rest with duration $2h$ and zero net turn, and its end point satisfies
\[
X(h,\varepsilon)=h^2-2\varepsilon h+O(\varepsilon^2),\qquad Y(h,\varepsilon)=\frac{2h^3}{3b}\,\varepsilon+O(\varepsilon^2),
\]
uniformly for $h$ in a compact subset of $(0,\infty)$.
\end{lemma}
\begin{proof}
Each wheel spends $h$ at each sign, so both end at rest. Here $\beta=1$ on $[0,\varepsilon]$ and $[2h-\varepsilon,2h]$, $\beta=-1$ on $[h-\varepsilon,h+\varepsilon]$ and $\beta=0$ elsewhere, while $\alpha=\pm1$ where $\beta=0$. Thus $v$ vanishes on $[0,\varepsilon]$, grows at unit rate to $h-2\varepsilon$ at $t=h-\varepsilon$, stays constant until $h+\varepsilon$ and decreases symmetrically, so that $\int_0^{2h}v\dd t=h(h-2\varepsilon)$. The heading is symmetric about $t=h$, hence $\theta(2h)=0$; it satisfies $0\le\theta\le\varepsilon(h-\varepsilon)/b$, and $\theta(t)=\varepsilon(2t-\varepsilon)/(2b)$ on $[\varepsilon,h-\varepsilon]$. Therefore $X=\int v\cos\theta=h^2-2\varepsilon h+O(\varepsilon^2)$, and
\[
\int_0^{2h}v\,\theta\dd t=\frac{2\varepsilon}{b}\int_0^{h-2\varepsilon}u\Bigl(u+\frac{\varepsilon}{2}\Bigr)\dd u+O(\varepsilon^2)=\frac{2h^3}{3b}\,\varepsilon+O(\varepsilon^2),
\]
with $Y=\int v\sin\theta=\int v\theta+O(\varepsilon^3)$.
\end{proof}

\begin{proof}[Proof of Proposition~\ref{prop:crease}]
\emph{Upper bound.} Let $y>0$; the case $y<0$ follows by the left--right symmetry. The end point $(X,Y)$ of Lemma~\ref{lem:creaseup} is a continuously differentiable function of $(h,\varepsilon)$, with $\partial X/\partial h=2h+O(\varepsilon)>0$. For each small $\varepsilon\ge0$ there is therefore a unique $h_\varepsilon$ near $\sqrt x$ with $X(h_\varepsilon,\varepsilon)=x$; it depends continuously on $\varepsilon$ and $h_\varepsilon=\sqrt x+\varepsilon+O(\varepsilon^2)$. The function $\varepsilon\mapsto Y(h_\varepsilon,\varepsilon)$ is continuous, vanishes at $\varepsilon=0$ and equals $2x^{3/2}\varepsilon/(3b)+O(\varepsilon^2)$. By the intermediate value theorem every sufficiently small $y>0$ is attained, for some $\varepsilon=3by/(2x^{3/2})+O(y^2)$, and the corresponding trajectory reaches $(x,y)$ at rest with heading exactly $0$ in time $2h_\varepsilon=2\sqrt x+3by/x^{3/2}+O(y^2)$. This bounds $T^*(x,y,0)$ from above for both versions of the terminal condition.

\emph{Lower bound.} Let $T^*=2h$ be the optimal time for a small $|y|$. By the upper bound, $\delta=h^2-x=O(|y|)$. With heading modulo $2\pi$, a trajectory whose net turn is $2\pi\ell\ne0$ has $T\ge2\sqrt{x+2\pi b}$ by~\eqref{eq:lbtheta}, which exceeds the upper bound once $|y|$ is small; so the net turn of an optimal trajectory is zero, as it is by definition with fixed heading. Lemma~\ref{lem:creaselow} then gives $\delta\ge3b|y|/h^2-O(\delta^2)=3b|y|/x-O(y^2)$, and $T^*=2\sqrt{x+\delta}\ge2\sqrt x+3b|y|/x^{3/2}-O(y^2)$.
\end{proof}
\begin{remark}
Inequality~\eqref{eq:creaselow} is not asymptotic: it holds for every rest-to-rest trajectory with zero net turn that ends with heading $0$. On the 10{,}277 computed trajectories of this kind in our grids it is satisfied, with equality only on the axis $y_g=0$, and it also holds on \CreaseFeasText{} feasible trajectories that are not optimal, taken from unconverged or locally optimal runs of the search.
\end{remark}

\setcounter{table}{0}
\section{Numerical controls}\label{app:details}\label{app:far}\label{app:cert12}\label{app:direct}\label{app:sens}

This appendix records the controls that the main text summarizes. None of them certifies global optimality.

\paragraph{Far grid} The five-switch times compared with the six-switch candidates in Section~\ref{sec:fargrid} come from two searches. The first starts from the best candidate with its shortest segments deleted and from one random start for each of the layouts $2|3$, $3|2$, $1|4$, $4|1$, each sign pair and each rotation, repeated with eight random starts at the 61 goals where the loss exceeded $0.6\%$. The second, with new seeds, adds two random starts for each of the layouts $2|3$ and $3|2$ at every goal; it lowered the five-switch time at nine of the 1{,}375 goals and left the median and the maximum of the loss unchanged. Every goal was also re-solved from the best candidates stored at the same position for the neighbouring headings, with the direction of rotation kept, and no faster trajectory was found. At 420 goals the mirror goal was solved independently, with times that agree to $10^{-13}$, and at 840 goals the direct method was never below the reported time and was within $1\%$ of it. An earlier search from random starts only, at 1{,}116 of the goals, was never faster by more than $4\times10^{-10}$ and was slower at 34.

\paragraph{A goal at the limit of resolution} At $(21.2b,21.2b,\pi/2)$ the procedure first returned a ten-switch trajectory. Re-optimized in each structure with the terminal conditions restored to $10^{-13}$, the times are $11.510141777$ with ten switches, $11.510141770$ with eight and $11.510141762$ with six ($3|3$). The six-switch trajectory passes the strict extremality test, the eight-switch one does not, and the re-solve from the neighbouring distances on the ray returns the six-switch one. The four-switch trajectory is slower by $2\times10^{-4}$.

\paragraph{Heading lifts} The enumeration of admitted lifts (Section~\ref{sec:method}) covers all 93{,}428 stored goals, counting the overlapping grids separately; the integers $\ell$ are computed from the bound for each goal, with no preset maximum. Two of the 81 cases searched belong to the survey and to no ray: the turn $5\pi/2$ at $(-21.2b,21.2b,\pi/2)$, where the fastest trajectory found takes $15.1413$ against the stored $12.5406$, and the turn $8\pi/3$ at $(100b,0,2\pi/3)$, with $23.5257$ against $21.0052$. The points located by bisection in Section~\ref{sec:bound} were not enumerated separately.

\paragraph{Certificate for the goal $(12,0,\pi)$} Of the four tests named in Section~\ref{sec:cert}, the sharpest moves the time threshold. A local search finds the five-switch minimum $8.8882597$ in four of the 32 domains and $8.8920611$, the best four-switch time, in the other twelve domains of $2|3$ and $3|2$. With the threshold at $8.8880$ all sixteen of these domains close; at $8.8885$, $8.8895$ and $8.8915$ exactly the four domains of the first kind fail to close; at $8.8925$ all sixteen fail. The interval computation thus changes its verdict where the independent solver places the minima, to four digits. A domain that fails to close is not a proof that a trajectory exists there; that meaning comes only from the comparison with the solver.

\paragraph{Direct method} In the application to all 36{,}024 goals (Section~\ref{sec:verify}), a first pass with 24 intervals and three starts per rotation target did not converge, or stopped more than $1\%$ above the switch-time result, at 1{,}435 goals. These were repeated from 24 starts per rotation target and, at five goals, with 40 intervals, after which the method was within $0.5\%$ of the switch-time result at 35{,}859 goals ($99.5\%$). On a random sample of 100 goals of each of the nine grids of Section~\ref{sec:scan} it was never below the switch-time result and was within $1\%$ of it at all 900.

\paragraph{More switches} The search of Section~\ref{sec:verify} with up to five switches per wheel used four random starts for each initial-sign pair and rotation target on the main, refined and fixed-heading grids, four to six on the wide grid beyond $3b$, and two on the grids of Section~\ref{sec:scan}.

\paragraph{Sensitivity} At 360 random goals, 40 per heading, re-solved from 24 new starts for each initial-sign pair and rotation target (up to 192 per goal), no start improved on the stored trajectory. The estimated probability that the eight starts per combination of the main computation find it is $0.998$ on average and is below $0.99$ at three goals ($0.64$, $0.85$, $0.97$); the first of these lies on the edge of the window and requires the longer rotation, and its mirror goal returns the same time. The three neighbour sweeps changed the best candidate at one of 4{,}804 goals. At the 441 goals that each refined grid shares with the main grid the times agree to $10^{-10}$ and the structures are identical except where patterns tie exactly; on the common window the share of five-switch goals moves from $16.8\%$ to $17.3\%$ ($\theta_g=0$), from $24.5\%$ to $26.1\%$ ($\pi/4$) and from $7.3\%$ to $8.3\%$ ($\pi/2$). At two of the 8{,}404 goals of the refined grids the search returned spurious segments of total length below $5\times10^{-5}T$, and re-solving gave the simpler structure with the same time. Re-solving 360 best candidates with an objective tolerance of $10^{-15}$ changes $T$ by at most $5\times10^{-13}$, and an adaptive eighth-order integrator reproduces their terminal states to $2\times10^{-12}$. The structure labels of the main grid are unchanged when the threshold below which a segment is removed is $10^{-9}T$ or $10^{-5}T$ instead of $10^{-7}T$, and change at 46 of 8{,}648 goals when it is $10^{-3}T$. The map of $\That$ is well resolved at spacing $0.2b$ except within a few tenths of $b$ of the start and, for $\theta_g=0$, of the line of straight motions.

\bibliographystyle{elsarticle-num}
\bibliography{refs}

\begin{thebibliography}{10}
\expandafter\ifx\csname url\endcsname\relax
  \def\url#1{\texttt{#1}}\fi
\expandafter\ifx\csname urlprefix\endcsname\relax\def\urlprefix{URL }\fi
\expandafter\ifx\csname href\endcsname\relax
  \def\href#1#2{#2} \def\path#1{#1}\fi

\bibitem{balkcom2002}
D.~J. Balkcom, M.~T. Mason, Time optimal trajectories for bounded velocity
  differential drive vehicles, Int. J. Robot. Res. 21~(3) (2002) 199--217.
\newblock \href {https://doi.org/10.1177/027836402320556403}
  {\path{doi:10.1177/027836402320556403}}.

\bibitem{dubins1957}
L.~E. Dubins, On curves of minimal length with a constraint on average
  curvature and with prescribed initial and terminal positions and tangents,
  Am. J. Math. 79~(3) (1957) 497--516.
\newblock \href {https://doi.org/10.2307/2372560} {\path{doi:10.2307/2372560}}.

\bibitem{reeds1990}
J.~A. Reeds, L.~A. Shepp, Optimal paths for a car that goes both forwards and
  backwards, Pac. J. Math. 145~(2) (1990) 367--393.
\newblock \href {https://doi.org/10.2140/pjm.1990.145.367}
  {\path{doi:10.2140/pjm.1990.145.367}}.

\bibitem{sussmann1991}
H.~J. Sussmann, G.~Tang, Shortest paths for the {R}eeds--{S}hepp car: a worked
  out example of the use of geometric techniques in nonlinear optimal control,
  Tech. Rep. SYCON 91-10, Rutgers University (1991).

\bibitem{soueres1996}
P.~Sou{\`e}res, J.-P. Laumond, Shortest paths synthesis for a car-like robot,
  IEEE Trans. Autom. Control 41~(5) (1996) 672--688.
\newblock \href {https://doi.org/10.1109/9.489204}
  {\path{doi:10.1109/9.489204}}.

\bibitem{jacobs1991}
P.~Jacobs, J.-P. Laumond, A.~Rege, Non-holonomic motion planning for
  {H}ilare-like mobile robots, in: Proc. Int. Symp. Intell. Robot., Bangalore,
  1991, pp. 338--347.

\bibitem{fleury1993}
S.~Fleury, P.~Sou{\`e}res, J.-P. Laumond, R.~Chatila, Primitives for smoothing
  mobile robot trajectories, in: Proc. IEEE Int. Conf. Robot. Autom., 1993, pp.
  832--839.
\newblock \href {https://doi.org/10.1109/ROBOT.1993.292080}
  {\path{doi:10.1109/ROBOT.1993.292080}}.

\bibitem{soueres1998}
P.~Sou{\`e}res, J.-D. Boissonnat, Optimal trajectories for nonholonomic mobile
  robots, in: J.-P. Laumond (Ed.), Robot Motion Planning and Control, Vol. 229
  of Lecture Notes in Control and Information Sciences, Springer, 1998, pp.
  93--170.
\newblock \href {https://doi.org/10.1007/BFb0036072}
  {\path{doi:10.1007/BFb0036072}}.

\bibitem{laumond1998}
J.-P. Laumond, S.~Sekhavat, F.~Lamiraux, Guidelines in nonholonomic motion
  planning for mobile robots, in: J.-P. Laumond (Ed.), Robot Motion Planning
  and Control, Vol. 229 of Lecture Notes in Control and Information Sciences,
  Springer, 1998, pp. 1--53.
\newblock \href {https://doi.org/10.1007/BFb0036070}
  {\path{doi:10.1007/BFb0036070}}.

\bibitem{reister1994}
D.~B. Reister, F.~G. Pin, Time-optimal trajectories for mobile robots with two
  independently driven wheels, Int. J. Robot. Res. 13~(1) (1994) 38--54.
\newblock \href {https://doi.org/10.1177/027836499401300103}
  {\path{doi:10.1177/027836499401300103}}.

\bibitem{renaud1997}
M.~Renaud, J.-Y. Fourquet, Minimum time motion of a mobile robot with two
  independent, acceleration-driven wheels, in: Proc. IEEE Int. Conf. Robot.
  Autom., 1997, pp. 2608--2613.
\newblock \href {https://doi.org/10.1109/ROBOT.1997.619354}
  {\path{doi:10.1109/ROBOT.1997.619354}}.

\bibitem{wang2009}
H.~Wang, Y.~Chen, P.~Sou{\`e}res, A geometric algorithm to compute time-optimal
  trajectories for a bidirectional steered robot, IEEE Trans. Robot. 25~(2)
  (2009) 399--413.
\newblock \href {https://doi.org/10.1109/TRO.2009.2015610}
  {\path{doi:10.1109/TRO.2009.2015610}}.

\bibitem{balkcom2006}
D.~J. Balkcom, P.~A. Kavathekar, M.~T. Mason, Time-optimal trajectories for an
  omni-directional vehicle, Int. J. Robot. Res. 25~(10) (2006) 985--999.
\newblock \href {https://doi.org/10.1177/0278364906069166}
  {\path{doi:10.1177/0278364906069166}}.

\bibitem{sussmann1997}
H.~J. Sussmann, The {M}arkov--{D}ubins problem with angular acceleration
  control, in: Proc. 36th IEEE Conf. Decis. Control, 1997, pp. 2639--2643.
\newblock \href {https://doi.org/10.1109/CDC.1997.657778}
  {\path{doi:10.1109/CDC.1997.657778}}.

\bibitem{zheng1999}
Y.~Zheng, Z.~Z. Han, P.~R. Moore, Q.-H.~M. Meng, The design of time-optimal
  control for two-wheel driven carts catching a target trajectory, Mech. Mach.
  Theory 34 (1999) 877--888.
\newblock \href {https://doi.org/10.1016/S0094-114X(98)00078-0}
  {\path{doi:10.1016/S0094-114X(98)00078-0}}.

\bibitem{poonawala2017}
H.~A. Poonawala, M.~W. Spong, Time-optimal velocity tracking control for
  differential drive robots, Automatica 85 (2017) 153--157.
\newblock \href {https://doi.org/10.1016/j.automatica.2017.07.038}
  {\path{doi:10.1016/j.automatica.2017.07.038}}.

\bibitem{balaban2018}
D.~Balaban, A.~Fischer, J.~Biswas, A real-time solver for time-optimal control
  of omnidirectional robots with bounded acceleration, in: Proc. IEEE/RSJ Int.
  Conf. Intell. Robots Syst., 2018, pp. 8027--8032.
\newblock \href {https://doi.org/10.1109/IROS.2018.8594306}
  {\path{doi:10.1109/IROS.2018.8594306}}.

\bibitem{klancar2019}
G.~Klan{\v{c}}ar, S.~Bla{\v{z}}i{\v{c}}, Optimal constant acceleration motion
  primitives, IEEE Trans. Veh. Technol. 68~(9) (2019) 8502--8511.
\newblock \href {https://doi.org/10.1109/TVT.2019.2927124}
  {\path{doi:10.1109/TVT.2019.2927124}}.

\bibitem{klancar2020}
G.~Klan{\v{c}}ar, M.~Loknar, S.~Bla{\v{z}}i{\v{c}}, Towards time-optimal {CACD}
  motion primitives with smooth transitions, IFAC-PapersOnLine 53~(2) (2020)
  15544--15549.
\newblock \href {https://doi.org/10.1016/j.ifacol.2020.12.2398}
  {\path{doi:10.1016/j.ifacol.2020.12.2398}}.

\bibitem{benasher2022}
J.~Z. Ben-Asher, E.~D. Rimon, Time optimal trajectories for a car-like mobile
  robot, IEEE Trans. Robot. 38~(1) (2022) 421--432.
\newblock \href {https://doi.org/10.1109/TRO.2021.3080656}
  {\path{doi:10.1109/TRO.2021.3080656}}.

\bibitem{benasher2026}
J.~Z. Ben-Asher, E.~D. Rimon, L.~A. Ravina, Minimum time trajectories for a
  car-like mobile robot moving with rigid wheels under non-sliding constraints,
  arXiv:2609.24832 (2026).

\bibitem{piccagli2008}
S.~Piccagli, T.~van~den Boom, A.~Visioli, Minimum-time control of a two-wheeled
  differentially driven vehicle in the presence of slip, in: Proc. 17th IFAC
  World Congr., Seoul, 2008, pp. 6786--6791.

\bibitem{wu2000}
W.~Wu, H.~Chen, P.-Y. Woo, Time optimal path planning for a wheeled mobile
  robot, J. Robot. Syst. 17~(11) (2000) 585--591.
\newblock \href
  {https://doi.org/10.1002/1097-4563(200011)17:11<585::AID-ROB1>3.0.CO;2-7}
  {\path{doi:10.1002/1097-4563(200011)17:11<585::AID-ROB1>3.0.CO;2-7}}.

\bibitem{vanloock2013}
W.~Van~Loock, G.~Pipeleers, J.~Swevers, Time-optimal path planning for flat
  systems with application to a wheeled mobile robot, in: Proc. 9th Workshop
  Robot Motion Control (RoMoCo), 2013, pp. 192--196.
\newblock \href {https://doi.org/10.1109/RoMoCo.2013.6614607}
  {\path{doi:10.1109/RoMoCo.2013.6614607}}.

\bibitem{okuyama2021}
I.~F. Okuyama, M.~R. O.~A. Maximo, R.~J.~M. Afonso, Minimum-time trajectory
  planning for a differential drive mobile robot considering non-slipping
  constraints, J. Control Autom. Electr. Syst. 32 (2021) 120--131.
\newblock \href {https://doi.org/10.1007/s40313-020-00657-x}
  {\path{doi:10.1007/s40313-020-00657-x}}.

\bibitem{cristofaro2017}
A.~Cristofaro, P.~Salaris, L.~Pallottino, F.~Giannoni, A.~Bicchi, On the
  minimum-time control problem for differential drive robots with bearing
  constraints, J. Optim. Theory Appl. 173~(3) (2017) 967--993.
\newblock \href {https://doi.org/10.1007/s10957-017-1110-7}
  {\path{doi:10.1007/s10957-017-1110-7}}.

\bibitem{cesari1983}
L.~Cesari, Optimization---Theory and Applications: Problems with Ordinary
  Differential Equations, Vol.~17 of Applications of Mathematics, Springer, New
  York, 1983.
\newblock \href {https://doi.org/10.1007/978-1-4613-8165-5}
  {\path{doi:10.1007/978-1-4613-8165-5}}.

\bibitem{pontryagin1962}
L.~S. Pontryagin, V.~G. Boltyanskii, R.~V. Gamkrelidze, E.~F. Mishchenko, The
  Mathematical Theory of Optimal Processes, Interscience (Wiley), New York,
  1962.

\bibitem{kelley1967}
H.~J. Kelley, R.~E. Kopp, H.~G. Moyer, Singular extremals, in: G.~Leitmann
  (Ed.), Topics in Optimization, Academic Press, 1967, pp. 63--101.

\bibitem{zelikin1994}
M.~I. Zelikin, V.~F. Borisov, Theory of Chattering Control with Applications to
  Astronautics, Robotics, Economics, and Engineering, Birkh{\"a}user, Boston,
  1994.
\newblock \href {https://doi.org/10.1007/978-1-4612-2702-1}
  {\path{doi:10.1007/978-1-4612-2702-1}}.

\bibitem{kraft1988}
D.~Kraft, A software package for sequential quadratic programming, Tech. Rep.
  DFVLR-FB 88-28, DLR German Aerospace Center (1988).

\bibitem{virtanen2020}
P.~Virtanen, R.~Gommers, T.~E. Oliphant, et~al., {SciPy} 1.0: fundamental
  algorithms for scientific computing in {P}ython, Nat. Methods 17~(3) (2020)
  261--272.
\newblock \href {https://doi.org/10.1038/s41592-019-0686-2}
  {\path{doi:10.1038/s41592-019-0686-2}}.

\bibitem{moore2009}
R.~E. Moore, R.~B. Kearfott, M.~J. Cloud, Introduction to Interval Analysis,
  SIAM, Philadelphia, 2009.
\newblock \href {https://doi.org/10.1137/1.9780898717716}
  {\path{doi:10.1137/1.9780898717716}}.

\bibitem{fousse2007}
L.~Fousse, G.~Hanrot, V.~Lef{\`e}vre, P.~P{\'e}lissier, P.~Zimmermann, {MPFR}:
  a multiple-precision binary floating-point library with correct rounding, ACM
  Trans. Math. Softw. 33~(2) (2007) Article 13.
\newblock \href {https://doi.org/10.1145/1236463.1236468}
  {\path{doi:10.1145/1236463.1236468}}.

\bibitem{krawczyk1969}
R.~Krawczyk, {N}ewton-{A}lgorithmen zur {B}estimmung von {N}ullstellen mit
  {F}ehlerschranken, Computing 4~(3) (1969) 187--201.
\newblock \href {https://doi.org/10.1007/BF02234767}
  {\path{doi:10.1007/BF02234767}}.

\bibitem{li2025}
Y.~Li, Y.~Huang, Y.~Chen, H.~Cheng, {TOPP-DWR}: time-optimal path
  parameterization of differential-driven wheeled robots considering
  piecewise-constant angular velocity constraints, in: Proc. IEEE/RSJ Int.
  Conf. Intell. Robots Syst. (IROS), Hangzhou, 2025, pp. 11419--11426,
  arXiv:2511.12910.

\end{thebibliography}

\end{document}